\documentclass{article} 
\usepackage{iclr2027_conference,times}

\usepackage{amsmath,amsfonts,bm}

\def\eqref#1{equation~\ref{#1}}

\def\1{\bm{1}}

\DeclareMathAlphabet{\mathsfit}{\encodingdefault}{\sfdefault}{m}{sl}
\SetMathAlphabet{\mathsfit}{bold}{\encodingdefault}{\sfdefault}{bx}{n}

\newcommand{\R}{\mathbb{R}}

\usepackage{hyperref}
\usepackage{url}
\usepackage{amsmath, amsfonts, amssymb, amstext, amscd, amsthm, makeidx, graphicx, hyperref, url, verbatim, natbib, bbm, mathtools, booktabs, multirow, caption, subcaption}

\usepackage{xcolor}

\DeclareMathOperator{\supp}{supp}
\newtheorem{theorem}{Theorem}

\newtheorem{proposition}{Proposition}
\newtheorem{lemma}{Lemma}
\newtheorem{corollary}{Corollary}
\newtheorem{example}{Example}

\theoremstyle{remark}
\newtheorem{remark}{Remark}

\DeclareMathOperator{\esssupp}{ess\,supp} 
\DeclareMathOperator{\esssup}{ess\,sup} 
\DeclareMathOperator{\essinf}{ess\,inf} 

\title{One Rule for Every Scale: Recovering Fine Detail with Self-Similarity}

\author{Miguel Liu-Schiaffini$^{1}$\setcounter{footnote}{1}\thanks{Correspondence: \texttt{mliuschi@stanford.edu}} \quad Nikola Kovachki$^{2,3}$ \quad Stefano Ermon$^{1}$ \\
$^{1}$Stanford University, $^{2}$NYU Courant, $^{3}$NVIDIA Research
}

\iclrfinalcopy
\begin{document}

\maketitle

\begin{abstract}
    Neural networks used for modeling natural signals often correctly learn coarse spatial scales but struggle to resolve fine scales, leading to blur, missing detail, or rollout drift. This attenuation of fine detail has been observed independently across many domains, from image reconstruction to neural PDE solvers. We observe that many of these natural signals exhibit approximate self-similarity, meaning that their fine scales are largely predictable from their coarse scales. In this work, we propose to embed self-similarity as an architectural inductive bias to better resolve fine scales. We formalize this inductive bias as a recurrence with a shared operator across scales and prove when this operator can be parameterized efficiently with parameter count independent of the number of fine scales predicted, allowing it to be appended to existing models as a small module. Using this result, we introduce self-similar cascade decoders, a family of such modules that admit domain-specific realizations. Our Fourier basis instantiation, called the self-similar spectral cascade (S3C), improves performance on turbulent Navier-Stokes forecasting by up to 54\% across backbones, resolutions, and time horizons---while contributing 0.1\% of total parameters. Our wavelet instantiation, S2WC, achieves competitive performance against strong baselines for image super-resolution.
\end{abstract}

\section{Introduction}
\label{sec:intro}

\begin{figure}[t]
    \centering
    \includegraphics[width=\linewidth]{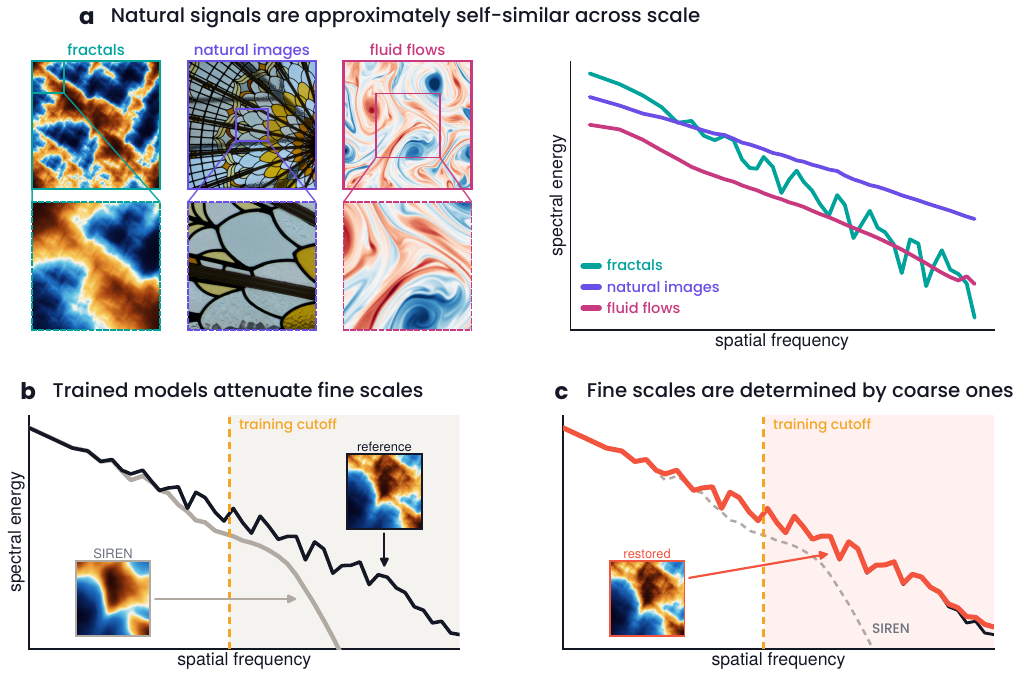}
    \caption{(a) Natural signals exhibit approximate self-similarity across scales, which can often be observed through power-law decays in the power spectrum. (b) Neural networks often attenuate the fine scales, particularly near and beyond the training cutoff, leading to blur and lack of fine detail. (c) Under self-similarity, fine scales can be approximately determined by coarse scales. We use self-similarity as a prior to recover these fine scales. Power spectra and model predictions in (b-c) are from an illustrative toy fractal problem. Details in Appendix~\ref{appdx:toy_fractal}.}
    \label{fig:main}
\end{figure}

A common challenge for deep neural networks modeling natural signals (e.g., images, audio, weather) is learning and resolving fine spatial scales. This difficulty manifests as loss of detail, blurring, and rollout drift across tasks and domains. For instance, naive coordinate MLPs struggle to fit high-frequency detail~\citep{tancik2020fourier}. Neural partial differential equation (PDE) solvers and deterministic weather models often neglect low-amplitude spatial frequencies, with errors that compound over long rollouts~\citep{pde-refiner, graphcast}. Similar behavior has been documented across a wide range of fields, including physics-informed neural networks~\citep{wang2022pinns}, speech synthesis~\citep{ren2022speech}, video models~\citep{mathieu2015video}, and MRI reconstructions~\citep{muckley2021results}. See Figure~\ref{fig:main}b for an illustration.

These observations have been reported independently and under various names. We refer to this general phenomenon as \textbf{spectral attenuation}: the systematic decay of model output spectra compared to the target. Various domains have attributed spectral attenuation to different mechanistic causes and have developed their own remedies. For instance, Fourier features~\citep{tancik2020fourier} and sinusoidal activations~\citep{sitzmann2020implicit} alleviate spectral bias~\citep{rahaman2019spectral, xu2019frequency} for coordinate MLPs. New layers have been introduced to combat architectures biased towards coarser modes~\citep{fno, localno}, and generative approaches have been proposed to prevent blur that arises in one-to-many mappings~\citep{gencast}.

However, we observe a commonality among many of these domains affected by spectral attenuation: the natural signals they model are often statistically or approximately self-similar across scales (Figure~\ref{fig:main}a). For instance, natural images empirically follow a $1/f^2$ power spectrum~\citep{field1987relations, ruderman1993statistics}, and image patches recur across scales within a single image, sufficiently reliably to perform single-image super-resolution~\citep{glasner2009super}. Turbulent fluids and atmospheric fields exhibit predictable spectral scaling laws~\citep{obukhov1941energy, gage1985climatology}. Similar laws pervade the natural sciences, such as in waves~\citep{phillips1958equilibrium}, heartbeat periods~\citep{kobayashi1982heartbeat}, and brain activity~\citep{novikov1997brain}. In this paper, we focus on two settings where spectral attenuation is prominent: super-resolution, which directly learns the mapping from coarse-scale inputs to fine-scale outputs, and turbulent flow modeling. In 2d flows, it is known that energy cascades from fine scales to coarse scales~\citep{kraichnan1967inertial}, causing errors at small scales to propagate to larger ones~\citep{lorenz1969predictability}. Classical subgrid-scale modeling has also shown that excessive dissipation of resolved small scales can bias the large-scale flow~\citep{jansen2014parameterizing}.

In this paper, we incorporate \textbf{self-similarity} as an inductive bias to mitigate spectral attenuation in any existing architectural backbone. We formalize this as a recurrence in scale, with a single shared operator mapping from coarser to finer scales, and characterize how the required structure of this recurrence changes depending on the power spectrum of the target signal. For instance, to capture power law spectra that characterize many natural signals, we prove that naive parameter sharing across scales (e.g., instantiated as a kernel integral or spatially-varying convolution) requires the parameter count to grow in order to produce progressively finer detail in the scale-recurrence. We show that the shared operator must instead relate scales geometrically, acting on a rescaled copy of its input (e.g., via a fixed coordinate dilation). Under this condition, one shared parameter-efficient operator suffices to produce arbitrarily fine detail in the scale-recurrence. Self-similarity thus mitigates spectral attenuation with scale-independent parameter cost.

We introduce \emph{self-similar cascade decoders} as a family of modules that correct attenuated fine scales in neural network outputs while preserving the accurate coarse scales. We show that classical transposed convolutions and fractal image coding can be recovered as special cases of this family. Instantiating the module as a scale-recurrence in Fourier space, we introduce the \emph{self-similar spectral cascade (S3C)}, a tiny module that learns and extrapolates the power spectrum decay of neural network outputs. S3C achieves up to 54\% improvement on Navier-Stokes turbulent fluid temporal evolution while only accounting for 0.1\% of model parameters and is capable of zero-shot generalization to unseen Fourier bands, with performance improvements that compound over autoregressive rollouts. We instantiate the module in wavelet space as the \emph{self-similar wavelet cascade (S2WC)}, an expressive attention-based module that learns to map wavelet decompositions between scales, achieving competitive performance against strong image super-resolution baselines.

\section{Self-similarity for efficient scale recurrence}
\label{sec:theory}

In this section, we frame self-similarity as a recurrence in scale with some shared operator $S$. We consider parameterizing $S$ using a simple generalization of the convolution integral with a spatially-varying kernel and a dilated translation, and show that, when modeling power laws, the parameter-free dilation is the crucial component that enables fine detail production with a scale-independent kernel. We then derive special cases of $S$ to recover standard transposed convolutions and fractal image coding, while we instantiate $S$ in Fourier and wavelet space to derive the modules in Section~\ref{sec:methods}.

\subsection{Preliminaries}
Consider the function Hilbert space $\mathcal{F} = L^2(\mathcal{X})$, with domain $\mathcal{X} \subseteq \R^d$, as the model space for natural signals (e.g., images or solutions to PDEs). Consider the nested sequence of closed subspaces $V_0 \subset V_1 \subset V_2 \subset \cdots \subset \mathcal{F}$ whose union is dense in $\mathcal{F}$ and their corresponding orthogonal projection operators $P_k : \mathcal{F} \to V_k$. We define a sequence of \emph{detail spaces} $\{W_k\}_{k \in \mathbb{N}}$ by $W_k = (P_{k+1} - P_k)\mathcal{F}$ and define $P_{W_k} \coloneq P_{k+1} - P_k$. For any $v_{k+1} \in V_{k+1},$ we have $v_{k+1} = v_k + w_k$ for some $v_k \in V_k$ and $w_k \in W_k$ \citep{mallat2008wavelet}. Thus, any $f \in \mathcal{F}$ can be uniquely decomposed as
\begin{equation}
\label{eq:schauder}
    f = v_0 + \sum_{k=0}^\infty w_k
\end{equation}
where $v_0 = P_0 f$ and $w_k = P_{W_k} f$. We characterize \emph{spectral attenuation} as the empirical phenomenon where a model prediction of $f$ is only reliable on $V_0, W_0, W_1, \dots, W_K$. Mitigating spectral attenuation is the process of increasing the reliability window $K$ (Fig.~\ref{fig:main}b-c). While this is generally not possible for arbitrary classes of signals, we show that self-similarity provides sufficient structure. We define \emph{self-similarity} as an explicit recurrence over the decomposition in Eq.~\ref{eq:schauder}. Let $S: \mathcal{F} \to \mathcal{F}$ be a fixed operator and set $\tilde S_k := P_{W_k} S$. Starting from $v_0 =: w_{-1}$, we define 
\begin{equation}
    \label{eq:series}
    w_k := \tilde S_k w_{k-1} = \tilde S_k \tilde S_{k-1} \cdots \tilde S_0 v_0, \hspace{3em} f=v_0 + \sum_{k=0}^\infty \tilde S_k \tilde S_{k-1} \cdots \tilde S_0 v_0,
\end{equation}
so $S$ is the self-similarity operator mapping each scale to the next. By learning operator $S$, we can reconstruct the fine scales $w_{K+1}, w_{K+2}, \dots$ of a self-similar signal $f$ from $v_0, w_0, \dots, w_K$.\footnote{Appendix~\ref{appdx:scale_convergence_proof} derives the $L^2$ convergence conditions for this representation.} To see this, suppose we have $S$ and $f$ up to scale $K$, that is $f^{(K)} = v_0 + \sum_{k=0}^K w_k$ then for any $J > K$,
\[f^{(J)} = f^{(K)} + \sum_{k= K + 1}^J \tilde{S}_k w_{k-1}.\]
where $w_K = P_{W_k} f^{(K)}$. We propose a model class for $S$ which admits efficient parameterization.  

\subsection{Parameterizing the self-similarity operator $S$}

Suppose $\mathcal{X} = \R^d$ and $\phi \in W_{k-1}$. A common primitive for parameterizing operators in deep learning is the convolution
\begin{equation}
    \label{eq:conv_integral}
    (S_\text{conv}\phi)(x) = \int_{\mathcal{X}} \alpha(\omega) \ \phi(x-\omega) \ d\omega,
\end{equation}
for some spatially homogeneous kernel $\alpha$. However, by the convolution theorem, it is well-known that $S_\text{conv}\phi$ can never have Fourier\footnote{We default to Fourier $W_k$ due to their widespread use across engineering and applied mathematics. However, our construction is general, and the choice of $W_k$ derives architectures for particular domains (Section~\ref{sec:methods}).} support wider than that of $\phi$. Thus, $S_\text{conv}$ is a poor candidate to learn a mapping $W_{k-1} \to W_k$. As such, we consider two potential generalizations of $S_\text{conv}$ to learn the self-similarity operator: (1) making $\alpha$ spatially-varying $\alpha(x, \omega)$ (a spatially-varying convolution~\citep{coordconv}) and (2) modulating the translation $x - \omega$ by a dilation factor $\lambda$,
\begin{equation}
    \label{eq:operator}
    (S\phi)(x) = \int_\mathcal{X} \alpha(x,\omega) \ \phi(\lambda x - \omega) \ d\omega.
\end{equation}
We characterize when $S$ is capable of synthesizing frequencies higher than those in its input $\phi$.
\begin{theorem}[informal]\label{thm:main_informal}
    Given operator $S$ in Eq.~\ref{eq:operator} and $P_x(\alpha)$ the spatial frequency support of $\alpha$,
    \begin{equation}
        \label{eq:support_sum}
        \supp \widehat{S\phi} \subseteq \lambda \supp \widehat{\phi} + P_x(\alpha),
    \end{equation}
    i.e., the bandlimit of $S\phi$ is the sum of the geometric dilation of $\lambda$ on the bandlimit of $\phi$ and the spatial bandlimit of $\alpha$. See Appendix~\ref{appdx:proofs} and Eq.~\ref{eq:alpha_freq_supp} for the full statement and proof.
\end{theorem}

We now consider the implications of Theorem~\ref{thm:main_informal} for a geometric band decomposition for $V_k$, which is well-suited for modeling power law decays. Fix $\gamma > 1$ and define $\{V_k\}_{k \in \mathbb{N}}$  and $\{W_k\}_{k \in \mathbb{N}}$,
\begin{equation}
    \label{eq:bk_wk}
    V_k = \left\{f \in \mathcal{F} : \supp \widehat{f} \subseteq \bigcup_{l=0}^k B_l \right\}, \hspace{2em} W_k = \left\{ f \in \mathcal{F} : \widehat f = 0 \textrm{ a.e. outside } B_k \right\},
\end{equation}
where $\widehat f$ denotes the Fourier transform of $f$ and the sequence $\{B_k\}_{k \in \mathbb{N}}$ denotes the Fourier bands
\[B_k = \{\xi \in \R^d : \gamma^k \leq \|\xi\| \leq \gamma^{k+1} \}.\]
Further, for $0 < \varepsilon < \gamma-1$, we define the sub-band
\begin{equation*}
    I^\varepsilon_k = \{\xi \in \R^d : (1 + \varepsilon) \gamma^k \leq \|\xi\| \leq \gamma^{k+1} \} \subset B_k.
\end{equation*}

Specifically, for $\phi_{k-1} \in W_{k-1}$, if $\lambda \leq 1$, then for $S\phi_{k-1}$ to produce nonzero energy in $I^\varepsilon_k \subset B_k$, $\alpha$ must have $x$-bandlimit $R \geq \varepsilon \gamma^k$. Conversely, $\lambda > 1$ suffices to produce energy at arbitrarily high frequencies\footnote{See Appendix~\ref{appdx:weierstrass} for an illustrative example.} with $\alpha$ independent of $k$ and fixed $x$-bandlimit $R$. 

Parameterizing $S$ entails learning kernel $\alpha$ with a finite number of parameters. Below, we explicitly connect the theorem's statements on bandlimit $R$ to parameter count for signals defined on the torus.

\begin{example}[Learning a power law]
    Suppose $\mathcal{X} = \mathbb{T}$ is the torus\footnote{Theorem~\ref{thm:main_informal} can be extended to the torus using standard techniques~\citep{stein1971introduction}.} with $\gamma = 2$ in Eq.~\ref{eq:bk_wk}, and the target spectrum decays as a power law: $|\hat f(\xi)| \propto |\xi|^{-\beta}$. If $\alpha(x, \omega) = \chi(x) \cdot \alpha_0(\omega)$ then
    \begin{equation*}
        \widehat{S\phi}(\xi) = \sum_{\zeta \in B_{k-1}} \hat \chi(\xi - \lambda \zeta) \cdot \hat \alpha_0(\zeta) \cdot \hat \phi(\zeta).
    \end{equation*}
    For a power law, the gain is approximately $\hat \alpha_0(\zeta) = 2^{-\beta}$, a single parameter independent of $\zeta$. Fully parameterizing $\chi$ with bandlimit $R$ requires $2R+1$ parameters as we work in one dimension.

    If $\lambda = 2$, for $\xi \in B_k$, there exists a frequency $\zeta \in B_{k-1}$ such that $|\xi - 2\zeta| \leq 1$, so $R = 1$ suffices. If $\lambda \leq 1$, $|\xi - \lambda \zeta| \geq 2^{k-1}$ for all $\zeta \in B_{k-1}$ and $\xi \in I^{1/2}_{k}$, so $R \geq 2^{k-1}$, requiring $2^k+1$ Fourier coefficients. Thus, for $\lambda = 2$, the required number of parameters is $4$ for all scales $k$. For $\lambda \leq 1$, the minimum number of parameters grows quickly, reaching $1026$ for $k = 10$.
\end{example}

However, Theorem~\ref{thm:main_informal} applies more generally than to power law band decompositions.
\begin{example}[Learning an exponential decay]
    Suppose that $\mathcal{X} = \mathbb{T}$ and the target spectrum instead decays exponentially, $|\hat f(\xi)| \propto e^{-c|\xi|}$. The natural band decomposition is instead
    \begin{equation*}
        B'_k = \{\xi: a + k\Delta \leq |\xi|<a+(k+1)\Delta\}.
    \end{equation*}
    With $\alpha(x, \omega) = \chi(x) \alpha_0(\omega)$ as in Example 1 and setting $\lambda = 1$,
    \begin{equation*}
        \widehat{S\phi}(\xi) = \sum_{\zeta \in B'_{k-1}} \hat \chi(\xi - \zeta) \cdot \hat \alpha_0(\zeta) \cdot \hat \phi(\zeta).
    \end{equation*}
    Setting $\chi(x) = e^{i\Delta x}$, we have $\hat \chi = \delta_\Delta$, so $\widehat{S\phi}(\xi) = \hat \alpha_0(\xi - \Delta)\hat\phi(\xi - \Delta)$, which maps $B'_{k-1}$ to $B'_k$ with $x$-bandlimit $R = \Delta$ for all $k$. Furthermore, since under exponential decay consecutive bands differ by constant gain $e^{-c\Delta}$, we set $\hat \alpha_0(\zeta) = e^{-c\Delta}$, a single parameter independent of $\zeta$.
\end{example}

We implement and validate the parameterizations of Examples 1 and 2 on several partial differential equations and image datasets in Appendix~\ref{appdx:dilational_translational_validation}.

\subsection{Special cases of the self-similarity operator}
\label{sec:scale_recurrence}

We now show that $S$ can be elegantly expressed in well-known bases. Let $\{\varphi_m^{(k-1)}\}_{m=1}^M$ and $\{\varphi_n^{(k)}\}_{n=1}^N$ be orthonormal bases for $W_{k-1}$ and $W_k$, respectively. For $W_{k-1}$, we can express $w_{k-1} = \sum_{m=1}^M c^{(k-1)}_m \varphi_m^{(k-1)}(x)$. Applying projection operator $P_{W_k}$, we can express the coefficients of $Sw_{k-1}$ in $W_k$ space, under basis $\{\varphi_n^{(k)}\}_{n=1}^N$,
\begin{equation*}
    c^{(k)}_n = \left\langle \varphi_n^{(k)}, Sw_{k-1} \right\rangle = \sum_{m=1}^M c^{(k-1)}_m \underbrace{\left[\int_\mathcal{X} \int_\mathcal{X} \varphi_n^{(k)*}(x) \ \alpha(x, \omega) \ \varphi_m^{(k-1)}(\lambda x- \omega) \ d\omega \ dx \right]}_{A^{(k)}_{n,m}},
\end{equation*}
where $A^{(k)} \in \mathbb{C}^{N \times  M}$ represents the structured linear transformation that maps the coefficients of $W_{k-1}$ to those of $W_k$. In practice, $\alpha$, and hence sequence $\{A^{(k)}\}_{k\in\mathbb{N}}$, is encoded by finite parameters, which explicitly represents the shared mapping between scales (i.e., the self-similar structure of the target). Full derivation is given in Appendices~\ref{appdx:scale_convergence_proof} and \ref{appdx:special_case_derivations}.

\paragraph{Fourier basis}
Suppose we are on the torus $\mathcal{X} = \mathbb{T}^d$ and have defined $W_k$ as in Eq.~\ref{eq:bk_wk}. Setting $\lambda = 2$ and selecting the Fourier basis $\varphi_m^{(k)}(x) = (2\pi)^{-d/2} e^{i \xi_n x}$, matrix $A^{(k)}$ has the form
\begin{equation}
    \label{eq:fourier_A}
    A^{(k)}_{n,m} = \widetilde \alpha(\xi_n - 2\xi_m, \xi_m),
\end{equation}
where $\widetilde \alpha$ is the full Fourier transform of kernel $\alpha(x, \omega)$ from Eq.~\ref{eq:operator}.

\paragraph{Wavelet basis} In the wavelet basis with mother wavelet $\psi$, $\varphi_n^{(k)}(x) = 2^{k/2} \ \psi(2^kx - n)$, we can once again set $\lambda =2$. For the classical Haar wavelet, we obtain
\begin{equation}
\label{eq:wavelet_A}
    A^{(k)}_{n,m} = \frac{1}{\sqrt{2}} \underbrace{\int_\mathcal{X} \alpha\left(x, \frac{n-m}{2^{k-1}}\right) |\varphi_n^{(k)}(x)|^2 \ dx}_{=: \ \bar \alpha_n\left(\frac{n-m}{2^{k-1}}\right)} = \frac{1}{\sqrt{2}}\ \bar \alpha_n\left(\frac{n-m}{2^{k-1}}\right),
\end{equation}
where the interpretation of $\bar \alpha_n(\omega)$ is a function that routes energy between $W_{k-1}$ and $W_k$:
\begin{equation}
    \bar \alpha_n(\omega) = \mathbb{E}_{x \sim |\varphi_n|^2} [\alpha(x, \omega)].
\end{equation}

\paragraph{Transpose convolutions} A similar calculation can be used to show that standard stride-2 transpose convolutions can be derived under a zeroth order B-spline basis with $\lambda = 2$ (Eq.~\ref{eq:operator}). The resulting discretized kernel is constructed from an underlying continuous kernel and generalizes the resolution-dependent transposed convolution to function spaces. See Appendix~\ref{appdx:special_case_derivations}.

\paragraph{Fractal image coding} Replacing the simplified $\lambda x - \omega$ with a general coordinate transformation $\tau(x,\omega)$ in Eq.~\ref{eq:operator}, our construction also generalizes classical fractal image encoding~\cite{jacquin1992image} and its recent neural variant~\cite{neuralcollage}. Both partition an image into range cells, matched to a larger domain cell (or weighted combination of them, in the neural case), and they can be recovered by integrating over the set of domain cells, letting $\alpha$ be piecewise constant dependent on range-domain pairs, and setting $\tau$ to encode range-domain matches. See Appendix~\ref{appdx:special_case_derivations} for details.

\section{Self-similar cascade decoders}
\label{sec:methods}

In Section~\ref{sec:scale_recurrence}, we showed that self-similarity in scale admits a convenient coarse-to-fine interpretation under several canonical bases, such as Fourier series, wavelets, and B-splines. We use this analysis to characterize the design space for practical deep learning architectures. 

\paragraph{State-dependent recurrence} Real-world systems rarely exhibit exact self-similarity. As such, we condition the shared operator $S$ (Eq.~\ref{eq:operator}) on the current approximation $v_{k-1}$:
\begin{equation}
    (S_k\phi)(x) = \int_\mathcal{X} \alpha(x, \omega; v_{k-1}) \cdot \phi(\lambda x -\omega) \ d\omega \hspace{1cm} c^{(k)} = A^{(k)}(v_{k-1}) \ c^{(k-1)}.
\end{equation}
The convergence of Eq.~\ref{eq:series} follows similarly to the state-independent case, where a uniform bound $\sup_v \|A(v) \|_\text{op} < 1$ guarantees convergence, with a limit depending on $v_0$ (see Appendix~\ref{appdx:scale_convergence_proof}). 

Given the goal of correcting attenuated fine scales while preserving accurate coarse scales, we introduce the \emph{self-similar cascade decoder} $\mathcal{D}$ appended after any deep architecture $\mathcal{E}$. In the continuum case, the network acts on $f \in \mathcal{F}$ in the state-dependent analog of Eq.~\ref{eq:series}:
\begin{equation}
    \label{eq:abstract_architecture}
    (\mathcal{D}\circ \mathcal{E})f = \mathcal{E}f + \sum_{k=0}^\infty \left(\tilde S_k \circ \cdots \circ \tilde S_1 \circ \mathcal{E}\right)f.
\end{equation}
We now introduce two architectural modules that instantiate the theory developed in Section~\ref{sec:scale_recurrence}.

\subsection{Self-similar spectral cascade}
\label{sec:s3c}
\emph{Self-similar spectral cascade (S3C)} is the minimal instantiation of this architecture into practice, developed primarily for PDE applications. S3C intuitively learns to extrapolate the power spectrum profile from reliable low frequencies to arbitrarily high frequencies.

Concretely, suppose $\mathcal{X} = \mathbb{T}^d$, the torus and the target spectral decay is a power law\footnote{For exponentially-decaying spectra, we instead use bands of fixed width, as in Example 2.}. The bands of analysis are thus dyadic (via $\lambda = 2$), as defined in Eq.~\ref{eq:bk_wk}. S3C is instantiated in the Fourier basis, setting $\lambda = 2$ in Eq.~\ref{eq:operator} and restricting $\alpha(x,\omega) = \alpha(\omega)$ to a spatially homogeneous kernel. Since $\alpha$ is restricted in this manner, by Theorem~\ref{thm:main_informal}, the operator $S$ (Eq.~\ref{eq:operator}) maps between exact dyadic harmonics. Note that since $\lambda > 1$, Theorem~\ref{thm:main_informal} enables $S$ to expand the frequency support of the input despite $\alpha$ being spatially homogeneous. As such, $(S\phi)(x) = \int_{\mathcal{X}} \alpha(\omega) \ \phi(2x - \omega)  \ d\omega$ in Fourier space can be expressed as
\begin{equation}
    \widehat{S\phi}(\xi) \propto \widehat{\alpha}(\xi / 2) \cdot \widehat{\phi}(\xi / 2).
\end{equation}

Without a particular directional prior in the general case, we further simplify $\widehat \alpha$ to be a function of the spectral radius $|\xi|$. These choices of $\alpha, \lambda$, and basis mean that S3C can be expressed in Fourier coefficient space with a sequence of matrices $A^{(k)}$, following Eq.~\ref{eq:fourier_A}. However, in practice such an approach overrides Fourier phase information at higher frequencies, replaced by the diagonal harmonic rule imposed by the spatially-invariant $\alpha(\omega)$. We find that the more effective practical approach is to restrict S3C to Fourier amplitudes instead, retaining the model's predicted phase\footnote{We empirically analyze S3C's dependence on the backbone's phase predictions in Appendix~\ref{appdx:s3c_empirical_analysis}}.

S3C is a highly parameter-efficient module appended to the end of a large backbone architecture $\mathcal{E}$ (e.g., FNO, U-Net, or Transformer), either in the latent space before channel projection or directly in the output space. Let hyperparameter $\xi^*$ be the highest frequency for which the backbone's predictions are reliable, and define $Z = \widehat{\mathcal{E}f}$ with channel dimensionality $C$ for input $f \in \mathcal{F}$.

\paragraph{1-d case} For clarity, we first consider the 1-d case.  S3C proceeds in a scale-recurrent manner on the Fourier amplitudes (acting independently per channel), first initializing the state as the log amplitude slope:
\begin{equation*}
    s_0 = \log |Z_{\xi^*}| - \log |Z_{\xi^*/2}| \in \R^C.
\end{equation*}
An MLP $g_\theta: \R^C \to \R^C$ shared across scales progresses $s_k$ and predicts the log-gain of $s_{k+1}$:
\begin{equation}
    \label{eq:s3c_softplus}
    s_{k+1} = -\textrm{softplus}\left(-(s_k + g_\theta(s_k))\right), \hspace{2em} L_k = \sum_{j = 1}^k s_{j}.
\end{equation}
For $\xi > \xi^*$ and $\xi \in B_k$ (i.e., $\xi$ in dyadic band $k$ spanning $(\xi_{k}, \xi_{k+1}]$), we define
\begin{equation*}
    \log{ \mathcal{A}^*_{\xi}} = \log |Z_{\xi^*}| + L_{k-1} + s_k \frac{\log \xi - \log \xi_{k}}{\log \xi_{k+1} - \log \xi_{k}},
\end{equation*}
interpolating amplitudes in each band. Since $\alpha$ in \eqref{eq:operator} is $x$-independent, the operator maps each mode to exactly twice its wavenumber, leaving much of the bands $B_k$ empty. We thus perform log-linear interpolation between the endpoints of the band to avoid introducing spectral artifacts. The final output preserves the original predicted phases,
\begin{equation}
    \label{eq:s3c_output}
    Z_\xi =
    \begin{cases}
        Z_\xi  & |\xi| \leq \xi^* \\
        \mathcal{A}^*_{\xi} \cdot \frac{Z_\xi}{|Z_\xi| + \varepsilon} & |\xi| > \xi^*
    \end{cases}.
\end{equation}

\paragraph{N-d case} For higher dimensions (particularly the 2-d instantiation presented in Section~\ref{sec:results}), we radially bin $|Z|$ into shells by $|\xi|$ and perform all computation analogously to the 1-d case, with the exception that amplitudes of individual modes $|Z_\xi|$ are replaced by shell-wise average amplitudes.

\subsection{Self-similar wavelet cascade}
\label{sec:wavelet_main}
To showcase our theory in different bases, we also present the \emph{self-similar wavelet cascade (S2WC)} in a wavelet basis. As in S3C, wavelet cascade shares parameters between scales and can be applied in the output or lifted latent space after a larger neural backbone. Unlike S3C, the scale decomposition is explicit. Given the current approximation $v_{k} \in \R^{H \times W \times C}$, S2WC decomposes it by one level using the discrete wavelet transform (DWT) into a coarse approximation $a_{k} \in \R^{H/2 \times W/2 \times C}$ and three detail spaces $d_{k} \in \R^{H/2 \times W/2 \times 3C}$. The state-dependent kernel $\alpha(x,\omega; a_{k}, d_{k})$ is defined to be a cross-attention operator, with corresponding matrix representation $A(a_{k}, d_k)$ that implements the coarse-to-fine mapping in Eq.~\ref{eq:wavelet_A}. The queries are the current approximation $v_{k}$, the keys are the wavelet coefficients $[a_k, d_k]$, and the are values the current-scale details $d_k$. The next scale is
\begin{equation}
    d_{k+1} = A(a_{k}, d_k) \ d_k \hspace{4em} v_{k+1} \propto \text{IDWT}(v_k, d_{k+1}) \in \R^{2H \times 2W \times C},
\end{equation}
up to an energy-preserving normalization constant. Since $A(a_{k}, d_k)$ maps between coarse and finer detail spaces, each pixel on the former grid corresponds to four pixels on the latter. The cross-attention operator thus attends a $P \times P$ patch on the coarse grid ($H/2 \times W/2$) to the values of the four new pixels in the output detail space.

We use a 2-d axial RoPE~\citep{su2024roformer, fang2024eva} positional encoding within each patch and, in this case, do not constrain the cross-attention matrix $A(a_{k}, d_k)$ to enforce $L^2$ convergence. Since we introduce this architecture primarily for image applications, we relax the convergence condition because (1) natural images may lack monotonically-decreasing power spectra and (2) convergence in $L^2$ may itself not be desirable or necessary for many imaging applications.

\section{Experimental results}
\label{sec:results}

To validate our spectral cascade decoders, we evaluate our architectures on autoregressive forecasting and spectral extrapolation tasks. For the former, we consider autoregressive turbulent Navier-Stokes, Kuramoto-Sivashinsky, and compressible Euler forecasting to demonstrate that spectral improvements via S3C can compound over autoregressive steps. For spectral extrapolation, we evaluate S3C on the PDE smoothing problem and S2WC on deterministic image super-resolution. 

\subsection{PDE autoregressive forecasting}
\label{sec:NS}
We consider autoregressive forecasting of the 2-d Navier-Stokes equations on the torus $(0, 2\pi)^2$. In particular, we consider the Kolmogorov flow form, given by
\begin{equation}
    \partial_t u + u \cdot \nabla u - \frac{1}{\text{Re}}\Delta u = - \nabla p + \sin(4y)\hat x, \hspace{1cm} \nabla \cdot u = 0,
\end{equation}
where $u,p$ indicate velocity and pressure, respectively, and $\text{Re}$ represents the Reynolds number. We use the data and setup (e.g., converting to vorticity form) from \cite{li2022learning} and select $\text{Re} = 5000$, which corresponds to a challenging turbulent flow. Models trained on this turbulent dataset have been observed to systematically attenuate high frequencies~\citep{localno}. Given initial condition $u(\cdot, 0) = u_0$, we learn the evolution operator $u_0 \mapsto u(\cdot, h)$ for some fixed $h$. The learned evolution operator can be applied $k \in \mathbb{N}$ times to predict the state at arbitrary time $kh$.

We apply S3C to three different popular backbones, Fourier neural operator (FNO)~\citep{fno}, U-Net (adapting the architecture used in \citep{gupta2022towards, berner2026principled}), and the local neural operator (LocalNO)~\citep{localno}. We train separate models on resolutions $64 \times 64$ and $128 \times 128$. We evaluate using relative $L^2$, $H^1$, and a filtered $L^2$ loss $\text{HF}_{k}$ that sums squared error terms only over all the modes with wavenumber larger than $k$. 

\begin{table}[t]
\centering
%
\begin{minipage}[c]{0.50\linewidth}
\centering
\caption{Turbulent Navier-Stokes autoregressive forecasting error on
$64 \times 64$ data. All errors are reported $\times 10^{-2}$. Backbones have $O(10^7)$ parameters; S3C adds $O(10^4)$.}
\label{tab:navier_stokes_rollout_64}
\scriptsize
\setlength{\abovetopsep}{3pt}
\setlength{\tabcolsep}{4pt}
\begin{tabular}{@{}lc cc cc cc@{}}
\toprule
& & \multicolumn{2}{c}{rel. $L^2$} & \multicolumn{2}{c}{rel. $H^1$} & \multicolumn{2}{c}{rel. $\text{HF}_{32}$} \\
\cmidrule(lr){3-4} \cmidrule(lr){5-6} \cmidrule(lr){7-8}
Backbone & Steps & Base & \textbf{+S3C} & Base & \textbf{+S3C} & Base & \textbf{+S3C} \\
\midrule
\multirow{6}{*}{FNO}
 & 1  & 10.0 & \textbf{\phantom{0}9.8} & 17.3 & \textbf{17.1} & 58.8 & \textbf{56.5} \\
 & 2  & 12.7 & \textbf{12.5}           & 22.6 & 22.6           & 65.2 & \textbf{63.6} \\
 & 4  & 16.3 & \textbf{16.1}           & 29.8 & \textbf{29.7} & 71.2 & \textbf{70.3} \\
 & 6  & 19.5 & \textbf{19.3}           & 35.9 & \textbf{35.6} & 76.2 & \textbf{75.9} \\
 & 8  & 23.0 & \textbf{22.7}           & 42.2 & \textbf{41.7} & \textbf{81.9} & 82.0 \\
 & 10 & 26.7 & \textbf{26.5}           & 48.7 & \textbf{48.2} & \textbf{88.0} & 88.5 \\
\midrule
\multirow{6}{*}{U-Net}
 & 1  & \phantom{0}8.5 & \textbf{\phantom{0}6.9} & 14.4 & \textbf{11.4} & 46.5 & \textbf{40.0} \\
 & 2  & 12.8           & \textbf{\phantom{0}9.9} & 22.8 & \textbf{17.2} & 56.3 & \textbf{49.2} \\
 & 4  & 19.5           & \textbf{14.6}           & 35.3 & \textbf{26.1} & 68.8 & \textbf{60.2} \\
 & 6  & 24.9           & \textbf{18.8}           & 45.0 & \textbf{33.6} & 79.2 & \textbf{69.0} \\
 & 8  & 30.1           & \textbf{22.9}           & 53.7 & \textbf{40.9} & 88.8 & \textbf{77.8} \\
 & 10 & 35.2           & \textbf{27.2}           & 62.0 & \textbf{48.2} & 97.3 & \textbf{86.3} \\
\midrule
\multirow{6}{*}{LocalNO}
 & 1  & \phantom{0}6.1 & \textbf{\phantom{0}4.8} & \phantom{0}9.2 & \textbf{\phantom{0}7.3} & 42.9 & \textbf{33.2} \\
 & 2  & \phantom{0}8.0 & \textbf{\phantom{0}6.6} & 13.1           & \textbf{10.9}           & 49.0 & \textbf{40.6} \\
 & 4  & 11.4           & \textbf{\phantom{0}9.4} & 20.1           & \textbf{16.6}           & 57.2 & \textbf{47.8} \\
 & 6  & 15.1           & \textbf{11.8}           & 27.2           & \textbf{21.4}           & 68.6 & \textbf{52.8} \\
 & 8  & 18.7           & \textbf{14.2}           & 33.7           & \textbf{25.8}           & 79.8 & \textbf{57.8} \\
 & 10 & 22.7           & \textbf{16.6}           & 40.6           & \textbf{30.1}           & 90.3 & \textbf{63.0} \\
\bottomrule
\end{tabular}
\end{minipage}%
\hfill
%
\begin{minipage}[c]{0.45\linewidth}
\centering
\captionsetup{type=figure}
\includegraphics[width=\linewidth]{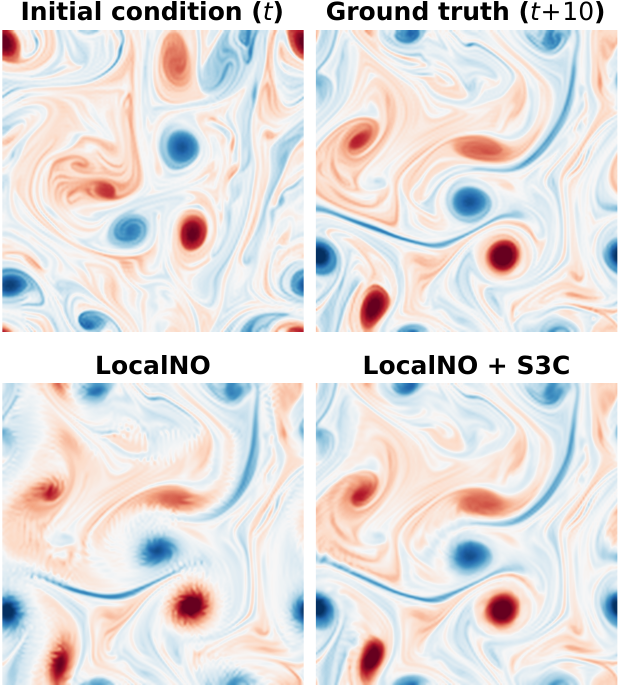}
\caption{Navier-Stokes 10-step forecasting visualization with LocalNO backbone. Best viewed on screen. Interpolated for clarity.}
\label{fig:navier_stokes_128_visualization}
\end{minipage}
\end{table}

From Table~\ref{tab:navier_stokes_rollout_64} and Figure~\ref{fig:navier_stokes_128_visualization}, we see that S3C improves the backbone performance across almost all losses and backbones. Figure~\ref{fig:navier_stokes_128_visualization} visualizes how gains at higher frequencies at one-step prediction propagate to correct coarse structure at later steps. We observe that the gains are greater for LocalNO and U-Net since both have explicit local layers that aid in capturing high-frequencies. On the other hand, FNO's explicit mode truncation gives it an inductive bias towards lower frequencies. As such, S3C is not as effective at inducing the model to learn high frequencies. While S3C is backbone-agnostic, its performance capacity is ultimately determined by the backbone architecture. Our full results can be found in Appendix~\ref{appdx:additional_NS_evolution}, where \emph{S3C brings up to 54\% $L^2$ improvement}.

Following the setup in \citet{li2022learning}, we also consider the 1d Kuramoto-Sivashinsky equation,
\begin{equation}
    \frac{\partial u}{\partial t} = -u \frac{\partial u}{\partial x} - \frac{\partial^2 u}{\partial x^2} - \frac{\partial^4 u}{\partial x^4},
\end{equation}
where $x \in [0,32\pi]$ with periodic boundary conditions and we train at resolution $64$. Specifically, we find that S3C substantially improves super-resolution temporal evolution at resolutions $128$ and $256$. Numerical results can be found in Table~\ref{tab:ks_fno_superres} and full results in Appendix~\ref{appdx:additional_KS_evolution}. Our full results on the compressible Euler equation can be found in Appendix~\ref{appdx:euler_results}.

\begin{table}[htbp]
\centering
\caption{KS equation autoregressive rollout super-resolution results with an FNO backbone (trained at resolution $64$) at resolutions $128$ and $256$. All errors are reported $\times 10^{-2}$.}
\label{tab:ks_fno_superres}
\scriptsize
\setlength{\tabcolsep}{3pt}
\begin{tabular}{@{}c cc cc cc cc cc cc@{}}
\toprule
& \multicolumn{6}{c}{Resolution $128$} & \multicolumn{6}{c}{Resolution $256$} \\
\cmidrule(lr){2-7} \cmidrule(lr){8-13}
& \multicolumn{2}{c}{rel. $L^2$} & \multicolumn{2}{c}{rel. $H^1$} & \multicolumn{2}{c}{rel. $\text{HF}_{32}$} & \multicolumn{2}{c}{rel. $L^2$} & \multicolumn{2}{c}{rel. $H^1$} & \multicolumn{2}{c}{rel. $\text{HF}_{32}$} \\
\cmidrule(lr){2-3} \cmidrule(lr){4-5} \cmidrule(lr){6-7} \cmidrule(lr){8-9} \cmidrule(lr){10-11} \cmidrule(lr){12-13}
Steps & Base & \textbf{+S3C} & Base & \textbf{+S3C} & Base & \textbf{+S3C} & Base & \textbf{+S3C} & Base & \textbf{+S3C} & Base & \textbf{+S3C} \\
\midrule
 1  & 0.57 & \textbf{0.28} & 0.66 & \textbf{0.30} & 24.8 & \textbf{11.9} & 0.57 & \textbf{0.27} & 1.73 & \textbf{0.82} & 24.7 & \textbf{11.5} \\
 2  & 0.96 & \textbf{0.40} & 1.10 & \textbf{0.45} & 41.4 & \textbf{16.7} & 0.96 & \textbf{0.39} & 2.89 & \textbf{1.14} & 41.2 & \textbf{16.1} \\
 4  & 1.36 & \textbf{0.47} & 1.56 & \textbf{0.55} & 58.6 & \textbf{19.2} & 1.36 & \textbf{0.45} & 4.09 & \textbf{1.30} & 58.4 & \textbf{18.4} \\
 6  & 1.51 & \textbf{0.49} & 1.73 & \textbf{0.58} & 64.8 & \textbf{19.5} & 1.51 & \textbf{0.47} & 4.52 & \textbf{1.32} & 64.6 & \textbf{18.7} \\
 8  & 1.56 & \textbf{0.51} & 1.79 & \textbf{0.60} & 66.7 & \textbf{19.5} & 1.57 & \textbf{0.49} & 4.66 & \textbf{1.33} & 66.6 & \textbf{18.7} \\
 10 & 1.59 & \textbf{0.54} & 1.82 & \textbf{0.63} & 67.3 & \textbf{19.5} & 1.59 & \textbf{0.52} & 4.71 & \textbf{1.35} & 67.2 & \textbf{18.7} \\
\bottomrule
\end{tabular}
\end{table}

\subsection{PDE smoothing problem}
\label{sec:smoothing}

We consider the PDE smoothing problem~\citep{calvello2026operator} as a well-defined deterministic spectral extrapolation problem. We train 1-d and 2-d variants of S3C on the 1-d Kuramoto-Sivashinsky (KS) equation (see Appendix~\ref{appdx:pde_smoothing}) and 2-d Navier-Stokes from Section~\ref{sec:NS}, respectively.

For these settings, let $u(\cdot,t)$ denote the true infinite-dimensional state at time $t$ and let $v(\cdot, t)$ be a truncation of $u$ onto a finite set of Fourier bases. Formally the smoothing problem consists of learning the mapping $v(\cdot, [0,t]) \mapsto u(\cdot, t)$. For tractability, we instead learn the approximation $v(\cdot, [t_0, t]) \mapsto u(\cdot, t)$ by conditioning the model on a previous finite history of discrete time steps. Practically, we consider mapping Fourier-downsampled low resolution history to high resolution solutions of the KS and Navier-Stokes equations. We train models on the resolution $32 \mapsto 128$ map for KS and on resolution $32 \times 32 \mapsto 64 \times 64$ for Navier-Stokes.

Across several backbones, we find that S3C improves the performance on the smoothing problem, seen as more accurate Fourier spectra and sharper high-frequency details that were suppressed by the base model (See Appendix~\ref{appdx:pde_smoothing} for more results). In capturing the challenging exponential decay of the KS equation, \emph{we find S3C capable of extrapolating the tail beyond its training domain,} whereas the base FNO's spectrum tail quickly diverges beyond the training regime (Figure~\ref{fig:ks_spectrum_main}). In the same figure, we also compare S3C against an analogous Fourier amplitude loss term, which computes the squared error between the Fourier amplitudes for modes outside a radius. We find S3C substantially outperforms it at spectral extrapolation. Our full results, including the challenging Navier-Stokes setting, can be found in Appendix~\ref{appdx:pde_smoothing}. Ablations for S3C can be found in Appendix~\ref{appdx:full_ablations}.

\subsection{Image super-resolution}
\label{sec:image_super_res}
To validate S2WC, we consider the arbitrary-scale deterministic super-resolution lineage of \cite{liif, lte, ciaosr}. Following their setup, we train on DIV2K-train~\citep{div2k}, containing 800 2K-resolution images. We also evaluate on the standard test sets DIV2K-val, Set5~\citep{set5}, Set14~\citep{set14}, B100~\citep{b100}, Urban100~\citep{urban100}, and Manga109~\citep{manga109}. We train our model using the SwinIR~\citep{swinir} backbone without upsampling layers, and in Appendix~\ref{appdx:image_super_resolution_full} we present additional results on the RDN~\citep{zhang2018residual} backbone.

\begin{table}[t]
\centering
\caption{Quantitative comparison of super-resolution methods with a SwinIR backbone. We report PSNR (dB) at $\times 2$, $\times 3$, and $\times 4$; higher is better. \textbf{Bold} and \underline{underline} denote the best and second-best result in each column, out of selected baselines. Numbers for prior methods taken from \cite{ciaosr}, where $\dagger$ denotes entries reproduced by \cite{lte}.}
\label{tab:sr_swinir_comparison}
\scriptsize
\setlength{\abovetopsep}{3pt}
\setlength{\tabcolsep}{3pt}
\resizebox{\linewidth}{!}{%
\begin{tabular}{@{}l ccc ccc ccc ccc ccc ccc@{}}
\toprule
& \multicolumn{3}{c}{DIV2K-val} & \multicolumn{3}{c}{Set5} & \multicolumn{3}{c}{Set14}
& \multicolumn{3}{c}{B100} & \multicolumn{3}{c}{Urban100} & \multicolumn{3}{c}{Manga109} \\
\cmidrule(lr){2-4} \cmidrule(lr){5-7} \cmidrule(lr){8-10}
\cmidrule(lr){11-13} \cmidrule(lr){14-16} \cmidrule(lr){17-19}
Method
& $\times 2$ & $\times 3$ & $\times 4$
& $\times 2$ & $\times 3$ & $\times 4$
& $\times 2$ & $\times 3$ & $\times 4$
& $\times 2$ & $\times 3$ & $\times 4$
& $\times 2$ & $\times 3$ & $\times 4$
& $\times 2$ & $\times 3$ & $\times 4$ \\
\midrule
SwinIR
& --- & --- & ---
& \textbf{38.35} & \textbf{34.89} & 32.72
& 34.14 & \underline{30.77} & 28.94
& \underline{32.44} & 29.37 & 27.83
& 33.40 & 29.29 & 27.07
& \underline{39.60} & 34.74 & 31.67 \\
SwinIR-MetaSR
& 35.15$^\dagger$ & 31.40$^\dagger$ & 29.33$^\dagger$
& 38.26 & 34.77 & 32.47
& 34.14 & 30.66 & 28.85
& 32.39 & 29.31 & 27.75
& 33.29 & 29.12 & 26.76
& 39.46 & 34.62 & 31.37 \\
SwinIR-LIIF
& 35.17$^\dagger$ & 31.46$^\dagger$ & 29.46$^\dagger$
& 38.28 & 34.87 & 32.73
& 34.14 & 30.75 & 28.98
& 32.39 & 29.34 & 27.84
& 33.36 & 29.33 & 27.15
& 39.57 & 34.68 & 31.71 \\
SwinIR-LTE
& \underline{35.24} & \underline{31.50} & \underline{29.51}
& \underline{38.33} & \textbf{34.89} & \textbf{32.81}
& \textbf{34.25} & \textbf{30.80} & \textbf{29.06}
& \underline{32.44} & \underline{29.39} & \underline{27.86}
& \underline{33.50} & \textbf{29.41} & \underline{27.24}
& \textbf{39.63} & \underline{34.79} & \textbf{31.79} \\
\textbf{SwinIR-S2WC (ours)}
& \textbf{35.28} & \textbf{31.52} & \textbf{29.54}
& 38.31 & \underline{34.88} & \underline{32.74}
& \underline{34.20} & 30.76 & \underline{29.02}
& \textbf{32.47} & \textbf{29.41} & \textbf{27.88}
& \textbf{33.52} & \underline{29.38} & \textbf{27.28}
& 39.49 & \textbf{34.87} & \underline{31.76} \\
\bottomrule
\end{tabular}}
\end{table}

\begin{figure}[ht]
    \centering
    \includegraphics[width=\linewidth]{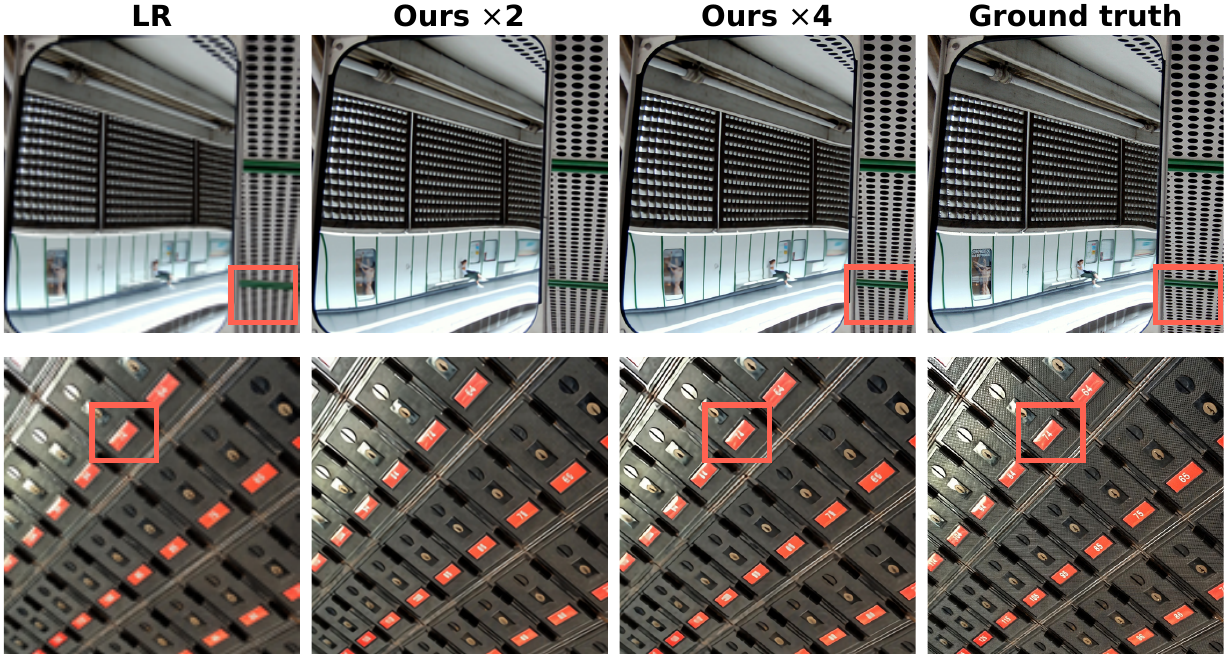}
    \caption{S2WC predictions on Urban100 center crops. Red boxes added for emphasis. Best viewed on screen and zoomed-in.}
    \label{fig:sr_grid_urban100_main}
\end{figure}

In our experiments, S2WC achieves competitive results against prior methods on $2\times$, $3 \times$, and $4\times$ super-resolution (Table~\ref{tab:sr_swinir_comparison}). From Figure~\ref{fig:sr_grid_urban100_main}, we also observe that S2WC is capable of reproducing the small details that are not immediately visible in the low resolution input (e.g., holes and mailbox numbers in the images). We want to emphasize that these image super-resolution benchmarks are highly competitive and achieving state-of-the-art performance depends on the choice of backbone and on heavily-engineered architectures. Our goal with S2WC is to demonstrate the expressive range of the cascade decoder design space, showing that advanced modules such as cross attention fit into our framework. As such, our aim is not to achieve state-of-the-art results but to perform competitively against well-established baselines. We compare with MetaSR~\citep{metasr}, LIIF~\citep{liif}, and LTE~\citep{lte}, three foundational architectures in the arbitrary-scale super-resolution literature. To demonstrate the ability of our method to extrapolate to unseen scales, in Table~\ref{tab:sr_out_of_scale} we also show that S2WC achieves competitive results extrapolating to scales unseen during training. Full experimental details are in Appendix~\ref{appdx:image_super_resolution_full}.

\subsection{Complementarity with existing methods}
\label{sec:complementarity_s3c}
In this paper, we incorporate self-similarity as an inductive bias to correct spectral attenuation. We evaluate S3C with other successful prior techniques for mitigating spectral attenuation and find that it often acts as a complementary improvement. For instance, comparing the performance of FNO and LocalNO in Table~\ref{tab:navier_stokes_rollout_64}, we observe that the latter outperforms the former on one-step prediction. Indeed, LocalNO~\citep{localno} itself introduces two parallel branches to FNO to enable it to better capture high frequency detail. In our experiments, we observe that S3C improves LocalNO by a much larger margin than it does for FNO. The modifications of LocalNO from FNO complement with S3C to compound the performance improvements of each over the baseline FNO. In Table~\ref{tab:hfs_comp_small}, we compare S3C with high-frequency scaling (HFS)~\citep{khodakarami2025mitigating}, a lightweight module for reducing spectral bias in neural operators that learns a scaling factor to boost latent high-frequency content. While both S3C and HFS both improve the performance of the backbone model (with S3C leading to a larger performance improvement), together they outperform each module individually. Full results across backbones and losses can be found in Appendix~\ref{appdx:complementarity_full}.

%
\begin{table}[htbp]
\begin{minipage}[c]{0.55\linewidth}
\centering
\caption{Complementarity of high-frequency scaling (HFS) and S3C on LocalNO backbone for $64 \times 64$ Navier-Stokes autoregressive rollout. Together, both modules outperform each individually.}
\label{tab:hfs_comp_small}
\scriptsize
\setlength{\abovetopsep}{3pt}
\setlength{\tabcolsep}{2.2pt}
\begin{tabular}{@{}c cccc cccc@{}}
\toprule
& \multicolumn{4}{c}{rel. $L^2$} & \multicolumn{4}{c}{rel. $H^1$} \\
\cmidrule(lr){2-5} \cmidrule(lr){6-9}
Steps & Base & +HFS & +S3C & \textbf{+HFS+S3C} & Base & +HFS & +S3C & \textbf{+HFS+S3C} \\
\midrule
 1 & \phantom{0}6.1 & \phantom{0}6.0 & \phantom{0}4.8 & \textbf{\phantom{0}4.7} & \phantom{0}9.2 & \phantom{0}9.1 & \phantom{0}7.3 & \textbf{\phantom{0}7.2} \\
 2 & \phantom{0}8.0 & \phantom{0}7.9 & \phantom{0}6.6 & \textbf{\phantom{0}6.5} & 13.1           & 13.0           & 10.9           & \textbf{10.7}           \\
 4 & 11.4           & 11.3           & \phantom{0}9.4 & \textbf{\phantom{0}9.2} & 20.1           & 20.0           & 16.6           & \textbf{16.2}           \\
 6 & 15.1           & 14.9           & 11.8           & \textbf{11.5}           & 27.2           & 26.9           & 21.4           & \textbf{20.8}           \\
 8 & 18.7           & 18.5           & 14.2           & \textbf{13.8}           & 33.7           & 33.2           & 25.8           & \textbf{25.0}           \\
10 & 22.7           & 22.3           & 16.6           & \textbf{16.1}           & 40.6           & 39.7           & 30.1           & \textbf{29.2}           \\
\bottomrule
\end{tabular}
\end{minipage}%
\hfill
%
\begin{minipage}[c]{0.40\linewidth}
\centering
\captionsetup{type=figure}
\includegraphics[width=\linewidth]{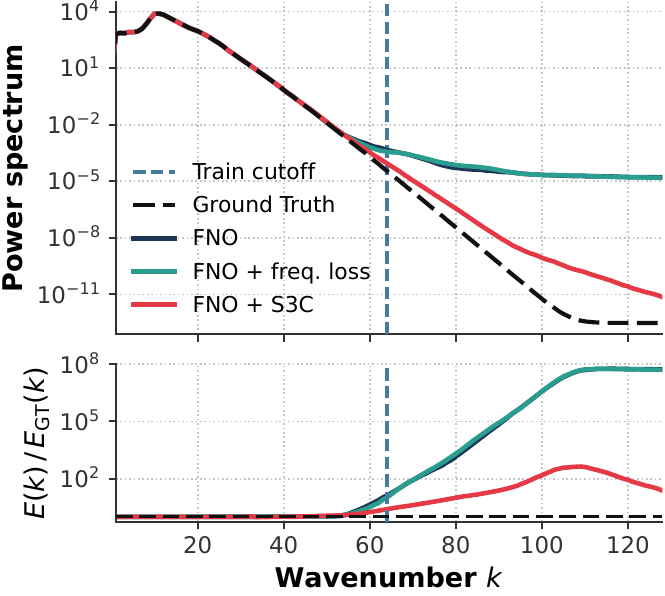}
\caption{KS spectral extrapolation.}
\label{fig:ks_spectrum_main}
\end{minipage}
\end{table}

\section{Conclusion and future work}
\label{sec:conclusion}

In this paper, we mitigate spectral attenuation by incorporating the self-similarity of natural signals as an architectural inductive bias. We formalize this inductive bias and characterize when it can be parameterized efficiently. We introduce \emph{self-similar cascade decoders}, a family of lightweight scale-recurrent modules that iteratively correct attenuated fine scales. We develop S3C and S2WC, two self-similar cascade decoder modules, and apply them to PDE and imaging problems. In future work, it would be interesting to further explore this design space for more expressive domain-specific architectures and new, parameter-efficient generative architectures.





\subsubsection*{Acknowledgments}
We thank Julius Berner and Gabe Guo for the helpful discussion. M.L-S. acknowledges support by the National Science Foundation (NSF) Graduate Research Fellowship Program under Grant DGE-2146755. S.E. acknowledges support from the Stanford Institute for Human-Centered Artificial Intelligence, NSF Grant 1651565, the Office of Naval Research Grant N00014-23-1-2159, and Chan Zuckerberg Biohub. Any opinions, findings, and conclusions or recommendations expressed in this material are those of the authors and do not necessarily reflect the views of the National Science Foundation.

\bibliography{iclr2027_conference}
\bibliographystyle{iclr2027_conference}

\appendix
\section{Intuition}
\label{appdx:intuition}

\subsection{Empirical validation of theoretical results in a synthetic setting}
\label{appdx:empirical_theory}
We design a synthetic example to empirically validate the theoretical results presented in Section~\ref{sec:theory}. Specifically, we consider a 1d signal on the torus $[0,2\pi)$ with non-negative integer frequencies. We consider dyadic bands with $B_k = [8\cdot2^k, 16\cdot 2^k)$, specifically for $k = 0, \dots 8$. We consider a zero-shot extrapolation regime, where we fit a shared operator on the maps from seen bands $B_0 \to B_1$ and $B_1 \to B_2$ and extrapolate by mapping from $B_2$ to $B_k$ for $k = 2, \dots, 8$.

\begin{figure}[t]
\centering
\begin{subfigure}{0.49\linewidth}
  \centering
  \includegraphics[width=\linewidth]{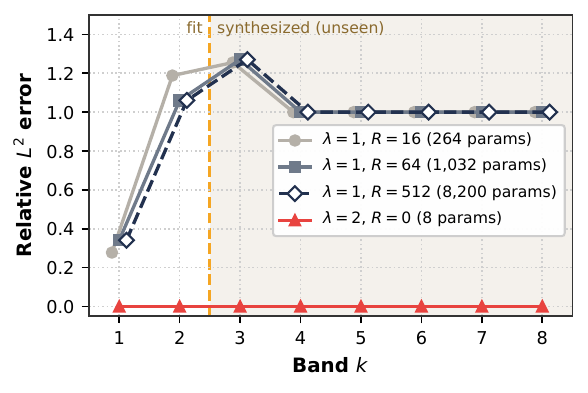}
  \caption{}
  \label{fig:toy_synthesis}
\end{subfigure}
\hfill
\begin{subfigure}{0.42\linewidth}
  \centering
  \includegraphics[width=\linewidth]{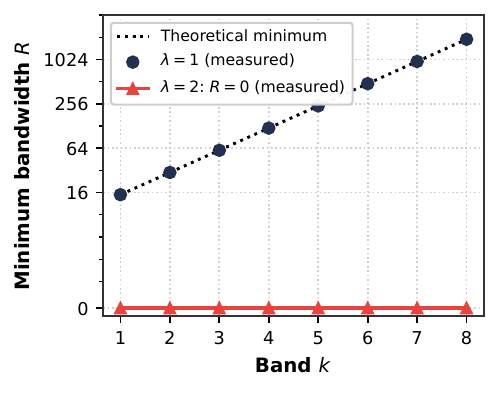}
  \caption{}
  \label{fig:toy_bandwidth}
\end{subfigure}
\caption{Empirical validation of theoretical results on a synthetic 1d power law decay example. (a) \textbf{Parameters shared across scales:} $\lambda = 2$ is able to fit the training bands and extrapolate unseen bands up to machine precision, whereas $\lambda = 1$ is unable to, even with an increasing number of fitted parameters. (b) \textbf{Independent parameters per scale:} The minimum spatial required bandwidth required to fit the data requires under $\lambda = 1$ matches the exponential theoretical minimum.}
\label{fig:empirical_validation}
\end{figure}

For $\xi \in B_0$, we draw the coefficients $(a + ib)/\sqrt{2}$ independently from $a,b \sim \mathcal{N}(0,1)$. Let $\hat B(\xi)$ denote the coefficients of the base scale $(k = 0)$. For each $k$ and $\xi \in B_0$, we define
\begin{equation*}
\hat w_k(2^k \xi) = g(\xi)^k \hat B(\xi),
\end{equation*}
with $\hat w_k(\xi)= 0$ otherwise. We define a non-constant
\begin{equation*}
g(\xi) = \frac{1}{2} (1 + 0.3 \cos(2\pi(\xi - 8)/8)).
\end{equation*}
We use $n_\text{train} = n_\text{test} = 512$ random draws of $\hat B(\xi)$ for training and testing, and we compare $\lambda \in \{1, 2\}$ by directly instantiating the Fourier-space operator following the notation in Lemma~\ref{lem:routing_identity}:
\begin{equation*}
\widehat{S\phi}(\xi) = \sum_{\zeta} \tilde \alpha(\xi - \lambda \zeta, \zeta) \hat{\phi}(\zeta),
\end{equation*}
which can be computed as a matrix-vector multiplication across scales. Since the target is self-similar, we parameterize $\tilde \alpha$ with a shared rule $\tilde \alpha(\eta, \zeta) = h(\eta, u(\zeta))$, with $u(\zeta) = \zeta / 2^k \in B_0$ for $\zeta \in B_k$. We directly parameterize a shared set of parameters $h \in \mathbb{C}^{8 \times (2R+1)}$, where the spatial bandwidth $R$ is defined such that $\tilde \alpha(\eta, \zeta) = 0$ for $|\eta| > R$. Since the output is linear with respect to the parameters $h$, we directly solve for the parameters using least squares, bypassing the need for gradient-based training. Trained on $k \in \{1,2\}$ under this shared parameterization, we present our results in Figure~\ref{fig:toy_synthesis}.

We also empirically demonstrate that if parameters are not shared across scales and are instead independently learned per-scale, the minimal required spatial bandwidth to achieve zero error follows the expected theoretical value: constant across scales for $\lambda = 2$ but increasing as a function of $k$ for $\lambda = 1$. See Figure~\ref{fig:toy_bandwidth}.

\subsection{Validation of theoretical results on empirical datasets}
\label{appdx:dilational_translational_validation}

In Examples 1 and 2 in Section~\ref{sec:theory}, we present simple parameterizations of power law and exponential decays. In this section, we implement these parameterizations on the empirical datasets studied in this paper. We fit parameters using least squares up to a maximal training resolution (and corresponding Nyquist frequency), and we evaluate on unseen frequency bands whether dyadic (dilational) or fixed-width (translational) parameterizations perform best for each dataset. We focus on matching the spectral decay rate, providing error in terms of log energy. We use resolutions of 64 for each dataset and evaluate up to the maximal available resolution, up to $1024 \times 1024$ for DIV2K images. Our theoretical results predict that the power law decays (all the presented datasets besides Kuramoto-Sivashinsky) should be better captured by the dyadic parameterization, whereas exponential decays (Kuramoto-Sivashinsky) should be better captured by the fixed-width parameterization.

{Our results can be found in Table~\ref{tab:dil_trans_real_k4} (fit on modes $4 \leq k < 32$) and Table~\ref{tab:dil_trans_real_k16} (fit on modes $16 \leq k < 32$). For the former, we find that dilational spacing is more accurate in $96$-$100\%$ of power law PDE samples and in $74$-$97\%$ of image samples. On the Kuramoto-Sivashinsky equation, fixed-width spacing is more accurate in every sample, as expected. For the results fit on modes $16 \leq k < 32$ (the same low-mode cutoff as used in our S3C experiments), we find that the theory-predicted operator still outperforms the alternative on the median error, although to a lesser margin, which is expected since the operators are fit only on a single band and must extrapolate to several unseen bands.

\begin{table}[t]
\centering
\caption{Median errors (with inter-quartile ranges in brackets) between dyadic and fixed-width parameterizations fitted to modes $4 \leq k < 32$ on all datasets.}
\label{tab:dil_trans_real_k4}
\small
\setlength{\tabcolsep}{5pt}
\begin{tabular}{@{}l c cc c@{}}
\toprule
Data & Unseen bands & Dyadic (dilation) & Fixed-width (translation) & Theory-predicted better \\
\midrule
\multirow{2}{*}{Navier-Stokes}
 & 32--64   & \textbf{0.08 [0.04, 0.13]} & 0.55 [0.46, 0.65]          & \phantom{0}99\% \\
 & 64--128  & \textbf{0.27 [0.15, 0.41]} & 1.79 [1.52, 2.06]          & 100\%           \\
\midrule
\multirow{2}{*}{Kuramoto-Sivashinsky}
 & 32--64   & 2.14 [1.97, 2.32]          & \textbf{1.28 [1.06, 1.51]} & 100\%           \\
 & 64--128  & 7.83 [7.58, 8.10]          & \textbf{5.31 [4.85, 5.83]} & 100\%           \\
\midrule
\multirow{2}{*}{Euler (density)}
 & 32--64   & \textbf{0.12 [0.07, 0.17]} & 0.47 [0.38, 0.53]          & \phantom{0}96\% \\
 & 64--128  & \textbf{0.55 [0.43, 0.68]} & 1.61 [1.30, 1.86]          & \phantom{0}97\% \\
\midrule
\multirow{2}{*}{Euler (pressure)}
 & 32--64   & \textbf{0.05 [0.02, 0.08]} & 0.59 [0.55, 0.62]          & 100\%           \\
 & 64--128  & \textbf{0.26 [0.19, 0.33]} & 2.13 [2.03, 2.24]          & 100\%           \\
\midrule
\multirow{2}{*}{Euler (momentum)}
 & 32--64   & \textbf{0.10 [0.06, 0.15]} & 0.56 [0.51, 0.61]          & \phantom{0}99\% \\
 & 64--128  & \textbf{0.43 [0.33, 0.54]} & 2.10 [1.88, 2.27]          & 100\%           \\
\midrule
\multirow{4}{*}{DIV2K}
 & 32--64   & \textbf{0.11 [0.05, 0.21]} & 0.45 [0.29, 0.60]          & \phantom{0}86\% \\
 & 64--128  & \textbf{0.22 [0.10, 0.42]} & 1.61 [1.14, 2.08]          & \phantom{0}91\% \\
 & 128--256 & \textbf{0.37 [0.16, 0.67]} & 4.13 [2.96, 5.23]          & \phantom{0}95\% \\
 & 256--512 & \textbf{0.54 [0.26, 0.99]} & 9.16 [6.57, 11.59]         & \phantom{0}97\% \\
\midrule
\multirow{3}{*}{Urban100}
 & 32--64   & \textbf{0.20 [0.09, 0.35]} & 0.45 [0.22, 0.65]          & \phantom{0}74\% \\
 & 64--128  & \textbf{0.36 [0.12, 0.72]} & 1.57 [0.85, 2.11]          & \phantom{0}81\% \\
 & 128--256 & \textbf{0.48 [0.26, 1.14]} & 3.63 [2.25, 5.20]          & \phantom{0}92\% \\
\midrule
\multirow{3}{*}{Manga109}
 & 32--64   & \textbf{0.12 [0.05, 0.22]} & 0.43 [0.27, 0.56]          & \phantom{0}81\% \\
 & 64--128  & \textbf{0.22 [0.10, 0.51]} & 1.44 [0.94, 1.86]          & \phantom{0}82\% \\
 & 128--256 & \textbf{0.68 [0.30, 1.10]} & 3.25 [2.12, 4.23]          & \phantom{0}83\% \\
\midrule
\multirow{2}{*}{BSDS100}
 & 32--64   & \textbf{0.14 [0.08, 0.25]} & 0.57 [0.35, 0.71]          & \phantom{0}86\% \\
 & 64--128  & \textbf{0.24 [0.09, 0.55]} & 1.86 [1.26, 2.29]          & \phantom{0}86\% \\
\midrule
Set5
 & 32--64   & \textbf{0.17 [0.13, 0.32]} & 0.48 [0.28, 0.57]          & \phantom{0}75\% \\
\midrule
\multirow{2}{*}{Set14}
 & 32--64   & \textbf{0.15 [0.08, 0.25]} & 0.49 [0.28, 0.63]          & \phantom{0}86\% \\
 & 64--128  & \textbf{0.41 [0.21, 0.77]} & 1.54 [1.07, 2.20]          & \phantom{0}86\% \\
\bottomrule
\end{tabular}
\end{table}

\begin{table}[t]
\centering
\caption{Median errors (with inter-quartile ranges in brackets) between dyadic and fixed-width parameterizations fitted to modes $16 \leq k < 32$ on all datasets.}
\label{tab:dil_trans_real_k16}
\small
\setlength{\tabcolsep}{5pt}
\begin{tabular}{@{}l c cc c@{}}
\toprule
Data & Unseen bands & Dyadic (dilation) & Fixed-width (translation) & Theory-predicted better \\
\midrule
\multirow{2}{*}{Navier-Stokes}
 & 32--64   & \textbf{0.08 [0.04, 0.13]} & 0.11 [0.06, 0.18]          & \phantom{0}58\% \\
 & 64--128  & \textbf{0.41 [0.28, 0.54]} & 0.53 [0.32, 0.75]          & \phantom{0}59\% \\
\midrule
\multirow{2}{*}{Kuramoto-Sivashinsky}
 & 32--64   & 0.48 [0.27, 0.69]          & \textbf{0.25 [0.12, 0.42]} & \phantom{0}82\% \\
 & 64--128  & 4.37 [3.99, 4.75]          & \textbf{1.59 [0.99, 2.19]} & 100\%           \\
\midrule
\multirow{2}{*}{Euler (density)}
 & 32--64   & \textbf{0.07 [0.03, 0.11]} & 0.13 [0.08, 0.18]          & \phantom{0}69\% \\
 & 64--128  & \textbf{0.43 [0.31, 0.55]} & 0.65 [0.45, 0.83]          & \phantom{0}68\% \\
\midrule
\multirow{2}{*}{Euler (pressure)}
 & 32--64   & \textbf{0.03 [0.01, 0.06]} & 0.18 [0.15, 0.21]          & \phantom{0}94\% \\
 & 64--128  & \textbf{0.20 [0.14, 0.28]} & 0.94 [0.84, 1.04]          & \phantom{0}99\% \\
\midrule
\multirow{2}{*}{Euler (momentum)}
 & 32--64   & \textbf{0.05 [0.02, 0.09]} & 0.18 [0.13, 0.23]          & \phantom{0}83\% \\
 & 64--128  & \textbf{0.30 [0.18, 0.43]} & 0.93 [0.74, 1.11]          & \phantom{0}91\% \\
\midrule
\multirow{4}{*}{DIV2K}
 & 32--64   & \textbf{0.10 [0.04, 0.18]} & 0.18 [0.10, 0.30]          & \phantom{0}73\% \\
 & 64--128  & \textbf{0.23 [0.10, 0.42]} & 0.83 [0.48, 1.23]          & \phantom{0}83\% \\
 & 128--256 & \textbf{0.40 [0.19, 0.70]} & 2.35 [1.42, 3.37]          & \phantom{0}88\% \\
 & 256--512 & \textbf{0.63 [0.28, 1.05]} & 5.49 [3.48, 7.65]          & \phantom{0}92\% \\
\midrule
\multirow{3}{*}{Urban100}
 & 32--64   & \textbf{0.15 [0.07, 0.29]} & 0.26 [0.14, 0.38]          & \phantom{0}76\% \\
 & 64--128  & \textbf{0.33 [0.15, 0.66]} & 0.97 [0.55, 1.43]          & \phantom{0}85\% \\
 & 128--256 & \textbf{0.54 [0.28, 1.01]} & 2.49 [1.37, 3.76]          & \phantom{0}87\% \\
\midrule
\multirow{3}{*}{Manga109}
 & 32--64   & \textbf{0.13 [0.06, 0.22]} & 0.21 [0.12, 0.34]          & \phantom{0}70\% \\
 & 64--128  & \textbf{0.31 [0.15, 0.53]} & 0.82 [0.40, 1.24]          & \phantom{0}73\% \\
 & 128--256 & \textbf{0.58 [0.26, 1.15]} & 1.90 [0.88, 2.98]          & \phantom{0}70\% \\
\midrule
\multirow{2}{*}{BSDS100}
 & 32--64   & \textbf{0.11 [0.04, 0.19]} & 0.19 [0.09, 0.31]          & \phantom{0}76\% \\
 & 64--128  & \textbf{0.26 [0.12, 0.46]} & 0.75 [0.41, 1.15]          & \phantom{0}78\% \\
\midrule
Set5
 & 32--64   & \textbf{0.13 [0.07, 0.18]} & 0.16 [0.08, 0.25]          & \phantom{0}45\% \\
\midrule
\multirow{2}{*}{Set14}
 & 32--64   & \textbf{0.13 [0.06, 0.25]} & 0.25 [0.18, 0.38]          & \phantom{0}82\% \\
 & 64--128  & \textbf{0.26 [0.19, 0.54]} & 1.25 [0.71, 1.40]          & \phantom{0}82\% \\
\bottomrule
\end{tabular}
\end{table}

\subsection{Representing the Weierstrass function}
\label{appdx:weierstrass}
The Weierstrass function is a well-known example of a \emph{fractal curve} which everywhere continuous but nowhere differentiable. Intuitively, its roughness is an example the type of signal representable by our self-similar scale-recurrent procedure.

From Eq.~\ref{eq:schauder}, we can represent a signal $f$ as
\begin{equation*}
    f = v_0 + \sum_{k=0}^\infty w_k = v_0 + w_0 + \sum_{k=1}^\infty S w_{k-1},
\end{equation*}
with the repeated self-similarity operator $S$. Take the special case when the integral operator $S$ (see formal definition in Eq.~\ref{eq:operator_appdx}) is defined with respect to the Dirac measure at $0$, so that
\begin{equation*}
    (S\phi)(x) = \alpha(x)\phi(\lambda x).
\end{equation*}
Let $\mathcal{X} = [-1,1] \subset \R$, fix $\alpha(x) = a \in (0,1)$, and set $B(x) = \cos(x)$, and let $v_0 = w_{-1} = B$ such that $w_k = S^{k+1}B$. Since $\|S\|_\text{op} = a\lambda^{-1/2} < 1$ (for $\lambda > 1)$, the affine map $T\phi = S\phi + B$ is a contraction and thus converges to a unique fixed point by the Banach fixed point theorem:
\begin{equation*}
    \Phi = \sum_{n=0}^\infty S^nB = \sum_{n=0}^\infty a^n \cos(\lambda^n x).
\end{equation*}
By Hardy's extension of Weierstrass's construction, this series is continuous everywhere and nowhere differentiable precisely when $a\lambda \geq 1$. Since $a < 1$, then $\lambda > 1/a > 1$. Thus, for the fixed point to maintain this ``rough'' property requires $\lambda > 1$, corroborating the result in Theorem~\ref{thm:main_informal}.

\subsection{Details on synthetic fractal approximation problem}
\label{appdx:toy_fractal}

Inspired by the Weierstrass function, we create a synthetic setting to demonstrate the benefits of a self-similarity architectural prior as well as the spectral attenuation of standard neural networks. We create a problem with the special case of self-similarity: exact self-similarity across scales. In other words, finer scales that \emph{can be perfectly reconstructed} from the coarse ones. We define the ground truth analytically as a cascading series of arbitrary depth, with fine scales constructed from coarser ones. We consider the function approximation problem using implicit neural representations. Specifically, we construct a sequence of fields $\{\psi_0, \psi_1, \dots, \psi_k, \dots\}$ such that subsequent fields exhibit higher-frequency content, motivated by the Weierstrass function. We use a baseline SIREN, a $k$-scale-conditioned SIREN, and a self-similar SIREN (developed from our theory) to motivate self-similarity as a prior.

\paragraph{Problem setup} In particular, we fix a smooth phase field $\Phi: [0,1)^2 \to \R$, drawn as a single instance of a Gaussian random field with periodic boundary conditions. The field has power spectrum $\propto |\xi|^{-\alpha}$, with $\alpha = 5.5$ and sampled on a $2048 \times 2048$ grid, normalized to zero mean and unit variance and then scaled to standard deviation $0.15$. In $x = (x_1,x_2) \in \R^2$, define the base
\begin{equation}
    \Psi_0(x) = \cos(2\pi[x_1 + \Phi(x_1,x_2)]) \cos(2\pi[x_2+\Phi(x_1,x_2)]).
\end{equation}
The $K$-level target is given by
\begin{equation}
    \label{eq:toy_fractal_gt}
    \Psi_K(x) = \sum_{k=0}^K c^k \Psi_0(2^k x) = \sum_{k=0}^K \psi_k,
\end{equation}
with periodic boundary conditions on $[0,1)^2$. We set $c = \frac{1}{2}$.

This target exhibits the following properties:
\begin{enumerate}
    \item \textbf{Exact scale invariance:} The level-$k$ target is the base $w_0$ evaluated at dyadically dilated coordinates and scaled by $c^k$, making the target field exhibit exact self-similarity in scale as $k \to \infty$.
    \item \textbf{Power-law decay:} The decaying $c^k$ amplitude drives the power spectrum to decay as a power law.
    \item \textbf{Non-trivial structure: } For trivial $\Phi = 0$, the base reduces to a separable product of cosines, and the target $\Psi_K$ becomes a fixed sum of axis-aligned harmonics. We initialize a non-trivial $\Phi$ to produce harder structure for the underlying SIREN to learn.
\end{enumerate}

We train on scales $K \in \{0, 1, 2\}$ on a uniform grid of resolution $64 \times 64$ and evaluate the models on unseen scales $K > 2$ at the higher resolution of $1024 \times 1024$. This disentangles the resolution from the scale axis.

We compare three variants of SIREN~\citep{sitzmann2020implicit}: (1) a baseline SIREN trained on $K = 2$, (2) a SIREN $K$-conditioned trained on $K \in \{0, 1, 2\}$, and (3) a self-similar SIREN derived from the theory introduced in Section~\ref{sec:theory}. The SIREN architecture uses four sinusoidal layers of width 256 with $\omega_0 = 30$ and standard SIREN initialization. Coordinates are mapped to $[-1,1]$.

\paragraph{Self-similar SIREN} The network learns to estimate $\Psi_0$, the base generator of $\Psi_K$. Given the prediction $\widehat \Psi_0$, the predicted output is given by
\begin{equation*}
    \widehat \Psi_K(x) = \sum_{k=0}^K c^k \mathcal{P}\left[\widehat \Psi_0 \right] (2^k x),
\end{equation*}
where $\mathcal{P}$ is a low-pass filter. This takes the same series form as introduced in Section~\ref{sec:theory} and which defines ground truth operator (Eq.~\ref{eq:toy_fractal_gt}).

Following the form in Eq.~\ref{eq:operator}, the detail fields $\psi_k := c^k \Psi_0(2^k x)$ satisfy $\psi_{k+1} = S\psi_k$, where
\begin{equation}
    \alpha(x, \omega) = c p(\omega) \hspace{3em} (S\phi)(x) = c(p * \phi)(2x),
\end{equation}
with $\lambda = 2$ and $p$ a low-pass filter. Equivalently, the partial sums $\Psi_K$ satisfy the affine recurrence $\Psi_{K+1} = T\Psi_K$ with $T\phi = S\phi + \Psi_0$, which admits a unique fixed point under the Banach fixed point theorem.

In practice, we implement this in Fourier space. Given $\Psi_k$, the operator $S$ can be implemented as
\begin{enumerate}
    \item Take the full discrete Fourier transform of $\Psi_k$, of shape $N \times N$.
    \item Apply a low-pass filter in Fourier space by taking the centered $N/2 \times N/2$ frequencies.
    \item Dilate and zero-insert add odd frequencies to shape $N \times N$.
    \item Take the inverse Fourier transform and multiply by $c$ to return $\Psi_{k+1}$.
\end{enumerate}

\paragraph{Conditional SIREN} A third input channel is passed in containing $2K / K_\text{max} - 1$, a scale encoding, with $K_\text{max} = 2$ during training. This feature normalization maps the input to the range $[-1,1]$. The conditional SIREN is never trained on $K > 2$ and is thus not expected to generalize outside of the training range for $K$. We include it for reference, as explicit conditioning is a common architectural trick for out-of-distribution generalization in neural architectures.

\paragraph{Training details} We train for 20,000 steps using Adam on $L^2$, with initial learning rate of $10^{-3}$, which is annealed to $10^{-7}$ during training. We use a weight decay of $10^{-6}$.

\paragraph{Results and discussion} In our experiments, we see that the self-similar SIREN achieves near-zero error across all scales, including those $K > 2$ unseen during training. In contrast, conditional SIREN is unable to generalize to unseen scales. See Figure~\ref{fig:toy_fractal_appdx}.

\begin{figure}[t]
\centering
\begin{subfigure}{0.49\linewidth}
  \centering
  \includegraphics[width=\linewidth]{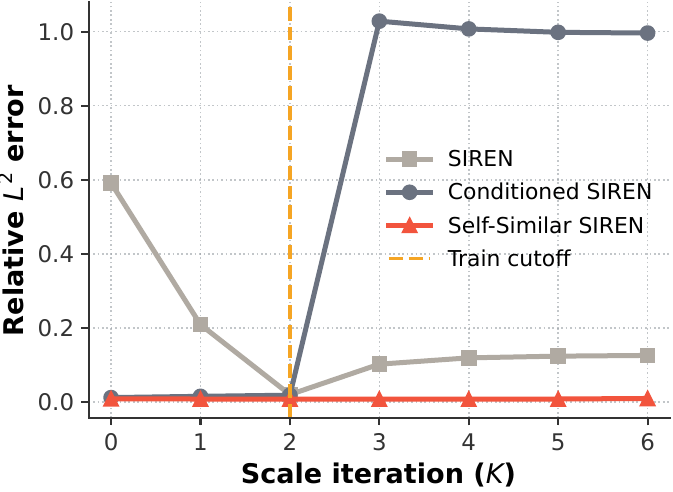}
  \caption{}
  \label{fig:toy_error_vs_k}
\end{subfigure}
\hfill
\begin{subfigure}{0.49\linewidth}
  \centering
  \includegraphics[width=\linewidth]{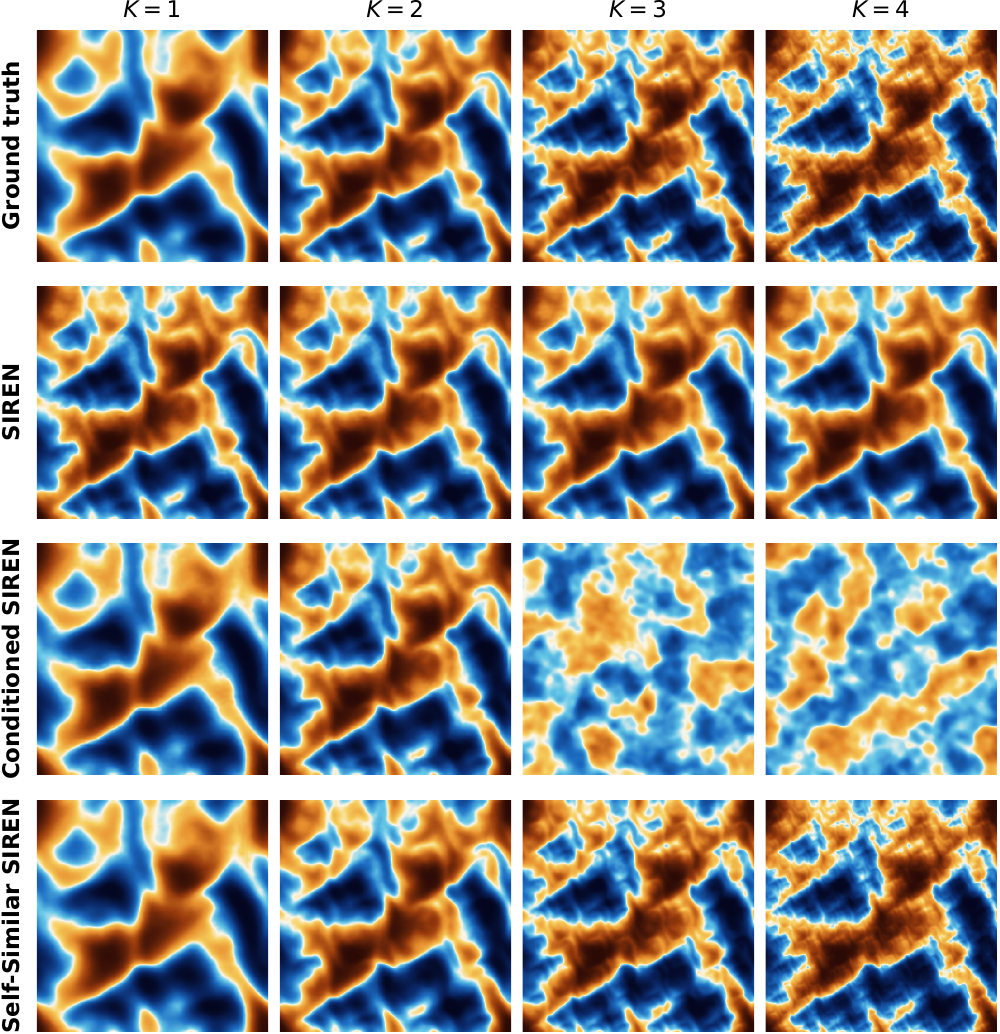}
  \caption{}
  \label{fig:toy_progression_visual}
\end{subfigure}
\caption{Quantitative (a) and qualitative (b) comparisons between SIREN, conditional SIREN, and self-similar SIREN on the toy fractal problem. Best viewed on screen.}
\label{fig:toy_fractal_appdx}
\end{figure}

In this toy experiment, we acknowledge that the comparison between the three models is not equivalent: self-similar SIREN structurally incorporates the series upon which the ground truth operator is defined. In contrast, conditional SIREN cannot reasonably be expected to generalize to unseen scales because the scale conditioning takes the model into a regime unseen during training. Likewise, the baseline SIREN (without scale conditioning) is trained only on $K = 2$ and thus will never output more high frequency content than what is contained at $K = 2$.

We thus emphasize that the results of these experiments are merely meant to be illustrative as a toy example. The conditional SIREN comparison shows that simple scale-conditioning cannot be expected to generalize to arbitrarily fine scales. We provide the standard SIREN as a baseline to show the high-frequency features that models miss when their predicted spectra diverge from the truth beyond the training resolution, which we consistently observe among the baseline architectures in the PDE problems we consider in the main experiments (Section~\ref{sec:results}).

\section{Discussion and Related Works}
\label{appdx:discussion_related_works}
\subsection{Related Works}
\label{appdx:related_works}

Coarse-to-fine scale hierarchies are well-explored in deep learning architectures. In generative modeling, a coarse-to-fine generation procedure has been explicitly embedded into generative pipelines~\citep{ho2022cascaded, li2025fractal, tian2024visual}, including across different bases~\citep{huang2025spectralar, chen2026everything}. Traditional diffusion models have been observed to implicitly generate outputs in a coarse-to-fine manner~\citep{dieleman2024diffusion}. In this paper, we join the coarse-to-fine lineage but focus on self-similarity across scales as an explicit architectural prior, instantiated as a parameter-efficient and model-agnostic decoder module.

The scale-equivariant CNN literature~\citep{cohen2016group, sosnovik2019scale, worrall2019deep} is rich and closely related to our coarse-to-fine operator via filter dilation. Some prior work has also considered generalization to unseen scales~\citep{jansson2022scale}. While scale-equivariant architectures primarily target scale equivariance of internal representations with respect to the inputs, we instead explore the problem of synthesizing unseen finer modes from a smooth input dominated by coarser modes.

Self-similarity has been employed for natural image super-resolution both classically~\citep{glasner2009super} and in neural architectures~\citep{shocher2018zero}. For instance, MS-LapSRN~\citep{lai2018fast} introduces a progressive coarse-to-fine super-resolution approach with parameters shared across scales, where each level predicts a residual and uses transposed convolution to upsample. In Section~\ref{sec:scale_recurrence} and Appendix~\ref{appdx:special_case_derivations}, we discuss how transposed convolutions from deep learning are a special case of our framework. As such, MS-LapSRN can be similarly seen as an instantiation of our cascade decoder family, instantiated in the zero-spline basis. Our proposed S2WC module is an instantiation using local attention and in the wavelet basis. Similarly, CS-NL~\citep{mei2020image} introduces cross-scale non-local attention between latent features and their downsampled counterparts, which is similar to the cross-scale attention used in our proposed S2WC architecture. However, in contrast, we propose a cross-scale cascade that shares weights across scales. More generally, the self-similarity prior is sufficiently strong to also enable image encoding and compression~\citep{jacquin1992image, neuralcollage}. In neural PDE solvers, scale-consistency has also been used for generalization across scales and PDE parameters~\citep{li2025scale}.

Self-similarity and scale invariance has also been explored in the classical models for decades, such as in the context of large eddy simulation~\citep{meneveau2000scale}. For instance, \citet{domaradzki1997subgrid} introduce a subgrid-scale model and construct a one-octave extension in Fourier space with phases that are informed by the grid-scale resolved dynamics; our proposed S3C can be interpreted as a learned variant that retains the backbone's phase information at higher scales. RainFARM~\citep{rebora2006rainfarm} introduces a stochasic rainfall downscaling approach by fitting and extrapolating a power law decay on the power spectrum of the coarse field, with random infilled phases. In contrast, S3C presents a learned mechanism for extrapolating the spectral decay and uses backbone-predicted phase information rather than RainFARM's stochastic alternative. \citet{davis1998wavelet} identifies a correspondence between fractal image coding and a coarse-to-fine map on Haar wavelet coefficients. Our theoretical framework can be interpreted as extending and generalizing this insight to a general family of operators and bases, as well as characterizing when the single scale-shared operator admits a parameterization independent of the number of scales. We also propose to incorporate such operators as learnable neural network modules.

Neural operators~\citep{neuraloperator, azizzadenesheli2024neural} generalize neural networks to function-to-function mappings. Several works have identified spectral attenuation at high frequencies~\citep{qin2024toward,  khodakarami2025mitigating}, particularly those unseen during training. While accurately predicting unseen modes is ill-posed in general~\citep{sakarvadia2026false}, we show that a self-similarity inductive bias enables extrapolation to unseen modes for particular problems.

\subsection{Discussion and Limitations}
\label{appdx:discussion}

In this paper, we identify \emph{spectral attenuation} as a consistent phenomenon across fields and domains where neural networks struggle to resolve fine spatial scales. We observe that this phenomenon is inconsistent with the approximate self-similarity exhibited by many natural signals. As such, we consider incorporating self-similarity across scales as an explicit architectural inductive bias. Our motivation is not to replace existing architectures, but rather to supplement them in a way that their attenuated fine scales can be corrected without affecting the accurately predicted coarse scales.

Naturally, since the self-similar cascade decoders are a family of decoder modules attached to a backbone predictor, they cannot guarantee performance improvements independently of their backbones. Indeed, the self-similarity prior assumes that coarse scales are correctly predicted by the backbone. While the spectral attenuation phenomenon is empirically observed to correctly learn coarse scales at the expense of fine scales, a severely underfitting backbone that cannot learn the coarse scales will likely not see a significant performance boost with the proposed modules.

While most natural signals do not exhibit exact self-similarity, the theoretical and practical relaxations we introduce (e.g., state-dependent recurrence and S3C acting on amplitudes only) still enable substantial performance improvements over baselines in our experiments. However, our current deterministic architectures may not be most useful in mitigating spectral attenuation coming from one-to-many mappings, as a generative framework is often the natural scheme in such a case. A generative extension of our proposed self-similar cascade decoders is an interesting direction we leave for future work.

\section{Full theoretical results}
\label{appdx:proofs}

\subsection{Full statement and proof of Theorem~\ref{thm:main_informal}}
\label{appdx:thm_formal}

\subsubsection{Preliminaries}
Recall that the Fourier transform of valid $\phi$ on $\R^d$ is given by
\begin{equation*}
    \widehat \phi(\xi) = (2\pi)^{-d/2} \int_{\R^d} \phi(x) \ e^{-i \xi \cdot x} \ dx.
\end{equation*}
We write the full Fourier transform of (kernel) $\alpha(x, \omega)$ on $\R^d \times \R^d$ as
\begin{equation*}
    \widetilde \alpha(\eta_x, \eta_\omega) = (2\pi)^{-d} \int_{\R^d} \int_{\R^d} \alpha(x, \omega) \ e^{-i\eta_x \cdot x} e^{-i\eta_\omega \cdot \omega} \ d\omega \ dx.
\end{equation*}
For $\gamma> 1$ and $k \in \mathbb{N}$, we formally define the Fourier bands and detail spaces:
\begin{align*}
    B_k &= \{\xi \in \R^d : \gamma^k \leq \|\xi\| \leq \gamma^{k+1}\} \\
    W_k &= \{f \in L^2(\R^d) : \esssupp \widehat f \subseteq B_k \}.
\end{align*}
For $0 < \varepsilon < \gamma - 1$, also recall:
\begin{equation*}
    I^\varepsilon_k = \{\xi : (1 + \varepsilon)\gamma^k \leq \|\xi\| \leq \gamma^{k+1}\}.
\end{equation*}
Finally, recall the definition of our generalized operator
\begin{equation}
\label{eq:operator_appdx}
    (S_{\alpha, \lambda} \phi)(x) = \int_{\R^d} \alpha(x, \omega) \phi(\lambda x - \omega)  \ d\mu(\omega),
\end{equation}
where we may drop the dependence of $S$ on $\alpha, \lambda$ if it is clear from context. For the primary results and the less formal presentation in the main text, we default to the Lebesgue measure $d\mu(\omega) = d\omega$, but some cases we prove in this appendix rely on non-Lebesgue choices of $d\mu(\omega)$.

Finally, we define the frequency support of $\alpha$ in the spatial dimensions by
\begin{equation}
\label{eq:alpha_freq_supp}
    P_x(\alpha) = \overline{\{\eta_x : \exists \ \eta_\omega \textrm{ s.t. } \widetilde\alpha(\eta_x, \eta_\omega) \neq 0\}}.
\end{equation}
We say that $\alpha$ is $R$-bandlimited if
\begin{equation*}
    P_x(\alpha) \subseteq \overline{B}(0, R),
\end{equation*}
the closed ball of radius $R$.

For the results below, we select the convenient sufficient regularity assumption that $\alpha \in \mathcal{S}(\R^{2d})$, the Schwartz space on $\R^{2d}$. For $\phi \in W_k$, then $\hat \phi$ is supported on a finite-measure set and is in $L^1$ by Cauchy-Schwarz. With the regularity assumptions on $\alpha$, we have that $\alpha \in L^1$ as well, so these conditions on $\hat \phi$ and $\alpha$ makes the resulting integrals absolutely integrable and enables the use of Fubini's theorem.

Although we are formally considering $\alpha \in \mathcal{S}(\R^{2d})$, the following results also hold for broader kernel classes whenever $S_{\alpha,\lambda}$ and the Fourier transforms can be appropriately defined. Furthermore, we formulate the analysis here on $\R^d$ for simplicity. However, in practical cases we may consider $\mathcal{X} \subset \R^d$. In these cases, we can consider $\phi = F|_\mathcal{X}$, where $F$ is an ambient function defined over $\R^d$. The operator acting on $f$ can also be defined by the restriction of the operator acting on $F$ to $\mathcal{X}$. The results thus follow on the ambient signal $F$ with no distinction. If one instead wishes to use $L^2(\mathcal{X})$ as the intrinsic space for the underlying signal, one may wish to replace the Fourier transform with a different domain-dependent operator, whereby the resulting theory is analogous but not identical verbatim to this Euclidean setting.

\subsubsection{Primary results}
We now present and prove the formal statement for Theorem~\ref{thm:main_informal}.

\begin{lemma}
\label{lem:routing_identity}
    Let $\alpha \in \mathcal{S}(\R^{2d})$ and suppose that $\phi \in L^2(\R^d)$ has finite-measure Fourier support. Then,
    \begin{equation*}
        \widehat{S\phi} (\xi) = \int_{\R^d} \widetilde \alpha(\xi - \lambda \zeta, \zeta) \widehat \phi(\zeta) \ d\zeta.
    \end{equation*}
\end{lemma}
\begin{proof}
    We have that
    \begin{equation*}
        \phi(\lambda x - \omega) = (2 \pi)^{-d/2} \int \widehat \phi(\zeta) \ e^{i \lambda \zeta \cdot x} e^{-i\zeta \cdot \omega} \ d\zeta.
    \end{equation*}
    Substituting this into the definition of $S\phi$, taking the Fourier transform, and applying Fubini's theorem, we get
    \begin{align*}
        \widehat{S\phi}(\xi) &= (2\pi)^{-d} \int \widehat \phi(\zeta) \left[\int \int \alpha(x, \omega) \ e^{-i(\xi - \lambda \zeta) \cdot x} e^{-i \zeta \cdot \omega} d\omega \ dx \right] d\zeta \\
        &= \int \widetilde \alpha(\xi - \lambda \zeta, \zeta) \widehat \phi(\zeta) \ d\zeta,
    \end{align*}
    by definition of the joint transform of $\alpha$.
\end{proof}

Next, consider some measurable source and target frequency sets $E,F \subseteq \R^d$, respectively. Define
\begin{equation*}
    d_{\lambda, E}(\xi) = \textrm{dist}(\xi, \lambda E) := \inf_{\zeta \in E} \|\xi - \lambda \zeta\|
\end{equation*}
and the routing gaps
\begin{align*}
    \Delta_\textrm{some}(F, E;\lambda) &= \essinf_{\xi \in F} d_{\lambda, E}(\xi) \\
    \Delta_\textrm{all}(F, E;\lambda) &= \esssup_{\xi \in F} d_{\lambda, E}(\xi).
\end{align*}
Then, we can prove the following theorem.
\begin{theorem}
\label{thm:formal}
    Let $\esssupp \widehat \phi \subseteq E$ and let $\alpha$ be $R$-bandlimited in $x$. Then, $\widehat{S_{\alpha, \lambda} \phi}(\xi) = 0$ for almost every $\xi$ such that $d_{\lambda, E}(\xi) > R$. Equivalently,
    \begin{equation*}
        \esssupp \widehat{S_{\alpha, \lambda} \phi} \subseteq \overline{\lambda E + \overline{B}(0,R)}.
    \end{equation*}
    Consequently,
    \begin{enumerate}
        \item If $\| \mathbbm{1}_F \widehat{S\phi} \|_{L^2} > 0$, then $R \geq \Delta_\textrm{some}(F, E; \lambda)$
        \item If $\widehat{S\phi} \neq 0$ almost everywhere on $F$, then $R \geq \Delta_\textrm{all}(F, E; \lambda)$.
    \end{enumerate}
\end{theorem}
\begin{proof}
    If $d_{\lambda, E}(\xi) > R$, then for every $\zeta \in E$ we have
    \begin{equation*}
        \| \xi - \lambda \zeta \| > R,
    \end{equation*}
    and since $\alpha$ is $R$-spatially bandlimited, we have
    \begin{equation*}
        \widetilde \alpha(\xi - \lambda \zeta, \zeta) = 0.
    \end{equation*}
    Using this and the fact that $\esssupp \widehat{\phi} \subseteq E$, from Lemma~\ref{lem:routing_identity} we thus have that $\widehat{S_{\alpha, \lambda}\phi}(\xi) = 0$. We can then show the two lower bounds on $R$ by contradiction:
    \begin{enumerate}
        \item If instead $R < \Delta_\textrm{some}(F, E; \lambda)$, then $R < d_{\lambda, E}(\xi)$ for almost every $\xi \in F$. Thus, $\widehat{S\phi}(\xi) = 0$ for almost every $\xi \in F$, so $\|\mathbbm{1}_F \widehat{S\phi} \|_{L^2} = 0$, a contradiction. Hence, $R \geq \Delta_\textrm{some}(F, E; \lambda)$.
        \item If instead $R < \Delta_\textrm{all}(F, E; \lambda)$, then by definition of the essential supremum, the set $F_R = \{\xi \in F : d_{\lambda, E}(\xi) > R\}$ has positive measure. Thus, for every $\xi \in F_R$, we have $\widehat{S\phi}(\xi) = 0$, which contradicts the claim that $\widehat{S\phi} \neq 0$ almost everywhere on $F$. Hence, $R \geq \Delta_\textrm{all}(F, E; \lambda)$.
    \end{enumerate}
\end{proof}

This leads us to an important corollary.
\begin{corollary}
    Suppose that $0 < \lambda \leq 1$ and let $\phi \in W_{k-1}$ with $\alpha$ $R$-bandlimited spatially. If
    \begin{equation*}
        \| \mathbbm{1}_{I^\varepsilon_k} \widehat{S\phi} \|_{L^2} > 0,
    \end{equation*}
    then $R \geq \varepsilon \gamma^k$.
\end{corollary}
\begin{proof}
    For $\zeta \in B_{k-1}$,
    \begin{equation*}
        \| \lambda \zeta\| \leq \lambda \|\zeta\| \leq \gamma^k.
    \end{equation*}
    For $\xi \in I^\varepsilon_k$,
    \begin{equation*}
        \|\xi\| \geq (1+\varepsilon)\gamma^k.
    \end{equation*}
    Then,
    \begin{equation*}
        \| \xi - \lambda \zeta \| \geq \|\xi\| - \lambda \| \zeta\| \geq \varepsilon \gamma^k.
    \end{equation*}
    Applying Theorem~\ref{thm:formal} with $E = B_{k-1}$, $F= I^\varepsilon_k$ and recognizing that
    \begin{equation*}
        \Delta_\textrm{some}(F,E; \lambda) \geq \varepsilon \gamma^k
    \end{equation*}
    proves the corollary, since $R \geq \Delta_\textrm{some}(F,E; \lambda)$.
\end{proof}
In particular, this gives us the special case of standard $\alpha(x, \omega) = \alpha(\omega)$ and ``spatially-varying'' convolutions. The former is incapable of routing energy to the target frequency band, while the latter requires geometrically scaling $x$-bandwidth.

So far, we have treated the scaling factor $\gamma$ in the Fourier bands $B_k$ to be potentially distinct from the $\lambda$ scaling factor in the operator definition $S_{\alpha, \lambda}$. Now, we prove that these must coincide to similarly enable the kernel to remain bandlimited. First, we define
\begin{equation*}
    D_k(\lambda) = \sup_{\xi \in B_k} \textrm{dist}(\xi, \lambda B_{k-1}).
\end{equation*}

\begin{proposition}
\label{prop:scale_pin}
    With the above definition of $D_k(\lambda)$, we have that
    \begin{equation*}
        D_k(\lambda) = \max \left\{\gamma^{k-1} (\lambda - \gamma)_+, \gamma^k (\gamma - \lambda)_+ \right\},
    \end{equation*}
    with sequence $\{D_k(\lambda)\}_k$ only bounded in $k$ if and only if $\lambda = \gamma$.
\end{proposition}
\begin{proof}
    The distance from a point of radius $\rho$ to an annulus with inner and outer radii $u,v$ respectively is
    \begin{equation*}
        (u - \rho)_+ + (\rho - v)_+,
    \end{equation*}
    where $(\cdot)_+$ denotes $\max\{\cdot, 0\}$. $D_k(\lambda)$ takes a maximum of this expression over $B_k$. This maximum must occur at one of the radial endpoints of $B_k$: either $\gamma^{k}$ or $\gamma^{k+1}$. Substituting in $u = \lambda \gamma^{k-1}$ and $v = \lambda \gamma^{k}$ and checking both of these endpoints against cases $\lambda = \gamma, \lambda > \gamma, \lambda < \gamma$, we get
    \begin{equation*}
        D_k(\lambda) = \max \{\gamma^{k-1}(\lambda - \gamma)_+, \gamma^k(\gamma - \lambda)_+\},
    \end{equation*}
    as desired.

    If $\lambda < \gamma$, then the second term above grows as $\gamma^k$. If $\lambda > \gamma$, the first term grows as $\gamma^{k-1}$. Hence $D_k(\lambda)$ remains bounded if and only if $\lambda = \gamma$.
\end{proof}
\begin{remark}
    Treating $I^\varepsilon_k$ as the target instead of $B_k$ enables a slight relaxation of $\gamma$ within an $\varepsilon$-dependent ball around $\lambda$.
\end{remark}

\begin{corollary}
    Suppose a single $R < \infty$, independent of $k$, is used by kernel $\alpha$, and for every $k$ there exists some $\phi_k \in W_{k-1}$ such that $\widehat{S_{\alpha, \lambda}\phi_k} \neq 0$ almost everywhere on $B_k$. Then, $\gamma = \lambda$.
\end{corollary}
\begin{proof}
    Theorem~\ref{thm:formal} gives that $R \geq D_k(\lambda)$ for all $k$. Proposition~\ref{prop:scale_pin} shows that $D_k(\lambda)$ is unbounded unless $\gamma = \lambda$.
\end{proof}

Finally, we will now prove the existence of a kernel $\alpha$ with spatial bandwidth $R > 0$ that satisfies the desired spectral routing properties.
\begin{theorem}
\label{thm:existence}
    Let $\lambda > 1$ and suppose the target family $F_k$ satisfies $F_k \subseteq \lambda B_{k-1}$ for all $k$. Then, for any $R > 0$, there exists some kernel $\alpha_R \in \mathcal{S}(\R^{2d})$ with $R$-spatial bandlimit, such that for every $k$ there exists some $\phi_k \in W_{k-1}$ with
    \begin{equation*}
        \widehat{S_{\alpha_R, \lambda}\phi_k}(\xi) > 0
    \end{equation*}
    for almost every $\xi \in F_k$. In particular, this can be applied to $F_k = B_k$.
\end{theorem}
\begin{proof}
    Let us choose some real, even $h \in C^\infty_c(\R^d)$, the space of infinitely differentiable functions with compact support, such that $h \geq 0$, $\supp h \subseteq \overline{B}(0,R)$, and $h(p) > 0$ for $\|p\| < R/2$. If we let $\chi = \mathcal{F}^{-1} h$, with $\mathcal{F}$ denoting the Fourier transform, and let $\alpha(\omega)$ be a Schwartz function whose Fourier transform is strictly positive everywhere (e.g., a Gaussian). Define the factorized kernel
    \begin{equation*}
        \alpha_R(x, \omega) = \chi(x)\alpha(\omega),
    \end{equation*}
    and thus
    \begin{equation*}
        \widetilde \alpha_R(p,\zeta) = h(p) \widehat{\alpha}(\zeta),
    \end{equation*}
    which has spatial bandwidth at most $R$. For each $k$, define $\phi$ such that
    \begin{equation*}
        \widehat{\phi}_k = \mathbbm{1}_{B_{k-1}}.
    \end{equation*}
    From Lemma~\ref{lem:routing_identity}, we thus have that
    \begin{equation*}
        \widehat{S_{\alpha_R, \lambda}}\phi_k(\xi) = \int_{B_{k-1}} h(\xi - \lambda \zeta) \widehat{\alpha}(\zeta) \ d\zeta.
    \end{equation*}
    For almost every $\xi \in F_k \subseteq \lambda B_{k-1}$, $\zeta_0 = \xi / \lambda$ lies within $B_{k-1}$. Thus, a sufficiently-small positive-measure neighborhood of $\zeta_0$ remains in $B_{k-1}$ and satisfies $\|\xi - \lambda \zeta \| < R/2$. By assumption, both $h$ and $\widehat{\alpha}$ are positive there, so the integral is positive. Hence, $S_{\alpha_R, \lambda}$ routes positive energy for almost all target $\xi \in F_k$.
\end{proof}

Thus, we have shown that a dilation factor of $\lambda > 1$ is necessary for an $R$-bandlimited kernel $\alpha$ to cover the full next band $B_k$ from an input in $B_{k-1}$. We have also shown that there exists such a valid kernel $\alpha$ that transports the energy in this way.

Since this result is independent of $k$, in the scale-recurrent paradigm, we share the kernel $\alpha$ (and hence the operator $S_{\alpha, \lambda}$) between scales.

\subsection{Scale recurrence derivations and convergence proof}
\label{appdx:scale_convergence_proof}

Expanding on Section~\ref{sec:scale_recurrence}, we first show the derivation of the coefficients of $Sw_{k-1}$ in $W_k$ space, which shows that we can express the operator $S$ at scale $k$ as a matrix $A^{(k)}$ mapping between the coefficients between $W_{k-1}$ and $W_k$ with respect to a basis of each space.

Given the basis $\{\varphi^{(k-1)}_m\}$ for $W_{k-1}$, we can express $w_{k-1} = \sum_{m=1}^M c^{(k-1)}_m \varphi_m^{(k-1)}(x)$ for some coefficients $\{c^{(k-1)}_m\}$. Substituting this into the definition of operator $S$, we get
\begin{align*}
    (Sw_{k-1})(x) &= \int_\mathcal{X} \alpha(x, \omega) \left[\sum_{m=1}^M c_m \varphi_m^{(k-1)}(\lambda x - \omega) \right] \ d\omega \\
    &= \sum_{m=1}^M c^{(k-1)}_m \left[\int_\mathcal{X} \alpha(x, \omega) \varphi_m^{(k-1)} (\lambda x - \omega) \ d\omega \right].
\end{align*}
Applying the projection operator $P_{W_k}$ by taking the inner product with $\{\varphi_n^{(k)}\}_{n=1}^N$, basis of $W_k$, we find the new coefficients in $W_k$ space:
\begin{align}
\label{eq:basis_matrix}
    c^{(k)}_n = \left\langle \varphi_n^{(k)}, Sw_{k-1}\right\rangle_{L^2} &= \int_\mathcal{X} \varphi_n^{(k) *}(x) (Sw_{k-1})(x) \ dx \nonumber \\
    &= \sum_{m=1}^M c^{(k-1)}_m \underbrace{\left[\int_\mathcal{X} \int_\mathcal{X} \varphi_n^{(k)*}(x) \ \alpha(x, \omega) \ \varphi_m^{(k-1)}(\lambda x - \omega) \ d\omega \ dx \right]}_{A^{(k)}_{n,m}},
\end{align}
where $A^{(k)} \in \mathbb{C}^{N \times  M}$ represents $\tilde S_k = P_{W_k} S$, the structured linear transformation that maps the coefficients of $W_{k-1}$ to those of $W_k$.

We now show sufficient conditions on $A^{(k)}$ for the series (Eq.~\ref{eq:series}) to converge in $L^2$. Let $c^{(k)} \in \mathbb{C}^{N}$ be a vector of coefficients for $w_k \in W_k$ when projected onto the orthonormal basis $\{\varphi_n^{(k)}\}_{n=1}^{N}$, and let $c^{(0)}$ be a vector of coefficients for the base signal $v_0 \in V_0$. We know by Parseval's identity that
\begin{equation*}
    \| w_k \|_{L^2} = \|c^{(k)}\|_{\ell_2}.
\end{equation*}
Given matrix $A^{(k)}$, the finite-dimensional operation of the operator $S$ over the coefficient space at scale $k$, we can bound $\|c^{(k)}\|_{\ell_2}$ by
\begin{equation*}
    \|c^{(k)}\|_{\ell_2} \leq \|A^{(k)}\|_\text{op} \cdot \|c^{(k-1)}\|_{\ell_2},
\end{equation*}
and unrolling recursively,
\begin{equation*}
    \|c^{(k)}\|_{\ell_2} \leq \left( \prod_{j=1}^k \|A^{(j)}\|_\text{op} \right) \|c^{(0)}\|_{\ell_2}.
\end{equation*}
For the series $\sum_k w_k$ to converge absolutely, we require
\begin{align*}
    \sum_{k=1}^\infty \|w_k\|_{L^2} &= \sum_{k=1}^\infty \|c^{(k)}\|_{\ell^2} < \infty \\
    \sum_{k=1}^\infty \|c^{(k)}\|_{\ell^2} &\leq \|c^{(0)}\|_{\ell_2} \sum_{k=1}^\infty \left( \prod_{j=1}^k \|A^{(j)}\|_\text{op} \right),
\end{align*}
so by the ratio test the sufficient condition for convergence in $L^2$ is
\begin{equation}
\label{eq:convergence_condition_linear}
    \limsup_{k \to \infty} \|A^{(k)}\|_\text{op} < 1.
\end{equation}
The convergence proof in $L^2$ in coefficient space is easily adapted for input-dependent operators $A(v_k)$. The state-independent proof does not directly apply in this case because it holds only for a predefined trajectory of $(v_0, v_1, \dots)$ and $(A^{(1)}, A^{(2)}, \dots)$. However, if we institute the uniform bound
\begin{equation}
    \sup_{v \in \mathcal{F}} \|A(v)\|_\text{op} \leq \beta < 1,
\end{equation}
then we get that
\begin{equation*}
    \|c^{(k)}\|_{\ell_2} \leq \|A(v_{k-1})\|_\text{op} \cdot \|c^{(k-1)}\|_{\ell_2} \leq \beta \|c^{(k-1)}\|_{\ell_2} \leq \beta^k \|c^{(0)}\|_{\ell_2},
\end{equation*}
and thus the series $\sum_{k=1}^\infty \|w_k\|_{L^2}$ converges.

\subsection{Derivations of scale-recurrent special cases}
\label{appdx:special_case_derivations}

\subsubsection{Fourier basis}
For the sake of presentation, let $\mathcal{X} = \mathbb{T}^d$. Suppose we define the detail space $W_k$ as being induced by a dyadic set of frequency bands in the $L^2$ basis. Then, the elements of the basis of $W_{k-1}$ can be expressed as $\varphi_m^{(k-1)}(x) = (2\pi)^{-d/2} e^{i \xi_m x}$.

If we define $\lambda = 2$ in the definition of operator $S$ (Eq.~\ref{eq:operator}), then
\begin{equation*}
    \varphi_m^{(k-1)}(2x - \omega) = (2\pi)^{-d/2} e^{i \xi_m (2x - \omega)} = (2\pi)^{-d/2} e^{-i \xi_m \omega} e^{i (2\xi_m) x} = e^{-i \xi_m \omega} \varphi_n^{(k)}(x),
\end{equation*}
where $\xi_n = 2\xi_m$. As such, the matrix $A^{(k)} \in \mathbb{C}^{N \times M}$ takes the following form:
\begin{align*}
    A^{(k)}_{n,m} &= (2\pi)^{-d} \int_\mathcal{X} \int_\mathcal{X} \varphi_n^{(k)*}(x) \ \alpha(x, \omega) \ e^{-i \xi_m \omega} e^{i (2\xi_m) x} \ d\omega \ dx \\
    &= (2\pi)^{-d} \int_\mathcal{X} \int_\mathcal{X} e^{-i\xi_nx} \ \alpha(x, \omega) \ e^{-i \xi_m \omega} e^{i (2\xi_m) x} \ d\omega \ dx \\
    &= (2\pi)^{-d} \int_\mathcal{X} \underbrace{\left(\int_\mathcal{X} \alpha(x, \omega)e^{-i \xi_m \omega}\ d\omega \right)}_{\widehat \alpha(x, \ \xi_m)}  \ e^{-i(\xi_n - 2\xi_m)x} \ dx.
\end{align*}
We observe that the full Fourier transform of $\alpha(x,\omega)$ is given by
\begin{equation*}
    \widetilde \alpha(\xi_x, \xi_\omega) := (2\pi)^{-d} \int_\mathcal{X} \int_\mathcal{X} \alpha(x, \omega) e^{-i\xi_x x} e^{-i \xi_\omega \omega} \ d\omega \ dx,
\end{equation*}
which takes the precise form of $A^{(k)}_{n,m}$ above. Aligning terms, we get that
\begin{equation}
    A^{(k)}_{n,m} = \widetilde \alpha(\xi_n - 2\xi_m, \xi_m).
\end{equation}

\subsubsection{Wavelet basis}
Given mother wavelet $\psi(x)$, in the wavelet basis, we have
\begin{equation*}
    \varphi^{(k-1)}_m(x) = 2^{(k-1)/2} \ \psi(2^{k-1}x - m) \hspace{4em} \varphi_n^{(k)} = 2^{k/2} \ \psi(2^kx - n).
\end{equation*}
We once again set $\lambda = 2$ in Eq.~\ref{eq:operator}, but we now take $\mu$ in Eq.~\ref{eq:operator_appdx} to be the counting measure on the spatial nodes at scale $k-1$, and define $\omega_\Delta = \Delta / 2^{k-1}$ for $\Delta \in \mathbb{Z}$. As such, we see that
\begin{align*}
    \varphi_m^{(k-1)}(2x - \omega_\Delta) &= 2^{(k-1)/2} \ \psi\left(2^{k-1}\left(2x - \frac{\Delta}{2^{k-1}}\right) - m\right) \\
    &= \frac{1}{\sqrt{2}}\left[2^{k/2} \ \psi(2^kx - (\Delta + m) \right] \\
    &= \frac{1}{\sqrt{2}} \ \varphi^{(k)}_{\Delta + m}(x).
\end{align*}
Given this, we can now derive the entries of matrix $A^{(k)} \in \mathbb{R}^{N \times M}$:
\begin{align}
    A^{(k)}_{n,m} &= \int_\mathcal{X} \varphi_n^{(k)}(x) \left[ \sum_{\Delta \in \mathbb{Z}} \alpha\left(x, \frac{\Delta}{2^{k-1}}\right) \frac{1}{\sqrt{2}} \varphi_{\Delta + m}^{(k)}(x) \right] dx \nonumber \\
    &= \frac{1}{\sqrt{2}} \sum_{\Delta \in \mathbb{Z}} \int_\mathcal{X} \alpha\left(x, \frac{\Delta}{2^{k-1}}\right) \varphi_n^{(k)}(x) \varphi_{\Delta + m}^{(k)}(x) \ dx.
\end{align}
In the case of orthogonal wavelets with mutually exclusive compact supports (i.e., Haar), this operator becomes sparse:
\begin{equation}
    A^{(k)}_{n,m} = \frac{1}{\sqrt{2}} \underbrace{\int_\mathcal{X} \alpha\left(x, \frac{n-m}{2^{k-1}}\right) |\varphi_n^{(k)}(x)|^2 \ dx}_{=: \ \bar \alpha_n\left(\frac{n-m}{2^{k-1}}\right)} = \frac{1}{\sqrt{2}}\ \bar \alpha_n\left(\frac{n-m}{2^{k-1}}\right),
\end{equation}
where the interpretation of $\bar \alpha_n(\omega)$ is as a function that routes energy betwteen $W_{k-1}$ to $W_k$:
\begin{equation}
    \bar \alpha_n(\omega) = \mathbb{E}_{x \sim |\varphi_n|^2} [\alpha(x, \omega)].
\end{equation}

\subsubsection{Transpose convolutions}
For simplicity, suppose $\mathcal{X} = [0,1)$. The results extend straightforwardly to higher spatial dimensions. To construct standard deep learning operators, we let the physical space be spanned by the zeroth order B-spline $\phi(x) = \mathbbm{1}_{[0,1)}(x)$. The coarse and fine approximation spaces $V_{k-1}$ and $V_k$ are spanned by the following basis functions:
\begin{align*}
    \varphi^{(k-1)}_m(x) &= 2^{(k-1)/2} \phi(2^{k-1}x-m) \\
    \varphi^{(k)}_n(x) &= 2^{k/2} \phi(2^{k}x-n).
\end{align*}
We select the same $\lambda = 2$ and counting measure $\mu$ as before and restrict $\omega_\Delta = \frac{\Delta}{2^{k-1}}$ for $\Delta \in \mathbb{Z}$. Furthermore, we enforce translation equivariance by restricting $\alpha$ to be a convolutional kernel:
\begin{equation*}
    \alpha(x, \omega) = \kappa(x - \omega).
\end{equation*}
We now slightly redefine the operator $S$ as mapping between approximation spaces $V_{k-1}$ and $V_k$ instead of between detail spaces $W_{k-1}$ and $W_k$, although this difference is mostly cosmetic to align with standard deep learning architectures for the sake of this illustration. To construct the routing matrix $A^{(k)}_{n,m}$, we must compute $\varphi_m^{(k-1)}(2x - \omega_\Delta)$:
\begin{align*}
    \varphi_m^{(k-1)}\left(2x - \omega_\Delta \right) = \varphi_m^{(k-1)}\left(2x - \frac{\Delta}{2^{k-1}}\right) &= 2^{(k-1)/2} \ \phi\left(2^{k-1}\left(2x - \frac{\Delta}{2^{k-1}}\right) - m\right) \\
    &= 2^{(k-1)/2} \ \phi(2^k x - \Delta - m) \\
    &= \frac{1}{\sqrt{2}} \ \varphi^{(k)}_{\Delta + m}(x),
\end{align*}
which we find is proportional to the bases of $V_k$. Thus, $A^{(k)}_{n,m}$ takes the form
\begin{align*}
    A^{(k)}_{n,m} &= \frac{1}{\sqrt{2}}\int_\mathcal{X} \varphi_n^{(k)}(x) \left[ \sum_{\Delta \in \mathbb{Z}} \kappa\left(x - \frac{\Delta}{2^{k-1}}\right) \varphi_{\Delta + m}^{(k)}(x) \right] dx \\
    &= \frac{1}{\sqrt{2}} \ 2^k \int_{I_n} \kappa\left(x - \frac{n-m}{2^{k-1}}\right) \ dx
\end{align*}
because $\varphi_n^{(k)}(x) \varphi_{\Delta + m}^{(k)}(x) = 0$ everywhere unless $\Delta = n - m$, and where $I_n = [n2^{-k}, (n+1)2^{-k})$ is the support of $\varphi_n^{(k)}$. Performing the change of variables $u = x - n2^{-k}$, we get
\begin{equation}
    A^{(k)}_{n,m} = \frac{1}{\sqrt{2}}\  2^k \int_{0}^{2^{-k}} \kappa\left(u - (n - 2m) 2^{-k}\right) \ du.
\end{equation}

Intuitively, $A^{(k)}_{n,m}$ represents the energy transferred from pixel $m$ on the coarse grid to pixel $n$ on the fine grid. This energy is computed as an average over the fine grid pixel size of the continuous convolution kernel $\kappa$.\footnote{This has the benefit of reducing aliasing of the kernel $\kappa$, which point evaluations of continuous convolution kernels (e.g., \cite{localno}) are susceptible to.}

If we define the discrete kernel $K$ as
\begin{equation*}
    K^{(k)}[j] = \frac{1}{\sqrt{2}}\  2^k \int_{0}^{2^{-k}} \kappa\left(u - j 2^{-k}\right) \ du,
\end{equation*}
then the coefficients (which can be seen in this case as a discretization of the underlying function) $c^{(k)}_n$ that represent $w_k$ space can be expressed as
\begin{equation*}
    c^{(k)}_n = \sum_{m} K^{(k)}[n-2m] \cdot c^{(k-1)}_m,
\end{equation*}
which corresponds precisely to a common deep learning transposed convolution with stride 2. However, as opposed to standard deep learning, the discrete kernel $K$ is constructed from continuous kernel $\kappa$, thus generalizing the resolution-dependent transposed convolution to a resolution-agnostic \emph{transposed convolution operator}.

Transposed convolutions have been shown to lead to ``checkerboard'' artifacts in computer vision applications. \cite{odena2016deconvolution} showed that these artifacts can be removed by using resize-convolutions, where a smooth interpolation is applied before the convolution in the transposed convolution. Under our construction, this merely corresponds to a different order of B-spline chosen for the basis functions $\varphi^{(k)}_n$.

\subsubsection{Fractal image coding}
If we generalize the $\lambda x - \omega$ dilation in Eq.~\ref{eq:operator} to a general coordinate transformation $\tau(x, \omega)$ and take the integral $d\mu(\omega)$ over some space $\Omega$, we can recover the standard discrete construction from fractal image coding (\cite{jacquin1992image} and its neural variant \cite{neuralcollage}).

Specifically, let $\mathcal{X} = [0,1)^d$ and an image/signal is represented by $\phi : \mathcal{X} \to \R$. Let $\{R_k\}_{k=1}^K$ and $\{D_n\}_{n=1}^N$ be the domain and range cells, respectively, both of which partition $\mathcal{X}$. To be concrete, suppose the side of each range cell has length $h$ and the side of each domain cell has length $\lambda h$. Let $k(x)$ be the index of the range cell that contains point $x \in \mathcal{X}$.

Define $\Omega = \{1, \dots, N\}$ and define $\tau(x, n)$ to be the inverse of the map that rescales $D_n$ to the size of $R_{k(x)}$ and places it at the range cell's location. Define $\alpha(x, n) = \gamma_{k(x),n} a_{k(x),n}$, which is piecewise constant in $x$ (i.e., constant on each range cell) and indexed by $n$. Define the bias $B(x) = \sum_n \gamma_{k(x), n} b_{k(x), n}$, which is also piecewise constant.

This construction aligns with both the classical partitioned iterated function system~\citep{jacquin1992image} and the modern neural variant~\citep{neuralcollage}. In the classical setting, mixing weights $\gamma_{k,n}$ are binary, summing to $1$ over all $n$. In the neural variant, these are dense and learned.

\section{Additional experimental results}
\label{appdx:full_exps}

In this section, we present our full experimental results for the Navier-Stokes, Kuramoto-Sivashinsky (KS), and compressible Euler autoregressive temporal evolution problems and smoothing problems (for the former two), as well as for the image super-resolution problem. We also present the full results of our complementarity study for S3C (see Section~\ref{sec:complementarity_s3c}).

\subsection{Navier-Stokes autoregressive forecasting}
\label{appdx:additional_NS_evolution}

To complement the LocalNO results in Figure~\ref{fig:navier_stokes_128_visualization}, Figure~\ref{fig:fno_unet_temporal_rollout_128} shows the analogous 10-step field visualizations for FNO and U-Net at resolution $128 \times 128$. Across all three, we see that S3C's improvements at the fine scales propagates to the coarse scales on autoregressive rollout. We observe that U-Net underperforms on the 10-step rollout compared to FNO and LocalNO, although S3C does help to qualitatively improve the performance over the base model. Close inspection of Figure~\ref{fig:navier_stokes_128_visualization} also shows that S3C helps smooth and correct high-frequency noise that is present in the base LocalNO's 10-step prediction.

\begin{figure}[t]
\centering
\begin{subfigure}{0.49\linewidth}
  \centering
  \includegraphics[width=\linewidth]{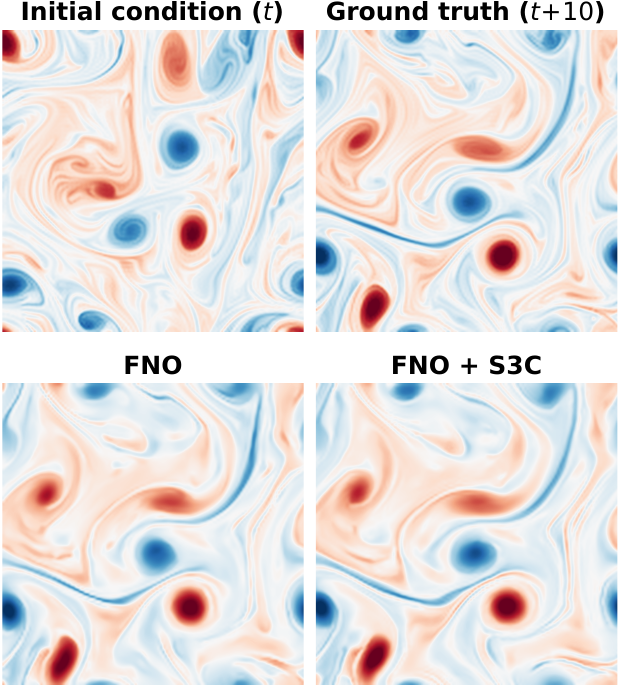}
  \caption{FNO}
  \label{fig:temporal_rollout_fno_128}
\end{subfigure}
\hfill
\begin{subfigure}{0.49\linewidth}
  \centering
  \includegraphics[width=\linewidth]{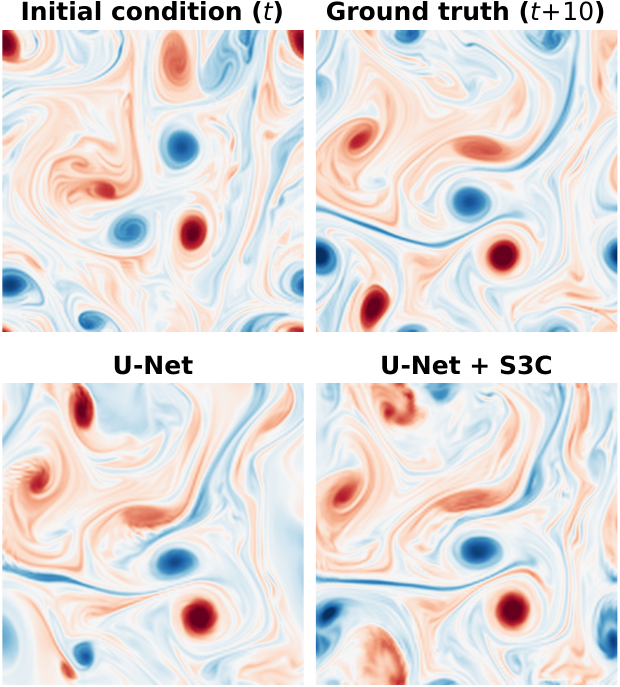}
  \caption{U-Net}
  \label{fig:temporal_rollout_unet_128}
\end{subfigure}
\caption{Navier-Stokes 10-step forecasting visualization with FNO and U-Net backbones. Best viewed on screen. Interpolated for clarity.}
\label{fig:fno_unet_temporal_rollout_128}
\end{figure}

Figure~\ref{fig:ns_temporal_spectrum_64} compares the power spectra of a one-step Navier-Stokes prediction with FNO, U-Net, and LocalNO backbones at $64 \times 64$. While all models capture the low frequencies well, the models supplemented with S3C show better convergence to the tail than the base models. However, this is also mediated by the base model's architectural limitations towards the high frequencies. For instance, from Figures~\ref{fig:temporal_spectrum_fno_64} and \ref{fig:temporal_spectrum_localno_64}, we see that the base FNO performs worse on high frequencies than the base U-Net and LocalNO. This can be attributed to the architectural mode truncation in the FNO architecture, forcing the skip connections and nonlinearities to carry the high frequencies across layers~\citep{localno}. In contrast, U-Net and LocalNO both contain local (hence spectrally global) operations, thus allowing the model to greater emphasize the high frequencies. These power spectra results also largely corroborate the results seen in Table~\ref{tab:navier_stokes_rollout_64}, particularly in $H^1$ and $\text{HF}_{32}$. We find that LocalNO outperforms U-Net, possibly due to its disentangling of local and global feature learning through explicit local and global branches~\citep{localno}.

\begin{figure}[t]
\centering
\begin{subfigure}{0.32\linewidth}
  \centering
  \includegraphics[width=\linewidth]{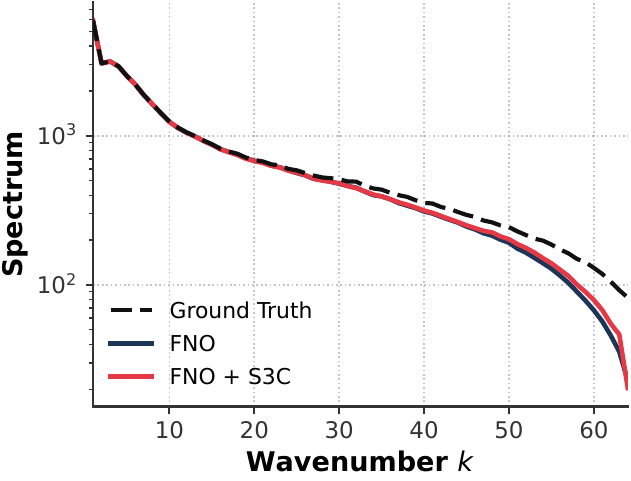}
  \caption{FNO}
  \label{fig:temporal_spectrum_fno_64}
\end{subfigure}
\hfill
\begin{subfigure}{0.32\linewidth}
  \centering
  \includegraphics[width=\linewidth]{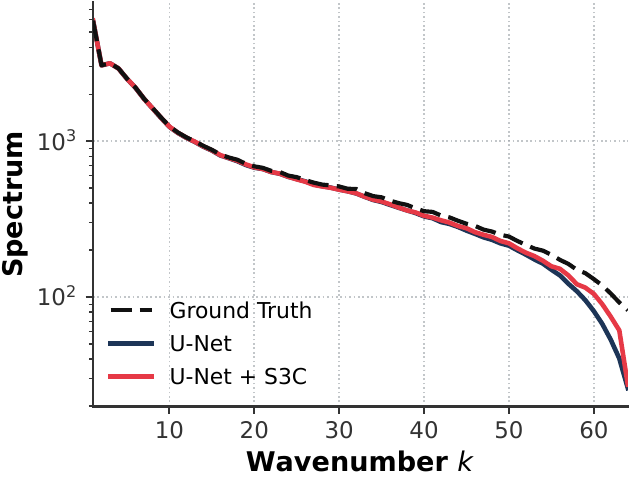}
  \caption{U-Net}
  \label{fig:temporal_spectrum_unet_64}
\end{subfigure}
\hfill
\begin{subfigure}{0.32\linewidth}
  \centering
  \includegraphics[width=\linewidth]{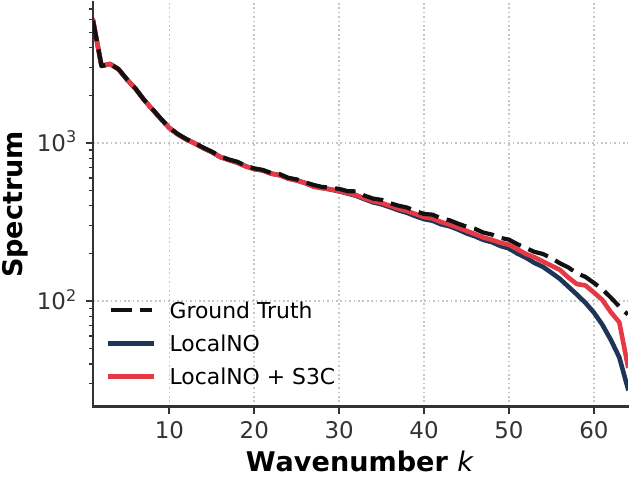}
  \caption{LocalNO}
  \label{fig:temporal_spectrum_localno_64}
\end{subfigure}
\caption{Power spectra over a one-step Navier-Stokes autoregressive rollout at $64 \times 64$.}
\label{fig:ns_temporal_spectrum_64}
\end{figure}

\begin{table}[t]
\centering
\caption{Turbulent Navier-Stokes autoregressive forecasting error on
$128 \times 128$ data. All errors are reported $\times 10^{-2}$. Backbones have $O(10^7)$ parameters; S3C adds $O(10^4)$.}
\label{tab:navier_stokes_rollout_128}
\scriptsize
\setlength{\abovetopsep}{3pt}
\setlength{\tabcolsep}{4pt}
\begin{tabular}{@{}lc cc cc cc@{}}
\toprule
& & \multicolumn{2}{c}{rel. $L^2$} & \multicolumn{2}{c}{rel. $H^1$} & \multicolumn{2}{c}{rel. $\text{HF}_{64}$} \\
\cmidrule(lr){3-4} \cmidrule(lr){5-6} \cmidrule(lr){7-8}
Backbone & Steps & Base & \textbf{+S3C} & Base & \textbf{+S3C} & Base & \textbf{+S3C} \\
\midrule
\multirow{6}{*}{FNO}
 & 1  & 14.6 & 14.6           & \textbf{\phantom{0}35.6} & \phantom{0}36.2          & \phantom{0}85.4          & \textbf{\phantom{0}78.5} \\
 & 2  & \textbf{17.8} & 18.0  & \textbf{\phantom{0}43.2} & \phantom{0}44.5          & \phantom{0}90.3          & \textbf{\phantom{0}87.7} \\
 & 4  & 22.9 & 22.9           & \textbf{\phantom{0}54.4} & \phantom{0}55.0          & \textbf{\phantom{0}96.0} & \phantom{0}96.9          \\
 & 6  & 28.3 & \textbf{27.7}  & \phantom{0}65.4          & \textbf{\phantom{0}64.7} & \textbf{102.4}           & 104.4                    \\
 & 8  & 33.9 & \textbf{32.9}  & \phantom{0}76.5          & \textbf{\phantom{0}74.6} & \textbf{108.0}           & 111.0                    \\
 & 10 & 39.3 & \textbf{38.2}  & \phantom{0}86.4          & \textbf{\phantom{0}84.1} & \textbf{111.6}           & 115.8                    \\
\midrule
\multirow{6}{*}{U-Net}
 & 1  & 18.8 & \textbf{18.1}  & \phantom{0}42.5 & \textbf{\phantom{0}41.8} & \textbf{\phantom{0}81.2} & \phantom{0}82.2 \\
 & 2  & 31.7 & \textbf{30.4}  & \phantom{0}68.7 & \textbf{\phantom{0}67.7} & \textbf{104.4}           & 106.8           \\
 & 4  & 50.2 & \textbf{46.6}  & \phantom{0}96.9 & \textbf{\phantom{0}94.2} & \textbf{121.2}           & 122.1           \\
 & 6  & 63.9 & \textbf{57.8}  & 111.5           & \textbf{107.3}           & 128.3                    & \textbf{126.0}  \\
 & 8  & 74.7 & \textbf{66.7}  & 119.7           & \textbf{115.1}           & 131.0                    & \textbf{126.7}  \\
 & 10 & 83.7 & \textbf{74.0}  & 124.3           & \textbf{120.1}           & 131.3                    & \textbf{126.2}  \\
\midrule
\multirow{6}{*}{LocalNO}
 & 1  & \phantom{0}9.0 & \textbf{\phantom{0}5.6} & \phantom{0}20.2 & \textbf{\phantom{0}12.4} & \phantom{0}53.9 & \textbf{\phantom{0}43.1} \\
 & 2  & 14.9           & \textbf{\phantom{0}8.0} & \phantom{0}34.6 & \textbf{\phantom{0}18.5} & \phantom{0}69.0 & \textbf{\phantom{0}50.4} \\
 & 4  & 27.2           & \textbf{12.6}           & \phantom{0}60.3 & \textbf{\phantom{0}29.7} & \phantom{0}95.1 & \textbf{\phantom{0}59.9} \\
 & 6  & 34.8           & \textbf{17.9}           & \phantom{0}73.1 & \textbf{\phantom{0}42.0} & 110.4           & \textbf{\phantom{0}71.4} \\
 & 8  & 43.0           & \textbf{23.5}           & \phantom{0}86.7 & \textbf{\phantom{0}53.9} & 125.1           & \textbf{\phantom{0}83.4} \\
 & 10 & 51.2           & \textbf{29.5}           & \phantom{0}97.8 & \textbf{\phantom{0}64.8} & 130.5           & \textbf{\phantom{0}92.8} \\
\bottomrule
\end{tabular}
\end{table}

Table~\ref{tab:navier_stokes_rollout_128} shows the numerical results for the Navier-Stokes rollout experiment trained at $128 \times 128$ resolution. At this more challenging resolution, we again find that the impact of S3C is bottlenecked by the base model's capacity. For instance, we observe that FNO does not benefit greatly from S3C, with the performance quite similar between the two at most step counts. U-Net does see a minor improvement from S3C that compounds as the number of autoregressive steps increases. In the FNO case, we attribute this to FNO's explicit mode truncation, which makes the high frequencies dependent primarily on nonlinearities and pointwise skip connections. We hypothesize that these prevent the FNO from producing correct mode phases for higher frequencies, thus leading to a gap in the high frequency loss that grows with autoregressive steps.

However, LocalNO (the strongest backbone tested in our experiments) showed significant improvements in all three metrics over all autoregressive steps. For instance, the relative $L^2$ between the base LocalNO and LocalNO + S3C dropped from $9.0 \cdot 10^{-2}$ to $5.6 \cdot 10^{-2}$. This pattern continued for all steps evaluated. In this setting, we observed S3C decrease $L^2$ error up to $54\%$ compared to the base model, while only contributing about $0.1\%$ of the total parameter count. We attribute this improvement entirely to S3C embedding a self-similarity prior across scales that otherwise has to be implicitly learned by the backbone model.

\subsection{Kuramoto-Sivashinsky autoregressive forecasting}
\label{appdx:additional_KS_evolution}

In this section, we present the training-resolution results on the Kuramoto-Sivashinsky (KS) equation. We train 1d FNO and LocalNO baselines and find that the baseline models with and without S3C perform similarly at training resolutions (Table~\ref{tab:ks_train_res}). However, in Table~\ref{tab:ks_fno_superres} we find that S3C substantially improves super-resolution performance at resolutions unseen during training compared to the base FNO, suggesting that the S3C MLP is capable of extrapolating to significantly more autoregressive iterations than it was directly supervised on.

\begin{table}[t]
\centering
\caption{Kuramoto-Sivashinsky autoregressive forecasting error at the training resolution (resolution $64$). All errors are reported $\times 10^{-3}$. The baseline and S3C perform similarly.}
\label{tab:ks_train_res}
\small
\setlength{\tabcolsep}{4pt}
\begin{tabular}{llcccc}
\toprule
&  & \multicolumn{2}{c}{rel. $L^2$} & \multicolumn{2}{c}{rel. $H^1$} \\
\cmidrule(lr){3-4} \cmidrule(lr){5-6}
Backbone & Steps & Base & +S3C & Base & +S3C \\
\midrule
\multirow{6}{*}{FNO} & 1 & \textbf{0.41} & 0.42 & 0.38 & 0.38 \\
 & 2 & \textbf{0.68} & 0.70 & 0.64 & 0.64 \\
 & 4 & \textbf{1.09} & 1.11 & \textbf{1.03} & 1.04 \\
 & 6 & \textbf{1.52} & 1.55 & \textbf{1.46} & 1.48 \\
 & 8 & \textbf{2.04} & 2.09 & \textbf{1.99} & 2.03 \\
 & 10 & \textbf{2.66} & 2.73 & \textbf{2.62} & 2.69 \\
\midrule
\multirow{6}{*}{LocalNO} & 1 & \textbf{0.23} & 0.24 & 0.20 & 0.20 \\
 & 2 & 0.39 & 0.39 & 0.34 & 0.34 \\
 & 4 & 0.69 & 0.69 & \textbf{0.62} & 0.63 \\
 & 6 & 1.05 & 1.05 & 0.98 & 0.98 \\
 & 8 & \textbf{1.47} & 1.48 & \textbf{1.42} & 1.43 \\
 & 10 & \textbf{1.97} & 1.98 & \textbf{1.94} & 1.95 \\
\bottomrule
\end{tabular}
\end{table}

\subsection{Compressible Euler temporal evolution}
\label{appdx:euler_results}

We consider the compressible inviscid Euler equations, described by
\begin{equation}
\frac{d}{dt} \iint_{\Omega} U \, dA + \oint_{\partial \Omega} (F\hat{\imath} + G\hat{\jmath}) \cdot \hat{n} \, dS = 0
\end{equation}
with $U = (\rho, \rho u, \rho v, \rho E)^T$,
\begin{equation}
F = \begin{pmatrix}
\rho u \\
\rho u^2 + p \\
\rho uv \\
u(\rho E + p)
\end{pmatrix},
\qquad
G = \begin{pmatrix}
\rho v \\
\rho uv \\
\rho v^2 + p \\
v(\rho E + p)
\end{pmatrix},
\end{equation}
and with density $\rho$, velocity components $u$ and $v$, pressure $p$, and total velocity $\rho E = p/(\gamma - 1) + \frac{1}{2}\rho(u^2 + v^2)$. We use the simulation dataset released by The Well~\citep{ohana2024well}, taking the $\gamma = 1.4$ subset. We Fourier-downsample to $64 \times 64$ and use this resolution for training and evaluation. We omit the first 20 time-steps of each provided trajectory, as these are influenced by the disctontinuous initial condition. We use the same model hyperparameters and experimental setup as for the Navier-Stokes rollout experiments (see Appendix~\ref{appdx:implementation}.)

Our results can be found in Table~\ref{tab:euler_main}. We find that S3C substantially improves the performance of U-Net, particularly as the number of steps increases. LocalNO with S3C achieves the lowest errors across all backbones, matching at 8 steps the 1-step performance of FNO. We find that S3C improves the 1-step performance of FNO but slightly underperforms in the long-time rollout. We suspect that multi-step fine-tuning would further improve S3C results compared to the base FNO.

\begin{table}[t]
\centering
\caption{Compressible Euler autoregressive temporal forecasting results at $64 \times 64$ resolution. S3C improves performance for U-Net and LocalNO backbones.}
\label{tab:euler_main}
\small
\setlength{\tabcolsep}{4.5pt}
\begin{tabular}{@{}l c cc cc@{}}
\toprule
& & \multicolumn{2}{c}{rel. $L^2$} & \multicolumn{2}{c}{rel. $H^1$} \\
\cmidrule(lr){3-4} \cmidrule(lr){5-6}
Backbone & Steps & Base & \textbf{+S3C} & Base & \textbf{+S3C} \\
\midrule
\multirow{6}{*}{U-Net}
 & 1  & \phantom{0}4.19           & \textbf{\phantom{0}3.42} & 11.29           & \textbf{\phantom{0}9.36} \\
 & 2  & \phantom{0}6.98           & \textbf{\phantom{0}4.99} & 18.45           & \textbf{13.94}           \\
 & 4  & 12.30                     & \textbf{\phantom{0}7.06} & 29.82           & \textbf{19.94}           \\
 & 6  & 17.64                     & \textbf{\phantom{0}8.69} & 39.60           & \textbf{24.61}           \\
 & 8  & 22.96                     & \textbf{10.13}           & 48.59           & \textbf{28.66}           \\
 & 10 & 28.18                     & \textbf{11.46}           & 57.04           & \textbf{32.33}           \\
\midrule
\multirow{6}{*}{LocalNO}
 & 1  & \phantom{0}2.51           & \textbf{\phantom{0}1.97} & \phantom{0}6.16 & \textbf{\phantom{0}5.21} \\
 & 2  & \phantom{0}3.45           & \textbf{\phantom{0}2.82} & \phantom{0}8.84 & \textbf{\phantom{0}7.61} \\
 & 4  & \phantom{0}4.64           & \textbf{\phantom{0}3.95} & 12.56           & \textbf{10.92}           \\
 & 6  & \phantom{0}5.64           & \textbf{\phantom{0}4.88} & 15.67           & \textbf{13.68}           \\
 & 8  & \phantom{0}6.58           & \textbf{\phantom{0}5.75} & 18.49           & \textbf{16.19}           \\
 & 10 & \phantom{0}7.50           & \textbf{\phantom{0}6.60} & 21.18           & \textbf{18.58}           \\
\midrule
\multirow{6}{*}{FNO}
 & 1  & \phantom{0}5.91           & \textbf{\phantom{0}5.77} & 17.08           & \textbf{16.83}           \\
 & 2  & \textbf{\phantom{0}7.68}  & \phantom{0}7.77          & \textbf{22.40}  & 22.87                    \\
 & 4  & \textbf{\phantom{0}9.71}  & 10.28                    & \textbf{28.28}  & 30.07                    \\
 & 6  & \textbf{11.30}            & 12.22                    & \textbf{32.68}  & 35.36                    \\
 & 8  & \textbf{12.81}            & 14.02                    & \textbf{36.70}  & 40.07                    \\
 & 10 & \textbf{14.27}            & 15.75                    & \textbf{40.54}  & 44.54                    \\
\bottomrule
\end{tabular}
\end{table}

\subsection{PDE smoothing problem}
\label{appdx:pde_smoothing}
The main text (Section~\ref{sec:smoothing}) presents the smoothing problem results for the 1-d Kuramoto-Sivashinsky (KS) equation. We demonstrated that S3C is not only capable of encouraging the baseline model to better match the ground truth power spectrum at seen resolutions, it is also capable of much stronger spectral extrapolation (sometimes referred to as zero-shot super-resolution) compared to the baselines.

In this section, we present results for the $32 \times 32 \to 64 \times 64$ Navier-Stokes smoothing problem. This setting is possibly the most challenging PDE problem we approach in this paper. This can be visually seen in the difference between the Fourier interpolation and ground truth channels in Figure~\ref{fig:ns_smoothing_fields}. This figure shows an example uncurated field from FNO, U-Net, and LocalNO. The red boxes in Figure~\ref{fig:smoothing_fields_fno} are added for emphasis. We observe that S3C in general does help the base model to better capture high frequency content in the output space. While this is somewhat visible in the power spectra (Figure~\ref{fig:ns_smoothing_spectra}), the improvement is of smaller degree than for the KS equation and the Navier-Stokes temporal rollouts. For instance, for U-Net, the impact of S3C is negligible over the performance of the base model itself.

Due to the difficulty of this task, we emphasize that our goal is not to attain zero error on this task but to explore and characterize the settings where S3C can improve over base models. This result demonstrates that S3C cannot freely improve the spectral tail prediction of any model; its performance is dependent on that of its backbone. In this sense, it is \emph{complementary} to other architectural choices used to mitigate spectral attenuation explored in the literature, not a substitute.

\begin{figure}[t]
\centering
\begin{subfigure}{\linewidth}
  \centering
  \includegraphics[width=\linewidth]{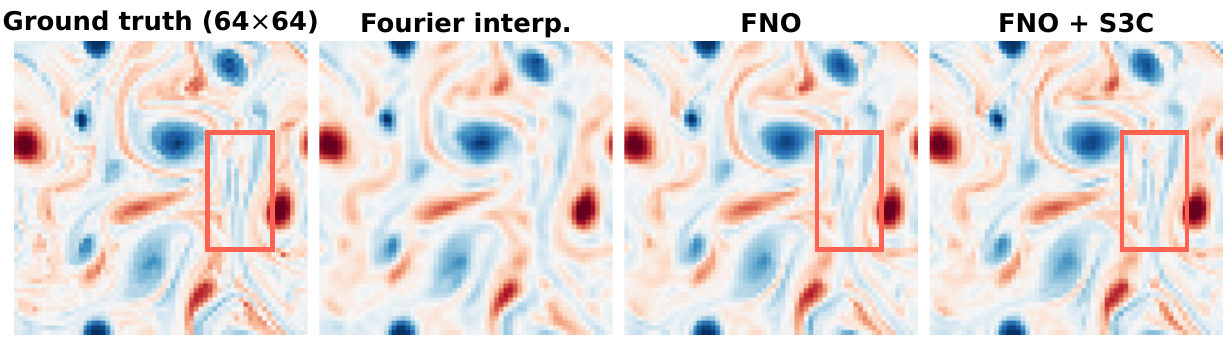}
  \caption{FNO}
  \label{fig:smoothing_fields_fno}
\end{subfigure}
\par\vspace{4pt}
\begin{subfigure}{\linewidth}
  \centering
  \includegraphics[width=\linewidth]{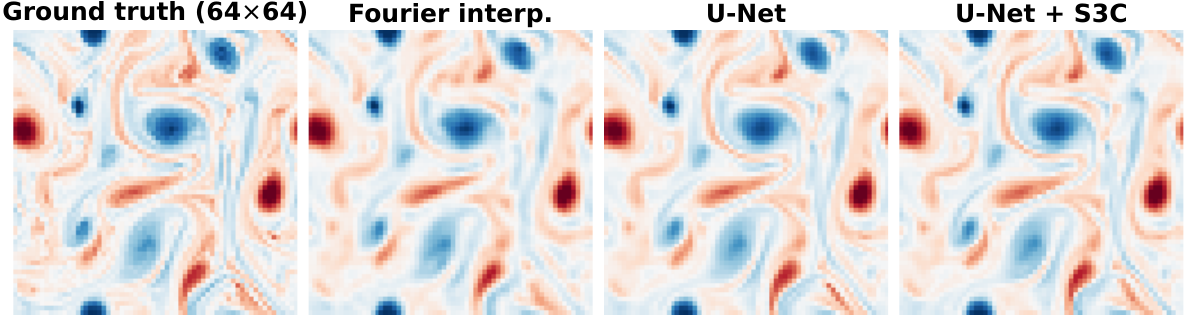}
  \caption{U-Net}
  \label{fig:smoothing_fields_unet}
\end{subfigure}
\par\vspace{4pt}
\begin{subfigure}{\linewidth}
  \centering
  \includegraphics[width=\linewidth]{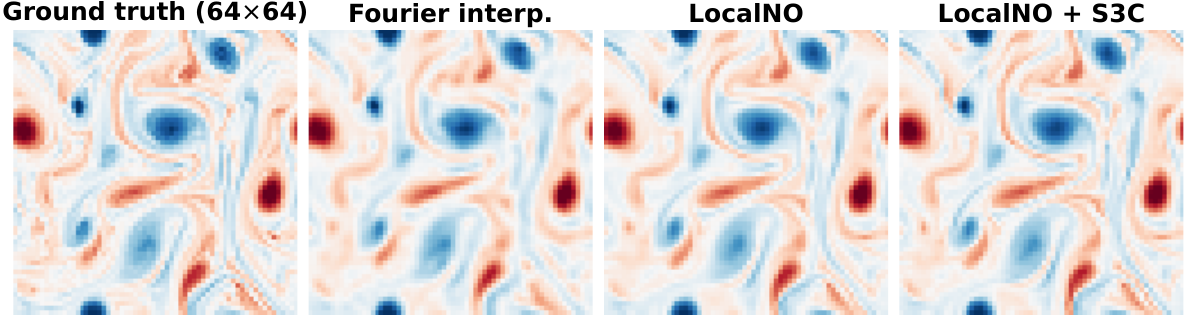}
  \caption{LocalNO}
  \label{fig:smoothing_fields_localno}
\end{subfigure}
\caption{Uncurated predicted fields for $32 \times 32 \to 64 \times 64$ Navier-Stokes smoothing problem. Red boxes added for emphasis.}
\label{fig:ns_smoothing_fields}
\end{figure}

\begin{figure}[t]
\centering
\begin{subfigure}{0.32\linewidth}
  \centering
  \includegraphics[width=\linewidth]{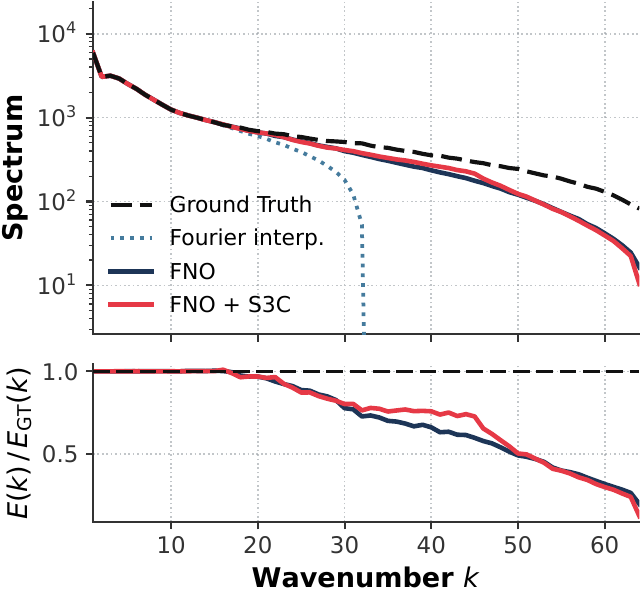}
  \caption{FNO}
  \label{fig:smoothing_spectrum_fno}
\end{subfigure}
\hfill
\begin{subfigure}{0.32\linewidth}
  \centering
  \includegraphics[width=\linewidth]{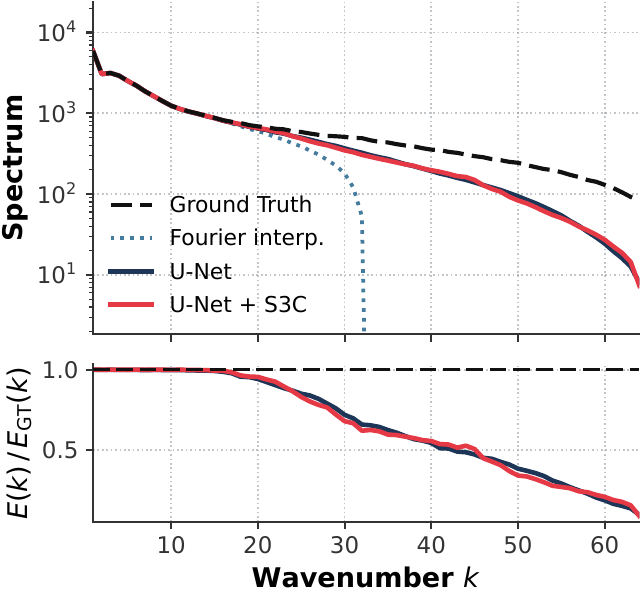}
  \caption{U-Net}
  \label{fig:smoothing_spectrum_unet}
\end{subfigure}
\hfill
\begin{subfigure}{0.32\linewidth}
  \centering
  \includegraphics[width=\linewidth]{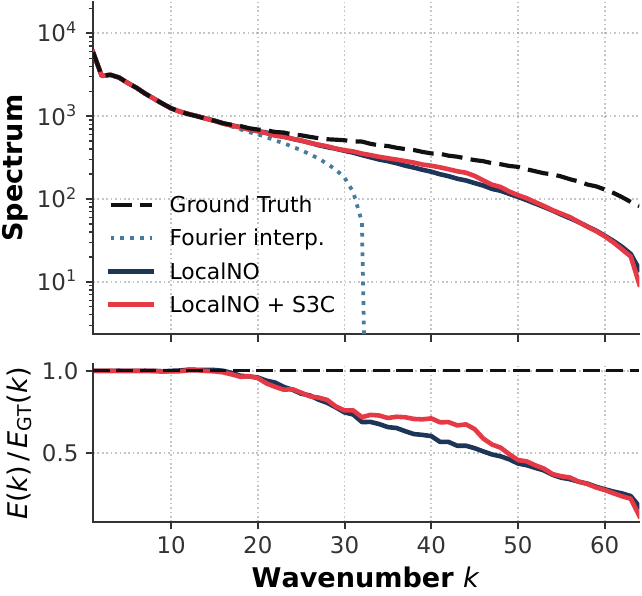}
  \caption{LocalNO}
  \label{fig:smoothing_spectrum_localno}
\end{subfigure}
\caption{Power spectra for $32 \times 32 \to 64 \times 64$ Navier-Stokes smoothing problem.}
\label{fig:ns_smoothing_spectra}
\end{figure}

\subsection{Image super-resolution}
\label{appdx:image_super_resolution_full}

We closely follow the experimental setup and published code of \cite{ciaosr}, including training for 1000 epochs on L1 loss and training on patch crops of the full 2K images. However, we make a few minor exceptions. Since S2WC predicts each patch densely, we compute the loss over the full patch instead of subsampling. By construction, the wavelet transform in S2WC forces output scales to be powers of $2$. As such, we train on $2\times$ and $4\times$ scales, with weights shared across each.

In this paper, we compare with MetaSR~\citep{metasr}, local implicit image function (LIIF)~\citep{liif}, and local texture estimator (LTE)~\citep{lte} as backbone-agnostic modules. While there are more recent and better-performing architectures (e.g., \cite{ciaosr}) these three architectures are foundational cornerstones of the arbitrary-scale super-resolution literature. Furthermore, in the pursuit of state-of-the-art results, we believe many recent architectures have become highly-engineered. While such advancements are valuable, in this paper, our goal is explicitly to avoid head-to-head comparisons with such methods. Our aim is to demonstrate the expressive range of the cascade decoder design space and show how a simple cross-attention instantiation in wavelet space (without heavy architectural engineering) can perform competitively (15/18 top-2 and 8/18 top-1 among resolutions $\times 2, \times 3, \times 4$ columns in Table~\ref{tab:sr_swinir_comparison}) with the foundational papers of the field. Furthermore, when comparing only to MetaSR and LIIF, S2WC achieves top-1 performance 17/18 times. Following~\citep{lai2018fast}, our $\times 3$ predictions are computed by bicubic interpolation from native $\times 4$ predictions. Despite not being directly trained at $\times 3$ scale, S2WC still outperforms several baseline models. We also compare S2WC trained with an RDN~\citep{zhang2018residual} backbone with MetaSR, LIIF, and LTE. The results can be found in Table~\ref{tab:sr_rdn_comparison}. We observe that S2WC achieves the best performance across 11/18 comparisons and top-2 across 15/18. Figure~\ref{fig:sr_comparison_urban100} also compares the performance of RDN-S2WC against bicubic interpolation and RDN-LIIF. Both models outperform the bicubic baseline, but we observe that our model achieves better qualitative performance (e.g., on the rails on the side of the bridge in the second photograph) than LIIF.

\begin{table}[t]
\centering
\caption{Quantitative comparison of super-resolution methods with a RDN backbone. We report PSNR (dB) at $\times 2$, $\times 3$, and $\times 4$; higher is better. \textbf{Bold} and \underline{underline} denote the best and second-best result in each column, out of selected baselines. Numbers for prior methods taken from \cite{ciaosr}}
\label{tab:sr_rdn_comparison}
\scriptsize
\setlength{\abovetopsep}{3pt}
\setlength{\tabcolsep}{3pt}
\resizebox{\linewidth}{!}{%
\begin{tabular}{@{}l ccc ccc ccc ccc ccc ccc@{}}
\toprule
& \multicolumn{3}{c}{DIV2K-val} & \multicolumn{3}{c}{Set5} & \multicolumn{3}{c}{Set14}
& \multicolumn{3}{c}{B100} & \multicolumn{3}{c}{Urban100} & \multicolumn{3}{c}{Manga109} \\
\cmidrule(lr){2-4} \cmidrule(lr){5-7} \cmidrule(lr){8-10}
\cmidrule(lr){11-13} \cmidrule(lr){14-16} \cmidrule(lr){17-19}
Method
& $\times 2$ & $\times 3$ & $\times 4$
& $\times 2$ & $\times 3$ & $\times 4$
& $\times 2$ & $\times 3$ & $\times 4$
& $\times 2$ & $\times 3$ & $\times 4$
& $\times 2$ & $\times 3$ & $\times 4$
& $\times 2$ & $\times 3$ & $\times 4$ \\
\midrule
RDN
& 34.94 & 31.22 & 29.19
& \textbf{38.24} & \underline{34.71} & 32.47
& \underline{34.01} & 30.57 & \underline{28.81}
& 32.34 & \underline{29.26} & 27.72
& 32.89 & 28.80 & 26.61
& 39.18 & 34.13 & 31.00 \\
RDN-MetaSR
& 35.00 & 31.27 & 29.25
& 38.22 & 34.63 & 32.38
& 33.98 & 30.54 & 28.78
& 32.33 & \underline{29.26} & 27.71
& 32.92 & 28.82 & 26.55
& --- & --- & --- \\
RDN-LIIF
& 34.99 & 31.26 & 29.27
& 38.17 & 34.68 & 32.50
& 33.97 & 30.53 & 28.80
& 32.32 & \underline{29.26} & 27.74
& 32.87 & 28.82 & 26.68
& \underline{39.26} & 34.21 & 31.20 \\
RDN-LTE
& \underline{35.04} & \textbf{31.32} & \underline{29.33}
& \underline{38.23} & \textbf{34.72} & \textbf{32.61}
& \textbf{34.09} & \underline{30.58} & \textbf{28.88}
& \underline{32.36} & \textbf{29.30} & \underline{27.77}
& \textbf{33.04} & \textbf{28.97} & \underline{26.81}
& \textbf{39.28} & \underline{34.32} & \underline{31.30} \\
\textbf{RDN-S2WC (ours)}
& \textbf{35.06} & \underline{31.31} & \textbf{29.34}
& \textbf{38.24} & 34.70 & \underline{32.57}
& 34.00 & \textbf{30.59} & \textbf{28.88}
& \textbf{32.38} & \textbf{29.30} & \textbf{27.78}
& \underline{33.01} & \underline{28.90} & \textbf{26.83}
& 39.17 & \textbf{34.43} & \textbf{31.33} \\
\bottomrule
\end{tabular}}
\end{table}

\begin{figure}[ht]
    \centering
    \includegraphics[width=\linewidth]{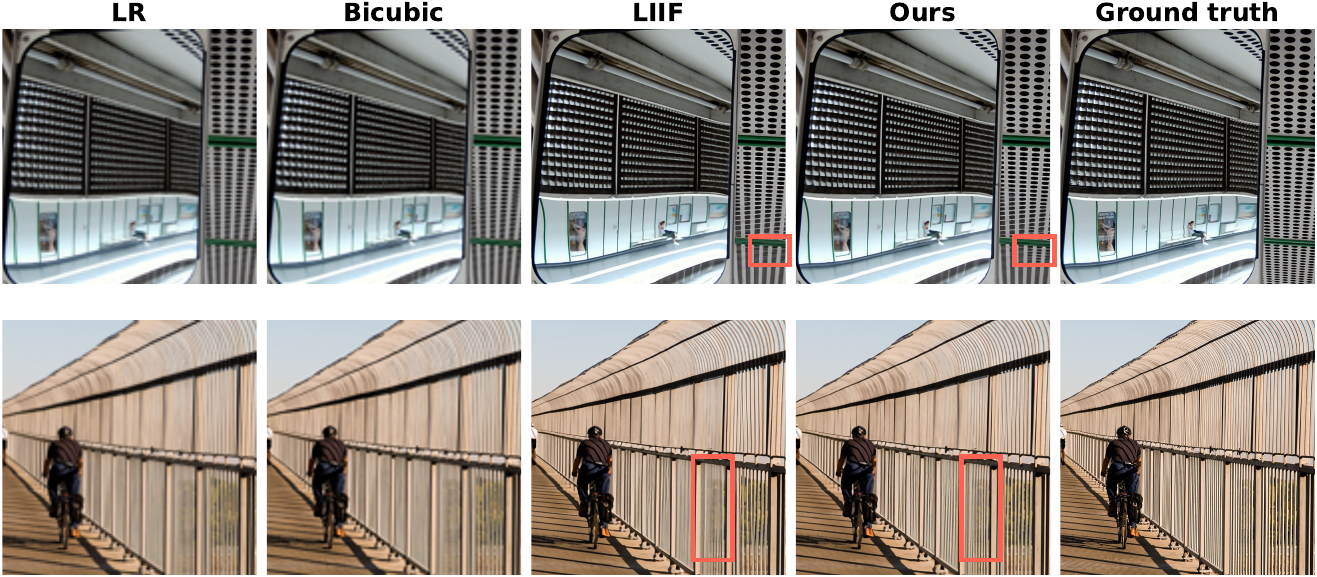}
    \caption{RDN-S2WC $4 \times$ comparisons with bicubic and LIIF on Urban100 center crops. Best viewed on screen and zoomed-in.}
    \label{fig:sr_comparison_urban100}
\end{figure}

Figures~\ref{fig:sr_grid_div2k}, \ref{fig:sr_grid_urban100}, \ref{fig:sr_grid_bsds100}, and \ref{fig:sr_grid_manga109} show sample SwinIR-S2WC predictions for random DIV2K validation, Urban100, BSDS100, and Manga109 crops, respectively. We note that S2WC is capable of resolving small detail that is not immediately visible in the low-resolution input. For example, in Figure~\ref{fig:sr_grid_urban100_main}, at the low resolution input, the holes in the red box are not distinguishable from black vertical lines. However, in the $\times 2$ and $\times 4$ model outputs, the model is able to accurately predict that these are in fact holes (see, for instance, Figure 6 in \cite{ciaosr}). In the second row of Figure~\ref{fig:sr_grid_urban100_main}, our model is correctly able to reconstruct some of the numbers on the mailboxes.

\begin{figure}[ht]
    \centering
    \includegraphics[width=\linewidth]{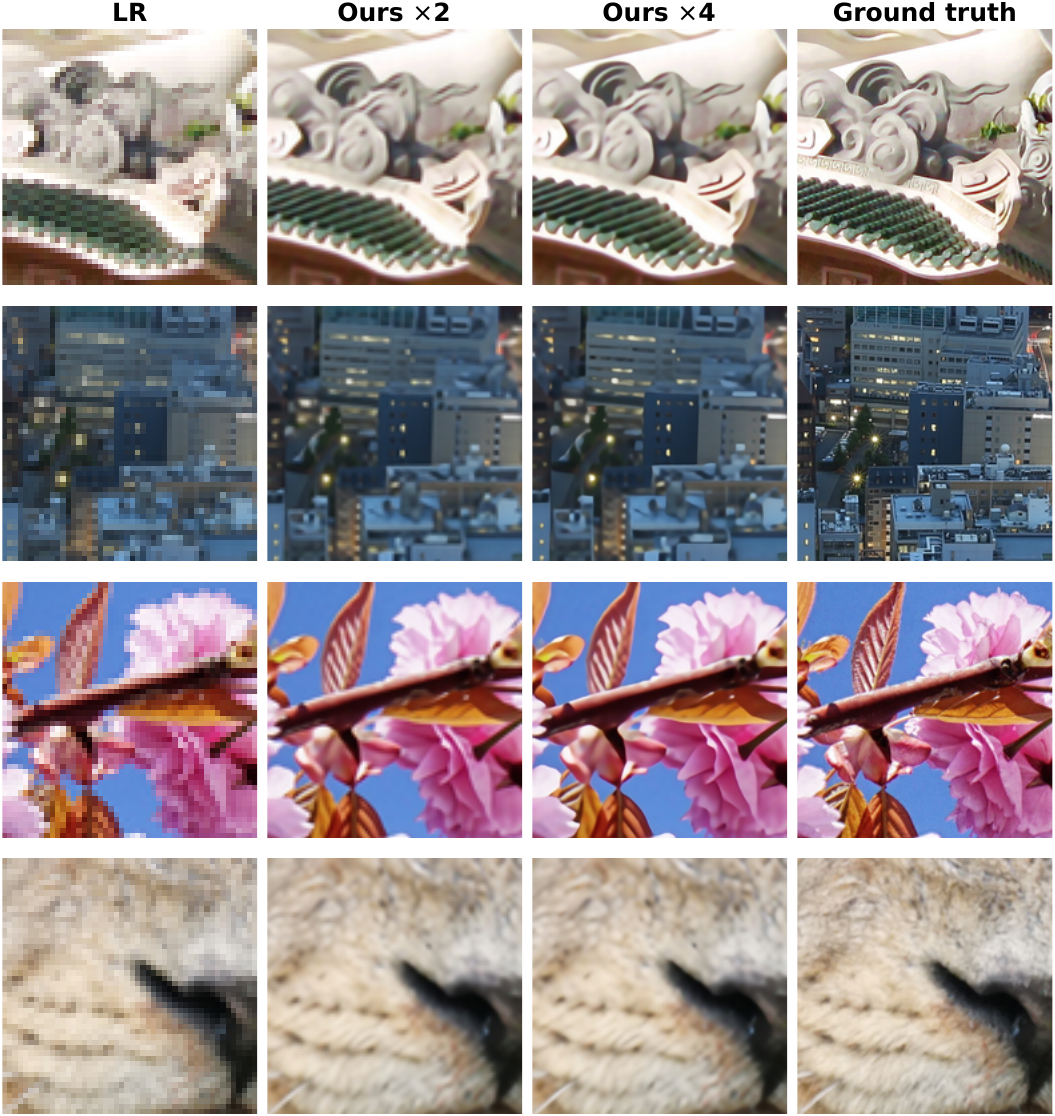}
    \caption{Sample S2WC predictions on random DIV2K validation center crops.}
    \label{fig:sr_grid_div2k}
\end{figure}

\begin{figure}[ht]
    \centering
    \includegraphics[width=\linewidth]{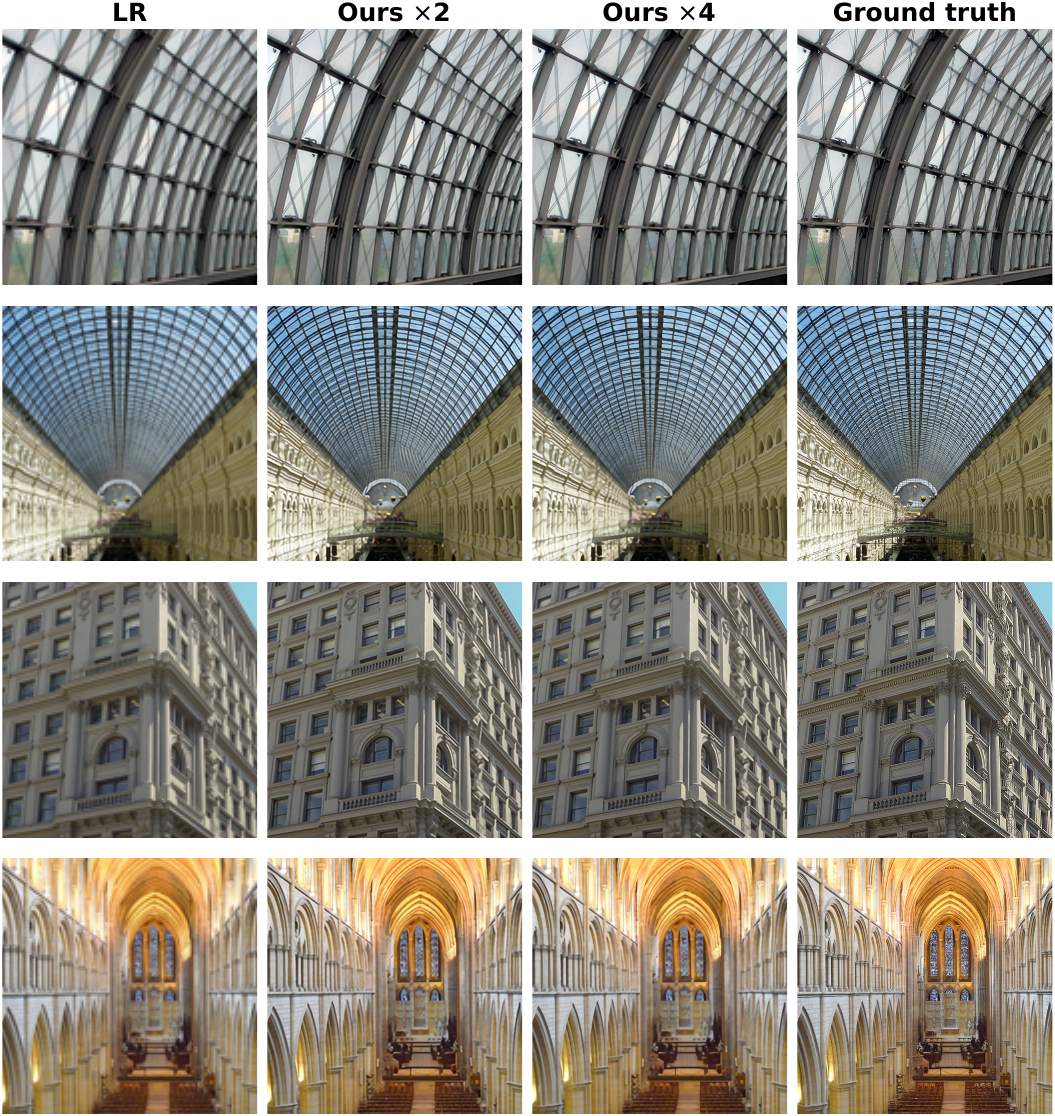}
    \caption{Sample S2WC predictions on random Urban100 center crops.}
    \label{fig:sr_grid_urban100}
\end{figure}

\begin{figure}[ht]
    \centering
    \includegraphics[width=\linewidth]{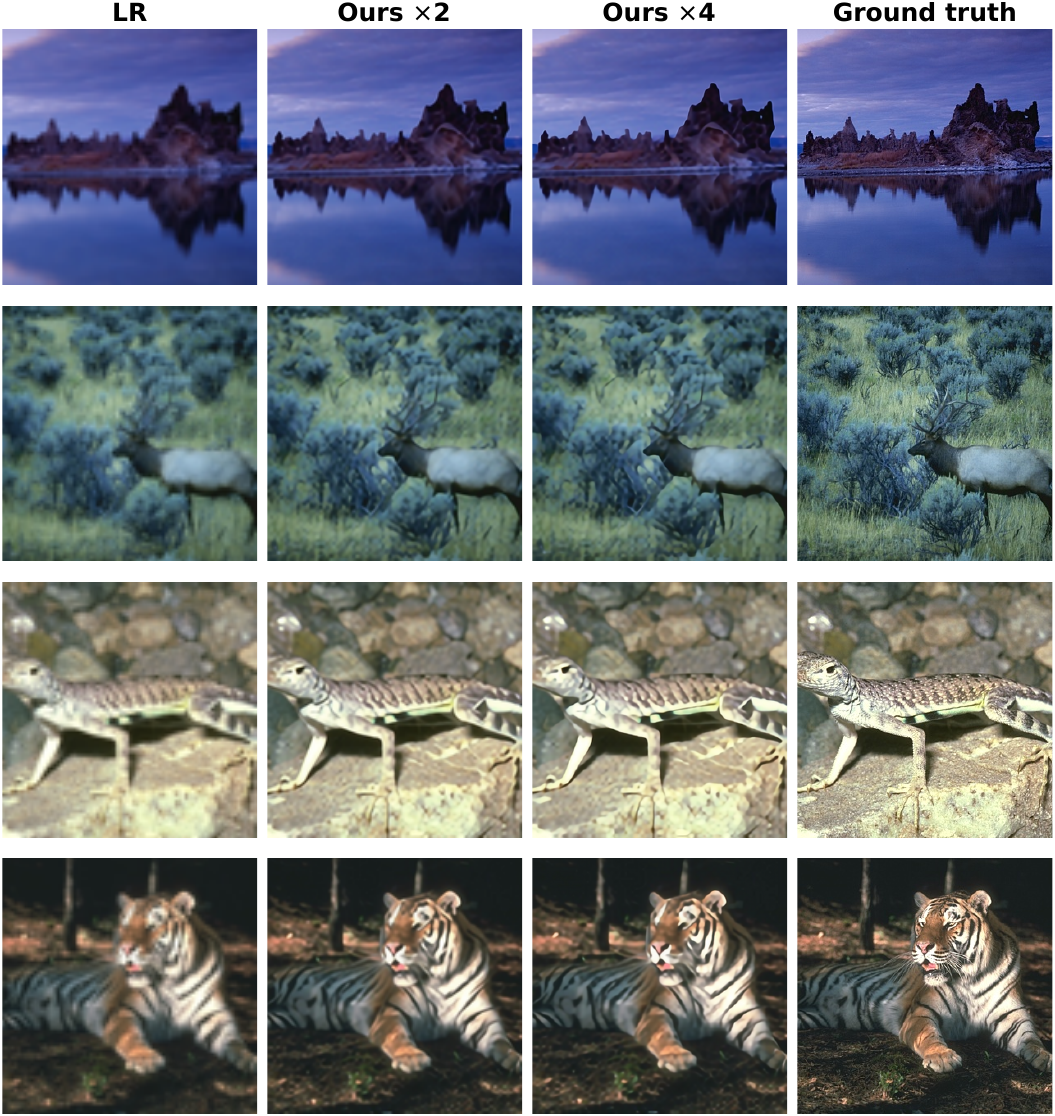}
    \caption{Sample S2WC predictions on random BSDS100 center crops.}
    \label{fig:sr_grid_bsds100}
\end{figure}

\begin{figure}[ht]
    \centering
    \includegraphics[width=\linewidth]{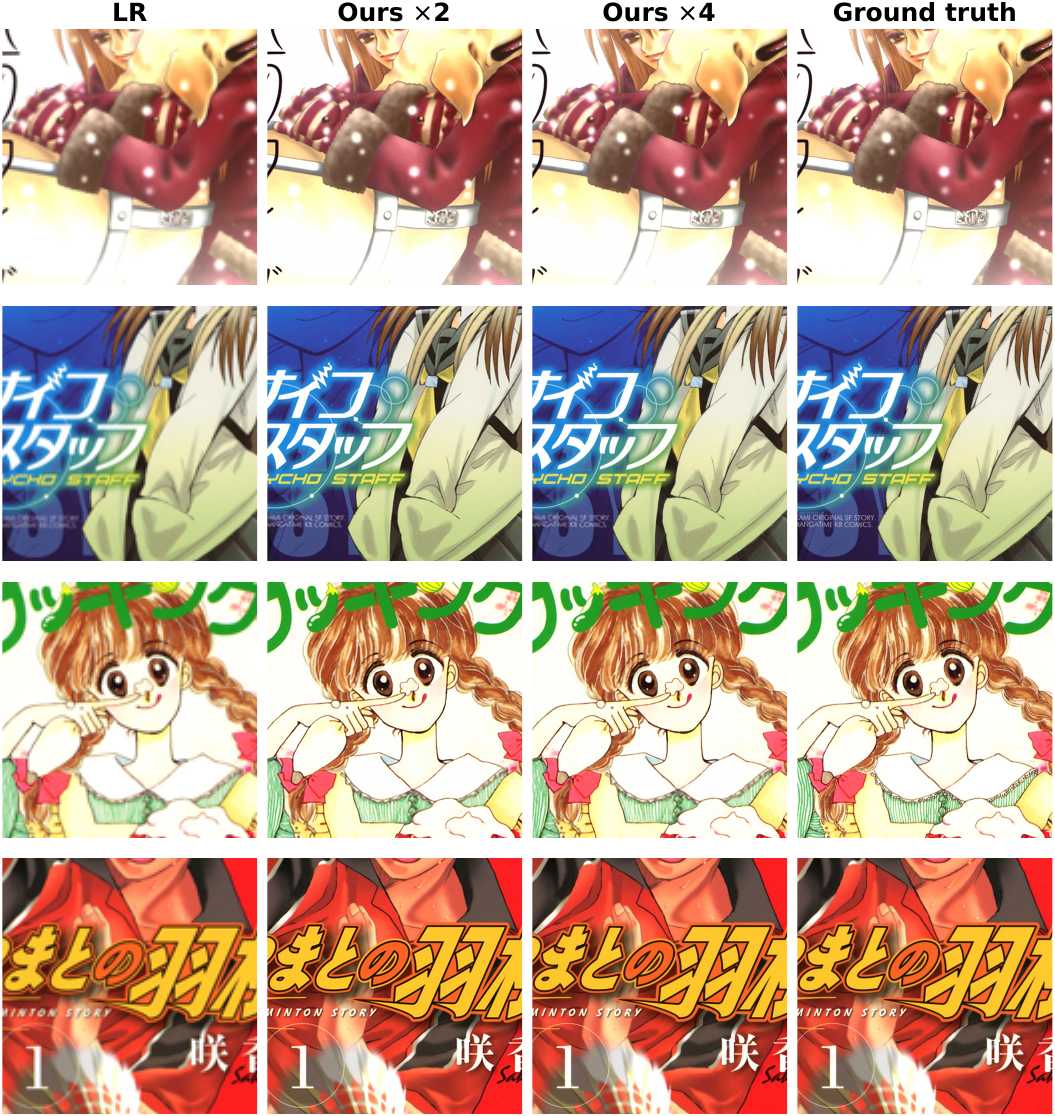}
    \caption{Sample S2WC predictions on random Manga109 center crops.}
    \label{fig:sr_grid_manga109}
\end{figure}

We also compare SwinIR-S2WC's performance in extrapolating to scales unseen during training. To ensure global consistency at the unseen scales, we propose to use back-projection as a technique to fix the correctly-predicted scales at test-time to ensure that the predicted finer scales (e.g., $\times 8$) strictly add detail at the respective frequency band. We rely on iterative back-projection~\citep{irani1991improving} to achieve this, which takes the model's prediction at a scale seen during training (e.g., at $\times 4$ scale) $\hat{y}_p$ and the model's prediction at the target scale $\hat y$ and iterates $\hat y \gets \hat y + \text{up}(\hat{y}_p - \text{down}(\hat y))$ for a small fixed number of iterations (we find that repeating 5 times is sufficient), with respective upsampling and downsampling operations. The goal of this projection is to ensure that the coarse scales of $\hat y$ match those of $\hat{y}_p$, so that $\hat y$ contributes only fine-scale content. Our results can be found in Table~\ref{tab:sr_out_of_scale}, where we find that S2WC achieves competitive performance against the prior baselines. In the future, methods like S2WC could also be further optimized to enforce the coarse-scale projection as a self-consistency loss during training, removing the need for the explicit projection step.

\begin{table}[t]
\centering
\caption{Out-of-scale super-resolution with a SwinIR backbone. We report PSNR (dB); higher is better. Bold and underline denote the best and second-best result in each column. Numbers for prior methods taken from \citet{ciaosr}, where $\dagger$ denotes entries reproduced by \citet{lte}; -- indicates that no result was reported.}
\label{tab:sr_out_of_scale}
\resizebox{\textwidth}{!}{%
\begin{tabular}{lccccccccccccccccc}
\toprule
 & \multicolumn{2}{c}{DIV2K-val} & \multicolumn{3}{c}{Set5} & \multicolumn{3}{c}{Set14} & \multicolumn{3}{c}{B100} & \multicolumn{3}{c}{Urban100} & \multicolumn{3}{c}{Manga109} \\
\cmidrule(lr){2-3} \cmidrule(lr){4-6} \cmidrule(lr){7-9} \cmidrule(lr){10-12} \cmidrule(lr){13-15} \cmidrule(lr){16-18}
Method & $\times$6 & $\times$12 & $\times$6 & $\times$8 & $\times$12 & $\times$6 & $\times$8 & $\times$12 & $\times$6 & $\times$8 & $\times$12 & $\times$6 & $\times$8 & $\times$12 & $\times$6 & $\times$8 & $\times$12 \\
\midrule
SwinIR-MetaSR & 26.94$^\dagger$ & 23.80$^\dagger$ & 29.09 & 27.02 & \textbf{24.82} & 26.58 & 25.09 & \textbf{23.33} & 25.94 & 24.87 & \textbf{23.59} & 24.16 & 22.75 & \underline{21.31} & 27.29 & 24.96 & \underline{22.35} \\
SwinIR-LIIF & \underline{27.15}$^\dagger$ & \underline{24.02}$^\dagger$ & \underline{29.46} & \textbf{27.36} & -- & \underline{26.82} & \underline{25.34} & -- & \underline{26.07} & \underline{25.01} & -- & \underline{24.59} & \underline{23.14} & -- & \underline{27.69} & \underline{25.28} & -- \\
SwinIR-LTE & \textbf{27.20} & \textbf{24.09} & \textbf{29.50} & \underline{27.35} & -- & \textbf{26.86} & \textbf{25.42} & -- & \textbf{26.09} & \textbf{25.03} & -- & \textbf{24.62} & \textbf{23.17} & -- & \textbf{27.83} & \textbf{25.42} & -- \\
\midrule
SwinIR-S2WC (ours) & 27.06 & 23.84 & 29.26 & 26.98 & \underline{24.78} & 26.68 & 25.07 & \underline{23.26} & 26.00 & 24.86 & \underline{23.56} & 24.41 & 22.81 & \textbf{21.37} & 27.42 & 24.90 & \textbf{22.52} \\
\bottomrule
\end{tabular}}
\end{table}

\subsection{Complementarity of S3C to other methods}
\label{appdx:complementarity_full}

Section~\ref{sec:complementarity_s3c} studied the complementarity of S3C with prior methods for reducing spectral attenuation, such as on an architectural (e.g., LocalNO~\citep{localno}) or modular (e.g., high-frequency scaling (HFS)~\citep{khodakarami2025mitigating}) level. In Table~\ref{tab:hfs_s3c_comp_full}, we provide the expanded results comparing HFS and S3C across different backbones. We find that the results consistently support the strict complementarity of both modules, particularly for the U-Net backbone. Furthermore, combined with with LocalNO as an architectural modification of FNO, we can see that the complementarity compounds simultaneously over architecture (LocalNO), high-frequency reweighting (HFS), and self-similarity prior (S3C). We use a HFS patch size of $16$ for FNO and LocalNO backbone models, and 16, 8, 4, and 4 (bottleneck) at the different levels of the U-Net.

Similarly, Table~\ref{tab:h1_loss_ablation} compares the performance of LocalNO and LocalNO + S3C trained with $H^1$ loss, which is often used to better capture high frequencies~\citep{li2022learning}. As in LocalNO, we observe that S3C is complementary to $H^1$ loss and improves performance compared to LocalNO trained on $L^2$ loss in the regimes where $H^1$-trained LocalNO outperforms the latter.

\begin{table}[t]
\centering
\caption{Full comparison between baseline, high-frequency scaling (HFS), and S3C on Navier-Stokes $64 \times 64$ autoregressive forecasting. S3C demonstrates complementarity to HFS in $L^2$ and $H^1$ losses.}
\label{tab:hfs_s3c_comp_full}
\small
\setlength{\tabcolsep}{4.5pt}
\begin{tabular}{lc rrrr rrrr}
\toprule
& & \multicolumn{4}{c}{rel. $L^2$} & \multicolumn{4}{c}{rel. $H^1$} \\
\cmidrule(lr){3-6} \cmidrule(lr){7-10}
Backbone & Steps & Base & +HFS & +S3C & \textbf{+HFS+S3C} & Base & +HFS & +S3C & \textbf{+HFS+S3C} \\
\midrule
\multirow{6}{*}{LocalNO}
 & 1  &  6.1 &  6.0 &  4.8 &  \textbf{4.7} &  9.2 &  9.1 &  7.3 &  \textbf{7.2} \\
 & 2  &  8.0 &  7.9 &  6.6 &  \textbf{6.5} & 13.1 & 13.0 & 10.9 & \textbf{10.7} \\
 & 4  & 11.4 & 11.3 &  9.4 &  \textbf{9.2} & 20.1 & 20.0 & 16.6 & \textbf{16.2} \\
 & 6  & 15.1 & 14.9 & 11.8 & \textbf{11.5} & 27.2 & 26.9 & 21.4 & \textbf{20.8} \\
 & 8  & 18.7 & 18.5 & 14.2 & \textbf{13.8} & 33.7 & 33.2 & 25.8 & \textbf{25.0} \\
 & 10 & 22.7 & 22.3 & 16.6 & \textbf{16.1} & 40.6 & 39.7 & 30.1 & \textbf{29.2} \\
\midrule
\multirow{6}{*}{U-Net}
 & 1  &  8.5 &  7.8 &  6.9 &  \textbf{6.3} & 14.4 & 13.0 & 11.4 & \textbf{10.2} \\
 & 2  & 12.8 & 11.4 &  9.9 &  \textbf{8.7} & 22.8 & 20.3 & 17.2 & \textbf{14.9} \\
 & 4  & 19.5 & 16.9 & 14.6 & \textbf{12.5} & 35.3 & 31.1 & 26.1 & \textbf{22.2} \\
 & 6  & 24.9 & 21.6 & 18.8 & \textbf{15.9} & 45.0 & 39.7 & 33.6 & \textbf{28.5} \\
 & 8  & 30.1 & 26.0 & 22.9 & \textbf{19.4} & 53.7 & 47.3 & 40.9 & \textbf{34.8} \\
 & 10 & 35.2 & 30.4 & 27.2 & \textbf{23.1} & 62.0 & 54.7 & 48.2 & \textbf{41.2} \\
\midrule
\multirow{6}{*}{FNO}
 & 1  & 10.0 & 10.0 &  9.8 &  \textbf{9.6} & 17.3 & 17.2 & 17.1 & \textbf{16.6} \\
 & 2  & 12.7 & 12.6 & 12.5 & \textbf{12.2} & 22.6 & 22.4 & 22.6 & \textbf{21.9} \\
 & 4  & 16.3 & 16.2 & 16.1 & \textbf{15.7} & 29.8 & 29.6 & 29.7 & \textbf{28.9} \\
 & 6  & 19.5 & 19.7 & 19.3 & \textbf{18.9} & 35.9 & 36.2 & 35.6 & \textbf{34.9} \\
 & 8  & 23.0 & 23.6 & 22.7 & \textbf{22.4} & 42.2 & 43.1 & 41.7 & \textbf{41.0} \\
 & 10 & 26.7 & 27.8 & 26.5 & \textbf{26.1} & 48.7 & 50.4 & 48.2 & \textbf{47.6} \\
\bottomrule
\end{tabular}
\end{table}

\begin{table}[htbp]
\centering
\caption{Comparison of LocalNO trained with $H^1$ loss (Base) against LocalNO + S3C on turbulent autoregressive Navier-Stokes forecasting at $64 \times 64$. All errors are reported $\times 10^{-2}$.}
\label{tab:h1_loss_ablation}
\small
\setlength{\abovetopsep}{3pt}
\setlength{\tabcolsep}{2.5pt}
\begin{tabular}{@{}l c cc cc cc@{}}
\toprule
& & \multicolumn{2}{c}{rel. $L^2$} & \multicolumn{2}{c}{rel. $H^1$} & \multicolumn{2}{c}{rel. $\text{HF}_{32}$} \\
\cmidrule(lr){3-4} \cmidrule(lr){5-6} \cmidrule(lr){7-8}
Backbone & Steps & Base & \textbf{+S3C} & Base & \textbf{+S3C} & Base & \textbf{+S3C} \\
\midrule
\multirow{6}{*}{LocalNO}
 & 1  & \phantom{0}6.1           & \textbf{\phantom{0}4.8} & \phantom{0}8.9 & \textbf{\phantom{0}6.9} & \phantom{0}43.3 & \textbf{33.5} \\
 & 2  & \phantom{0}7.9           & \textbf{\phantom{0}6.7} & 12.5           & \textbf{10.4}           & \phantom{0}50.0 & \textbf{40.7} \\
 & 4  & 11.7                      & \textbf{10.1}           & 20.0           & \textbf{16.7}           & \phantom{0}59.7 & \textbf{48.8} \\
 & 6  & 17.1                      & \textbf{13.9}           & 29.6           & \textbf{23.7}           & \phantom{0}77.4 & \textbf{57.8} \\
 & 8  & \textbf{18.7}             & 18.8                    & 41.9           & \textbf{32.3}           & \phantom{0}99.1 & \textbf{69.7} \\
 & 10 & 33.8                      & \textbf{24.5}           & 56.1           & \textbf{42.6}           & 122.6           & \textbf{83.6} \\
\bottomrule
\end{tabular}
\end{table}

\section{Implementation details}
\label{appdx:implementation}

\subsection{Navier-Stokes temporal rollout}
We train all models for 100 epochs with an initial learning rate of $10^{-3}$ for the neural operators and $10^{-4}$ for the U-Net that anneals to zero following a cosine schedule during training. We use a weight decay of $10^{-4}$, a batch size of 16, and Adam~\citep{kingma2014adam} for optimization. Following \cite{li2022learning}, we truncate the first 100 seconds of each Navier-Stokes trajectory as the transient phase before the attractor. We train all models on $L^2$ loss.

We use 4 layers for FNO and LocalNO, as well as 128 lifting and projection channels. We use 32 modes for FNO and 16 for LocalNO and 64 hidden channels for FNO and 128 for LocalNO, to approximately match their parameter counts. We concatenate the $[0,1]^2$ grid as positional encoding for both models. For LocalNO, we use differential and local integral layers in parallel with the FNO-style global convolution in all four layers, following the hyperparameter defaults in \cite{localno}. We use the FNO and LocalNO implementations in \cite{kossaifi2024library}.

The U-Net architecture is implemented using the \cite{berner2026principled} adaptation of the architecture used in \cite{gupta2022towards}. We use 40 hidden channels, GELU activations, and $3 \times 3$ kernels. We use one block per resolution, and downsample twice to reach the bottleneck layer. The channels at the intermediate and bottleneck resolutions are 80 and 160, respectively. 

The S3C module is the same for all architectures: a low mode cutoff of 16, a 2-layer MLP with 32 hidden units per layer, and we apply the module in the latent space.

\subsection{Kuramoto-Sivashinsky temporal rollout}
\label{appdx:ks_temporal_details}
We train all models for 100 epochs with an initial learning rate of $10^{-3}$ that anneals to zero following a cosine schedule during training. We use a weight decay of $10^{-4}$, a batch size of 128, and Adam~\citep{kingma2014adam} for optimization. We train on 900 trajectories and evaluate on the remaining 100, with a training resolution of 64 grid points. Each model maps the current state to the state 0.5 time units later, and we apply it autoregressively at test time. We train all models on $L^2$ loss.

We use 4 layers for FNO and LocalNO, with 64 hidden channels and 128 lifting and projection channels for both models. We use 32 modes for both models, so the spectral convolutions retain wavenumbers $k \leq 16$. We concatenate the $[0,1]$ grid to the input as positional encoding for both models. For LocalNO, we use differential and local integral layers in parallel with the FNO-style global convolution in all four layers. The differential layers follow the hyperparameter defaults in \cite{localno}, with a finite-difference kernel of size 3. Since the local integral layers of \cite{kossaifi2024library} are only available in 2D, we implement a 1D analogue with three piecewise-linear hat basis functions supported within a radius of one grid cell at the training resolution. We use the FNO and LocalNO implementations in \cite{kossaifi2024library}.

The S3C module is the same for both architectures: a low mode cutoff of 16, a 2-layer MLP with 32 hidden units per layer, and we apply the module in the latent space.

\subsection{PDE smoothing problem}
We first present the hyperparameters for the Kuramoto-Sivashinsky smoothing problem. While the primary S3C module replaces the model's predicted amplitudes beyond the mode cutoff, we find that for Kuramoto-Sivashinsky's rapidly decaying power spectrum tail, relaxing this condition into a multiplicative modulation of the existing spectrum helps the model better learn the decay rate in practice. The backbone FNO architecture uses 32 modes, 64 channels. The S3C module is applied in the output space, using a 2-layer MLP with 64 hidden units to predict the multiplicative amplitude modulation for the next 16 modes. We train both models for 100 epochs with an initial learning rate of $10^{-3}$ annealed using a cosine scheduler. We use a weight decay of $10^{-4}$, trained on $L^2$ with Adam.

The hyperparameters used for the Navier-Stokes smoothing problem are identical to those used for the Navier-Stokes temporal evolution problem, except that the S3C module is applied in the output space. For the neural operator architectures, we query the output at a higher resolution than the input resolution.

We condition all models using the last 4 time steps as history. 

\subsection{Image super-resolution}
We follow the DIV2K training protocol described in \cite{ciaosr}, training on $48 \times 48$ low-resolution patches. We train our model using a SwinIR~\citep{swinir} backbone on $2\times$ and $4\times$ scales. On DIV2K-val we follow the evaluation protocol in LIIF~\citep{liif}, reporting PSNR. We generate low-resolution inputs using MATLAB-style bicubic downsampling at both training and evaluation time. On Set5, Set14, BSDS100, Urban100, and Manga109 we follow the published evaluation protocol in CiaoSR~\citep{ciaosr}. Our evaluation protocol was confirmed with released LIIF checkpoints.

We use an embedding dimension of 180, 4 attention heads, and $8 \times 8$ attention patches. We make two minor engineering additions to our architecture: (1) We find it useful to compute queries, keys, and values by applying a $3 \times 3$ depthwise convolution with dilation dependent on prediction scale (e.g., larger dilation for $4\times$ than $2\times$), followed by a $1 \times 1$ pointwise convolution. (2) We also apply a squeeze-and-excitation~\citep{hu2018squeeze} channel attention layer at the end of each self-similar decoder cascade block. We use a randomly-initialized SwinIR backbone with the upsampling layers removed, following~\citep{ciaosr}.

In S2WC, queries are formed from the current approximation $v_k$, whose $H \times W$ positions are precisely the four children of each of the $H/2 \times W/2$ coarse positions, i.e., each coarse position corresponds to four positions at the finer $H \times W$ scale. Keys and values are drawn from a $P \times P$ window on the coarse grid. For computational simplicity, we fix this $P \times P$ attention window across scales, meaning that its physical footprint shrinks across scales. We find this performs similarly to the stricter case where the number of positions in the attention footprint increases to match the increasing resolution across scales but is substantially faster and less memory-intensive.

We train for 1M steps on $L^1$ loss using Adam, starting with a learning rate of $10^{-4}$ which anneals to $10^{-8}$ during training.

\section{Full ablations}
\label{appdx:full_ablations}
In this section, we present our full ablation experiments. In particular, we consider the challenging temporal rollout problem for the $64 \times 64$ Navier-Stokes setting and the super-resolution for the Kuramoto-Sivashinsky equation rollout setting. We first compare S3C against an analogous Fourier amplitude loss term, which computes the MSE between the Fourier amplitudes for modes outside a radius $k$. We train the model with a weighted combination of standard $L^2$ loss and this additional term. The results on NS forecasting are shown in Table~\ref{tab:freq_loss_ablation} and on KS spectral extrapolation in Figure~\ref{fig:ks_spectrum_main}. S3C substantially outperforms the frequency loss across all metrics and autoregressive steps. While the frequency loss helps match the ground truth spectrum slightly in the training regime compared to the baseline LocalNO, it is unable to generalize to unseen modes. We also found S3C substantially easier to train and tune than the high-frequency loss for which one must additionally tune the loss weight. From Figure~\ref{fig:temporal_spectrum_localno_ablations_64}, we observe that the frequency loss performs similarly to the base LocalNO in terms of the one-step Navier-Stokes power spectrum.

\begin{table}[htbp]
\centering
\caption{Comparison against a high-frequency loss baseline (Freq.) with a LocalNO backbone on turbulent autoregressive Navier-Stokes forecasting at $64 \times 64$. All errors are reported $\times 10^{-2}$.}
\label{tab:freq_loss_ablation}
\scriptsize
\setlength{\abovetopsep}{3pt}
\setlength{\tabcolsep}{3pt}
\begin{tabular}{@{}c cc cc cc@{}}
\toprule
& \multicolumn{2}{c}{rel. $L^2$} & \multicolumn{2}{c}{rel. $H^1$} & \multicolumn{2}{c}{rel. $\text{HF}_{32}$} \\
\cmidrule(lr){2-3} \cmidrule(lr){4-5} \cmidrule(lr){6-7}
Steps & Freq. & \textbf{S3C} & Freq. & \textbf{S3C} & Freq. & \textbf{S3C} \\
\midrule
 1  & \phantom{0}7.9 & \textbf{\phantom{0}4.8} & 12.4 & \textbf{\phantom{0}7.3} & \phantom{0}52.8 & \textbf{33.2} \\
 2  & 10.6           & \textbf{\phantom{0}6.6} & 17.8 & \textbf{10.9}           & \phantom{0}60.1 & \textbf{40.6} \\
 4  & 15.5           & \textbf{\phantom{0}9.4} & 27.2 & \textbf{16.6}           & \phantom{0}69.8 & \textbf{47.8} \\
 6  & 21.3           & \textbf{11.8}           & 37.9 & \textbf{21.4}           & \phantom{0}82.9 & \textbf{52.8} \\
 8  & 27.3           & \textbf{14.2}           & 48.8 & \textbf{25.8}           & \phantom{0}97.7 & \textbf{57.8} \\
 10 & 33.0           & \textbf{16.6}           & 58.6 & \textbf{30.1}           & 110.0           & \textbf{63.0} \\
\bottomrule
\end{tabular}
\end{table}

We also compare performing S3C on the output space instead of the latent space and embedding S3C modules at the end of each layer instead of at the end of the full model. Table~\ref{tab:s3c_ablations} shows full quantitative results on the Navier-Stokes temporal rollout problem. We observe that the output space S3C performs even worse than the base LocalNO and that per-layer-S3C performs substantially worse than last-layer S3C. We hypothesize that the nonlinearities between each layer alters the high-frequency tail and prevents the modules from learning the appropriate spectral decay. Other possibilities are that per-layer S3C modules disrupt the optimization landscape during training.

Regarding the choice of placing S3C in output space or latent space, while it is true that the nonlinear pointwise projections alters the power spectrum, particularly at high frequencies, we also find substantial expressivity improvements in the richer latent space when S3C operates on multiple channels. We also find that on the Navier-Stokes temporal extrapolation problem, the additional expressivity provided by the latent space construction helped significantly at the seen modes. However, for the PDE smoothing problem (e.g., the KS problem in Figure~\ref{fig:ks_spectrum_main}), we sometimes wish to extrapolate beyond the training mode cutoff. In this regime, we find that latent-space S3C is particularly sensitive to the nonlinearities in the pointwise projection, and we resort to output-space S3C, which can help significantly (e.g., see KS problem).

\begin{figure}[t]
\centering
\begin{subfigure}{0.36\linewidth}
  \centering
  \includegraphics[width=\linewidth]{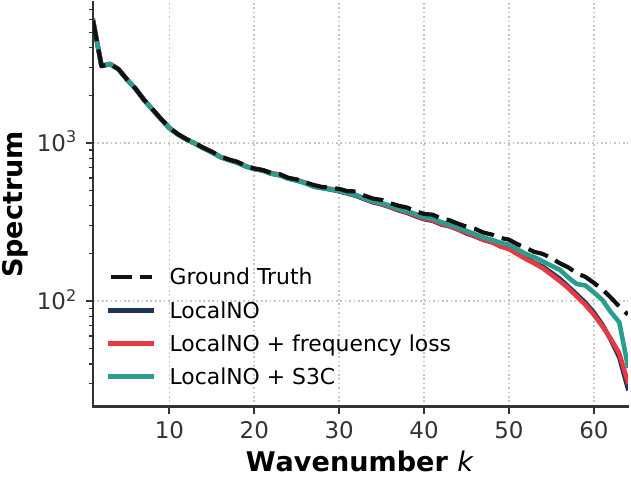}
  \caption{Frequency loss ablation}
  \label{fig:temporal_spectrum_localno_freqloss_64}
\end{subfigure}
\hspace{0.03\linewidth}
\begin{subfigure}{0.36\linewidth}
  \centering
  \includegraphics[width=\linewidth]{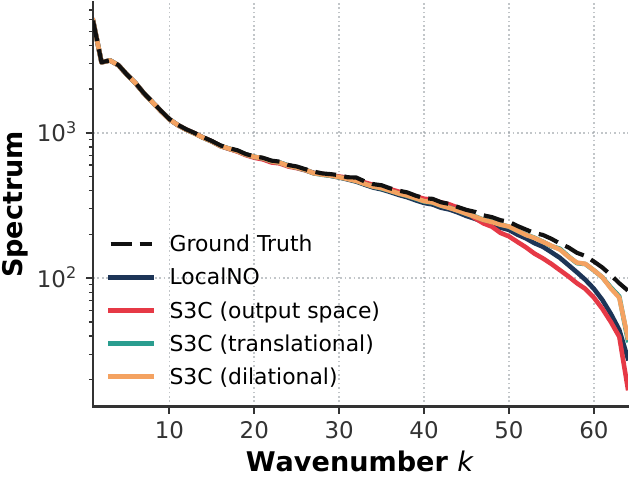}
  \caption{S3C ablations}
  \label{fig:temporal_spectrum_localno_spacing_64}
\end{subfigure}
\caption{S3C ablations evaluated on power spectra over a one-step Navier-Stokes forecasting at $64 \times 64$ with a LocalNO backbone.}
\label{fig:temporal_spectrum_localno_ablations_64}
\end{figure}

\begin{table}[t]
\centering
\caption{S3C ablations on turbulent Navier-Stokes at $64 \times 64$. All errors are
reported $\times 10^{-2}$. (a) Applying S3C after every FNO layer (per-layer) versus
once after the last layer (last-layer). (b) Applying the correction directly in output space versus in latent space before the pointwise projection, with either translational or dilational spacing between the mode bands.}
\label{tab:s3c_ablations}
\scriptsize
\setlength{\abovetopsep}{3pt}
\setlength{\tabcolsep}{3pt}
%
\textbf{(a) Per-layer vs.\ last-layer S3C (FNO backbone)}\par\vspace{2pt}
\begin{tabular}{@{}c ccc ccc ccc@{}}
\toprule
& \multicolumn{3}{c}{rel. $L^2$} & \multicolumn{3}{c}{rel. $H^1$} & \multicolumn{3}{c}{rel. $\text{HF}_{32}$} \\
\cmidrule(lr){2-4} \cmidrule(lr){5-7} \cmidrule(lr){8-10}
Steps & Base & Per-layer & Last-layer & Base & Per-layer & Last-layer & Base & Per-layer & Last-layer \\
\midrule
 1  & 10.0 & 10.4 & \textbf{\phantom{0}9.8} & 17.3 & 17.2 & \textbf{17.1} & 58.8 & 63.5 & \textbf{56.5} \\
 2  & 12.7 & 13.1 & \textbf{12.5}           & 22.6 & 22.9 & 22.6          & 65.2 & 68.6 & \textbf{63.6} \\
 4  & 16.3 & 17.1 & \textbf{16.1}           & 29.8 & 31.1 & \textbf{29.7} & 71.2 & 73.8 & \textbf{70.3} \\
 6  & 19.5 & 20.7 & \textbf{19.3}           & 35.9 & 37.9 & \textbf{35.6} & 76.2 & 78.5 & \textbf{75.9} \\
 8  & 23.0 & 24.5 & \textbf{22.7}           & 42.2 & 44.7 & \textbf{41.7} & \textbf{81.9} & 84.0 & 82.0 \\
 10 & 26.7 & 28.6 & \textbf{26.5}           & 48.7 & 51.8 & \textbf{48.2} & \textbf{88.0} & 90.0 & 88.5 \\
\bottomrule
\end{tabular}
\par\vspace{10pt}
%
\textbf{(b) Correction space (LocalNO backbone)}\par\vspace{2pt}
\begin{tabular}{@{}c cc cc cc@{}}
\toprule
& \multicolumn{2}{c}{rel. $L^2$} & \multicolumn{2}{c}{rel. $H^1$} & \multicolumn{2}{c}{rel. $\text{HF}_{32}$} \\
\cmidrule(lr){2-3} \cmidrule(lr){4-5} \cmidrule(lr){6-7}
Steps & Output & Latent & Output & Latent & Output & Latent \\
\midrule
 1  & \phantom{0}6.7 & \textbf{\phantom{0}4.8} & 11.1 & \textbf{\phantom{0}7.3} & 43.0 & \textbf{33.2} \\
 2  & \phantom{0}8.9 & \textbf{\phantom{0}6.6} & 15.6 & \textbf{10.9}           & 50.5 & \textbf{40.6} \\
 4  & 13.1           & \textbf{\phantom{0}9.4} & 23.9 & \textbf{16.6}           & 63.5 & \textbf{47.8} \\
 6  & 17.0           & \textbf{11.8}           & 31.3 & \textbf{21.4}           & 76.9 & \textbf{52.8} \\
 8  & 20.3           & \textbf{14.2}           & 37.1 & \textbf{25.8}           & 85.0 & \textbf{57.8} \\
 10 & 23.4           & \textbf{16.6}           & 42.5 & \textbf{30.1}           & 90.6 & \textbf{63.0} \\
\bottomrule
\end{tabular}
\end{table}

We also compare the performance of dilational (see Example 1 in the main text) and translational (see Example 2) spacing between the frequency bands of S3C. We find that both dilational and translational spacing achieve approximately the same performance at the training resolutions because the total number of recursive S3C iterations applied tends to be few and similar between both, around 2 iterations. However, the distinction between the two becomes more evident when the trained models are evaluate zero-shot at unseen higher resolutions. As such, we ablate both spacing types for the Navier-Stokes (power law decay) and Kuramoto-Sivashinsky (exponential decay) equations in the zero-shot super-resolution setting with an FNO backbone.

Our results can be found in Tables~\ref{tab:dil_trans_ns} and \ref{tab:dil_trans_ks}. On Navier-Stokes, where from the power law decay we would expect the dilational spacing to outperform translational, this is indeed what we observe when the models are evaluated outside their training resolutions. Conversely, for Kuramoto-Sivashinsky, we observe that translational outperforms dilational at unseen resolutions. These results align with Examples 1 and 2 presented in Section~\ref{sec:theory}.

\begin{table}[htbp]
\centering
\caption{Comparison on Navier-Stokes zero-shot super-resolution (trained on $64 \times 64$ and evaluated on $128 \times 128$ for FNO + S3C trained with dilation and translation band spacings.}
\label{tab:dil_trans_ns}
\small
\setlength{\tabcolsep}{3.5pt}
\begin{tabular}{@{}c cc cc cc@{}}
\toprule
& \multicolumn{2}{c}{rel. $L^2$} & \multicolumn{2}{c}{rel. $H^1$} & \multicolumn{2}{c}{rel. $\text{HF}_{32}$} \\
\cmidrule(lr){2-3} \cmidrule(lr){4-5} \cmidrule(lr){6-7}
Steps & Dilational & Translational & Dilational & Translational & Dilational & Translational \\
\midrule
 1  & \textbf{21.7} & 22.4 & \textbf{\phantom{0}55.2} & \phantom{0}57.0 & \textbf{\phantom{0}99.0} & 102.3 \\
 2  & \textbf{24.3} & 24.9 & \textbf{\phantom{0}60.9} & \phantom{0}63.0 & \textbf{103.5}           & 107.1 \\
 4  & \textbf{30.4} & 31.1 & \textbf{\phantom{0}72.8} & \phantom{0}75.2 & \textbf{112.1}           & 116.2 \\
 6  & \textbf{39.0} & 40.0 & \textbf{\phantom{0}89.2} & \phantom{0}92.1 & \textbf{122.6}           & 127.7 \\
 8  & \textbf{48.9} & 50.2 & \textbf{106.3}           & 109.6           & \textbf{131.7}           & 138.0 \\
 10 & \textbf{58.7} & 60.1 & \textbf{120.4}           & 124.0           & \textbf{137.7}           & 144.7 \\
\bottomrule
\end{tabular}
\end{table}

\begin{table}[htbp]
\centering
\caption{Comparison on Kuramoto-Sivashinsky zero-shot super-resolution (trained on resolution 64) for FNO + S3C trained with dilation and translation band spacings.}
\label{tab:dil_trans_ks}
\small
\setlength{\tabcolsep}{3.5pt}
\begin{tabular}{@{}l c cc cc cc@{}}
\toprule
& & \multicolumn{2}{c}{rel. $L^2$} & \multicolumn{2}{c}{rel. $H^1$} & \multicolumn{2}{c}{rel. $\text{HF}_{32}$} \\
\cmidrule(lr){3-4} \cmidrule(lr){5-6} \cmidrule(lr){7-8}
Eval.\ res. & Steps & Dilational & Translational & Dilational & Translational & Dilational & Translational \\
\midrule
\multirow{6}{*}{$128$}
 & 1  & 0.32 & \textbf{0.28} & 0.33 & \textbf{0.30} & 13.7 & \textbf{11.9} \\
 & 2  & 0.47 & \textbf{0.40} & 0.49 & \textbf{0.45} & 19.9 & \textbf{16.7} \\
 & 4  & 0.57 & \textbf{0.47} & 0.60 & \textbf{0.55} & 23.6 & \textbf{19.2} \\
 & 6  & 0.59 & \textbf{0.49} & 0.62 & \textbf{0.58} & 24.0 & \textbf{19.5} \\
 & 8  & 0.60 & \textbf{0.51} & 0.64 & \textbf{0.60} & 24.1 & \textbf{19.5} \\
 & 10 & 0.63 & \textbf{0.54} & 0.67 & \textbf{0.63} & 24.1 & \textbf{19.5} \\
\midrule
\multirow{6}{*}{$256$}
 & 1  & 0.32 & \textbf{0.27} & 0.98 & \textbf{0.82} & 13.5 & \textbf{11.5} \\
 & 2  & 0.47 & \textbf{0.39} & 1.41 & \textbf{1.14} & 19.5 & \textbf{16.1} \\
 & 4  & 0.56 & \textbf{0.45} & 1.66 & \textbf{1.30} & 23.0 & \textbf{18.4} \\
 & 6  & 0.58 & \textbf{0.47} & 1.70 & \textbf{1.32} & 23.4 & \textbf{18.7} \\
 & 8  & 0.59 & \textbf{0.49} & 1.70 & \textbf{1.33} & 23.4 & \textbf{18.7} \\
 & 10 & 0.61 & \textbf{0.52} & 1.71 & \textbf{1.35} & 23.4 & \textbf{18.7} \\
\bottomrule
\end{tabular}
\end{table}

Lastly, we use the same setting to ablate S3C compared to a learned per-band spectral filter, as well as an extrapolated power law decay. Both are applied in latent space for a fair comparison with S3C. The learned per-band spectral filter learns a network that maps the normalized band wavenumber to log-gain for each band. The power law extrapolation uses dyadic spacing and extrapolates a power law fitted to the low modes predicted from the baseline FNO. Our results can be seen in Tables~\ref{tab:ns_shell_extrapolator_64} and \ref{tab:ns_shell_extrapolator_128}. While all three models perform similarly at the training resolution, the parameterization for the per-shell spectral filter is substantially less stable and diverges at unseen resolutions, while S3C maintains a consistent improvement over the fixed extrapolated power law.

\begin{table}[t]
\centering
\begin{minipage}[t]{0.49\linewidth}
\centering
\caption{Turbulent Navier-Stokes autoregressive forecasting error at the training resolution ($64 \times 64$) for FNO with S3C, a parameter-matched per-band spectral filter, and a fixed power-law extrapolator. All errors are reported $\times 10^{-2}$.}
\label{tab:ns_shell_extrapolator_64}
\scriptsize
\setlength{\tabcolsep}{2.5pt}
\resizebox{\linewidth}{!}{%
\begin{tabular}{@{}lccccccccc@{}}
\toprule
& \multicolumn{3}{c}{rel. $L^2$} & \multicolumn{3}{c}{rel. $H^1$} & \multicolumn{3}{c}{rel. $\mathrm{HF}_{32}$} \\
\cmidrule(lr){2-4} \cmidrule(lr){5-7} \cmidrule(lr){8-10}
Steps & S3C & Per-band & Power law & S3C & Per-band & Power law & S3C & Per-band & Power law \\
\midrule
1 & 9.8 & \textbf{9.5} & 9.8 & 17.1 & \textbf{16.5} & 17.0 & 56.5 & \textbf{54.7} & 56.8 \\
2 & 12.5 & \textbf{12.2} & 12.5 & 22.6 & \textbf{21.9} & 22.4 & 63.6 & \textbf{62.0} & 63.6 \\
4 & 16.1 & \textbf{15.9} & 16.1 & 29.7 & \textbf{29.2} & 29.6 & 70.3 & \textbf{68.9} & 70.1 \\
6 & 19.3 & \textbf{19.2} & 19.4 & 35.6 & \textbf{35.3} & 35.7 & 75.9 & \textbf{74.8} & 75.6 \\
8 & \textbf{22.7} & \textbf{22.7} & 22.9 & 41.7 & \textbf{41.6} & 42.0 & 82.0 & \textbf{81.3} & 81.7 \\
10 & \textbf{26.5} & \textbf{26.5} & 26.8 & \textbf{48.2} & \textbf{48.2} & 48.7 & 88.5 & 88.4 & \textbf{88.3} \\
\bottomrule
\end{tabular}%
}
\end{minipage}%
\hfill
\begin{minipage}[t]{0.49\linewidth}
\centering
\caption{Turbulent Navier-Stokes autoregressive forecasting error for FNO with S3C, a parameter-matched per-band spectral filter, and a fixed power-law extrapolator, trained at $64 \times 64$ and evaluated zero-shot at $128 \times 128$. All errors are reported $\times 10^{-2}$; div.\ indicates that the rollout diverges (relative $L^2$ error above 1 and growing)}.
\label{tab:ns_shell_extrapolator_128}
\scriptsize
\setlength{\tabcolsep}{2.5pt}
\resizebox{\linewidth}{!}{%
\begin{tabular}{@{}lccccccccc@{}}
\toprule
& \multicolumn{3}{c}{rel. $L^2$} & \multicolumn{3}{c}{rel. $H^1$} & \multicolumn{3}{c}{rel. $\mathrm{HF}_{32}$} \\
\cmidrule(lr){2-4} \cmidrule(lr){5-7} \cmidrule(lr){8-10}
Steps & S3C & Per-band & Power law & S3C & Per-band & Power law & S3C & Per-band & Power law \\
\midrule
1 & \textbf{21.7} & 49.5 & 22.5 & \textbf{55.2} & 92.2 & 57.2 & \textbf{99.0} & 224.3 & 102.4 \\
2 & \textbf{24.3} & div. & 25.1 & \textbf{60.9} & div. & 63.2 & \textbf{103.5} & div. & 106.9 \\
4 & \textbf{30.4} & div. & 31.9 & \textbf{72.8} & div. & 76.8 & \textbf{112.1} & div. & 117.8 \\
6 & \textbf{39.0} & div. & 41.4 & \textbf{89.2} & div. & 95.0 & \textbf{122.6} & div. & 131.1 \\
8 & \textbf{48.9} & div. & 51.8 & \textbf{106.3} & div. & 112.5 & \textbf{131.7} & div. & 141.6 \\
10 & \textbf{58.7} & div. & 61.4 & \textbf{120.3} & div. & 125.6 & \textbf{137.6} & div. & 147.4 \\
\bottomrule
\end{tabular}%
}
\end{minipage}
\end{table}

\section{Empirical analysis of S3C}
\label{appdx:s3c_empirical_analysis}

In order to remain lightweight and modular, S3C retains the phase of its backbone architecture while adjusting its amplitude. In this section, we analyze the dependence of S3C on its backbone's phase predictions to characterize when it can bring the maximal performance improvements.

Let $B$ be some band of modes. Let $P$ and $T$ be the predicted and true coefficients on $B$, concatenating over samples and normalized per-sample by ground truth energy. Below we let all sums (e.g., in $\langle P,T\rangle = \sum_k P_k\bar T_k$) be over modes in a band and over samples in the test set. We define the energy ratio $E = \|P\|^2 / \|T\|^2$, the band correlation $c = \text{Re}\langle P, T \rangle / (\|P\| \|T\|)$, and the relative band error $\epsilon = \|P - T\| / \|T\|$. From $\|P - T\|^2 = \|P\|^2 + \|T\|^2 - 2\text{Re}\langle P, T \rangle$, we see that
\begin{equation}
\label{eq:error_decomp}
\epsilon^2 = E + 1 - 2c \sqrt{E} = (1-c^2) + (\sqrt{E} - c)^2.
\end{equation}
Thus, we also have that if (1) $E = 1: \epsilon = \sqrt{2 - 2c}$, if (2) $E = 0: \epsilon = 1$, and if (3) $E = c^2: \epsilon = \sqrt{1 - c^2}$, the optimal for a fixed $c \geq 0$. In Eq.~\ref{eq:error_decomp} above, $1-c^2$ can be interpreted as the error independent of a rescaling of $P$, and $(\sqrt{E}-c)^2$ can be interpreted as calibration given a fixed $c$. We further factorize $c = c_\text{amp}c_\text{phase}$, where
\begin{equation*}
c_\text{amp} = \frac{\sum_k |P_k||T_k|}{\|P\|\|T\|},
\end{equation*}
which corresponds to the cosine similarity between the amplitude vectors $|P_k|$ and $|T_k|$, and
\begin{equation*}
    c_\text{phase} = \frac{\sum_k |P_k||T_k|\cos\Delta_k}{\sum_k |P_k||T_k|},
\end{equation*}
the average of $\cos\Delta_k$ weighted by $|P_k||T_k|$, where $\Delta_k=\arg P_k-\arg T_k$.

We first analyze S3C on Navier-Stokes 1-step prediction, trained on $64 \times 64$. Table~\ref{tab:s3c_analysis_ns_128} contains our results on $128 \times 128$ super-resolution. Beyond the training Nyquist frequency, both FNO and FNO + S3C lose phase correlation with respect to the ground truth (almost entirely de-correlated above mode $k = 48$). With S3C, the energy is higher than the optimal $c^2$, explaining the degradation in the overall $L^2$ loss. We also note that replacing the backbone's phases with the true phases gives improved $L^2$ for S3C.

Furthermore, Table~\ref{tab:s3c_analysis_ns_64} evaluates FNO and LocalNO at the training resolution $64 \times 64$. We observe that all the models are approximately calibrated in energy ($E \approx c^2$), since they are trained on $L^2$ loss at these frequency bands. As such, S3C cannot merely increase energy at higher bands to improve the $L^2$ loss; it inherently improves correlation with the target modes. Indeed, we see that the correlation $c$ is greater in the higher frequency bands with S3C compared to without, particularly with the LocalNO backbone. By inspecting $c_\text{amp}$ and $c_\text{phase}$, we also observe that S3C helps align both the backbone's amplitudes and phases. We observe that where S3C does add more energy (e.g., in the corner modes for LocalNO), it only adds as much energy as the correlation $c$ permits, suggesting that S3C improves performance mostly where the underlying phases are correct.

Table~\ref{tab:s3c_analysis_ks} presents the Kuramoto-Sivashinsky 1-step temporal evolution experiments, omitting band $[96, 128)$ because it contains an amount of energy close to numerical precision. We find that the phase correlation remains high even at unseen bands. However, the baseline FNO is incapable of maintaining the required exponential energy decay and instead decays significantly slower. In contrast, FNO + S3C reduces the energy prediction to better align with the true signal, which, since the phase correlation is high, explains the reduction in the $L^2$ for FNO + S3C compared to the baseline FNO.

The $L^2$ error in a Fourier band depends on the predicted energy only relative to the prediction's correlation $c$ with the ground truth. S3C adjusts the amplitudes of the model's backbone while keeping its predicted phases. As such, S3C is only able to improve the $L^2$ error when the phase predictions are correlated with the true phases. This is a particularly important consequence in zero-shot super-resolution because the phases of the modes at the unseen bands have not been supervised during training, so there is no guarantee that S3C's amplitude/energy adjustment should improve $L^2$. However, we observe in practice that phase correlation with the ground truth can remain high above the training resolution in some cases.

\begin{table}[htbp]
\centering
\caption{Empirical analysis of S3C}
\footnotesize
\setlength{\tabcolsep}{5pt}

\begin{subtable}{\linewidth}
\centering
\caption{Navier-Stokes models at unseen frequency bands}
\label{tab:s3c_analysis_ns_128}
\begin{tabular}{@{}l c ccccc@{}}
\toprule
Band & Model & $E$ & $c^2$ & $c_{\text{phase}}$ & $\epsilon$ & $\epsilon$ with true phases \\
\midrule
\multirow{2}{*}{$[32, 48)$}
 & FNO  & 0.29 & 0.40  & 0.82 & 0.78 & 0.68 \\
 & +S3C & 0.62 & 0.40  & 0.75 & 0.79 & 0.54 \\
\midrule
\multirow{2}{*}{$[48, 64)$}
 & FNO  & 0.02 & 0.008 & 0.12 & 1.00 & 0.89 \\
 & +S3C & 0.49 & 0.004 & 0.08 & 1.19 & 0.66 \\
\midrule
\multirow{2}{*}{corners, $|k| \ge 64$}
 & FNO  & 0.02 & 0.000 & 0.01 & 1.01 & 0.89 \\
 & +S3C & 1.02 & 0.000 & 0.01 & 1.42 & 0.73 \\
\bottomrule
\end{tabular}
\end{subtable}

\vspace{0.75em}

\begin{subtable}{\linewidth}
\centering
\caption{Navier-Stokes models at training frequency bands}
\label{tab:s3c_analysis_ns_64}
\begin{tabular}{@{}l l c ccccc@{}}
\toprule
Backbone & Band & Model & $E$ & $c^2$ & $c_{\text{amp}}$ & $c_{\text{phase}}$ & $\epsilon$ \\
\midrule
\multirow{4}{*}{FNO}
 & \multirow{2}{*}{$[16, 32)$}
   & Base & 0.910 & 0.898 & 0.974 & 0.973 & 0.320 \\
 & & +S3C & 0.911 & 0.900 & 0.974 & 0.975 & 0.316 \\
\cmidrule(lr){2-8}
 & \multirow{2}{*}{corners, $|k| \ge 32$}
   & Base & 0.598 & 0.622 & 0.902 & 0.875 & 0.615 \\
 & & +S3C & 0.656 & 0.648 & 0.909 & 0.886 & 0.593 \\
\midrule
\multirow{4}{*}{LocalNO}
 & \multirow{2}{*}{$[16, 32)$}
   & Base & 0.966 & 0.956 & 0.988 & 0.990 & 0.210 \\
 & & +S3C & 0.966 & 0.965 & 0.989 & 0.993 & 0.188 \\
\cmidrule(lr){2-8}
 & \multirow{2}{*}{corners, $|k| \ge 32$}
   & Base & 0.738 & 0.776 & 0.938 & 0.939 & 0.474 \\
 & & +S3C & 0.852 & 0.850 & 0.960 & 0.961 & 0.387 \\
\bottomrule
\end{tabular}
\end{subtable}

\vspace{0.75em}

\begin{subtable}{\linewidth}
\centering
\caption{Kuramoto-Sivashinsky models at unseen frequency bands}
\label{tab:s3c_analysis_ks}
\begin{tabular}{@{}l c ccccc@{}}
\toprule
Band & Model & $E$ & $c^2$ & $c_{\text{phase}}$ & $\epsilon$ & $\epsilon$ with true phases \\
\midrule
\multirow{2}{*}{$[32, 48)$}
 & FNO  & 1.13 & 0.99 & 1.00 & 0.124 & 0.122 \\
 & +S3C & 0.96 & 1.00 & 1.00 & 0.049 & 0.045 \\
\midrule
\multirow{2}{*}{$[48, 64)$}
 & FNO  & 19.7 & 0.76 & 0.99 & 3.60  & 3.59  \\
 & +S3C & 6.3  & 0.73 & 0.99 & 1.73  & 1.72  \\
\midrule
\multirow{2}{*}{$[64, 96)$}
 & FNO  & 1180 & 0.79 & 0.96 & 33.5  & 33.5  \\
 & +S3C & 590  & 0.82 & 0.98 & 23.4  & 23.4  \\
\bottomrule
\end{tabular}
\end{subtable}

\end{table}

\end{document}